\pdfoutput=1
\documentclass[11pt]{article}
\usepackage[letterpaper,left=1in,bottom=1in,top=1in,right=1in]{geometry}

\usepackage[utf8]{inputenc}
\usepackage[T1]{fontenc}
\usepackage[english]{babel}

\usepackage{microtype}

\usepackage{setspace}
\usepackage[en-GB]{datetime2}
\DTMlangsetup[en-GB]{showdayofmonth=false}

\usepackage{titlesec}
\usepackage{titletoc}
\usepackage{enumitem}

\usepackage{graphicx}
\usepackage{tikz}
\usepackage{caption}

\usepackage{xcolor}
\definecolor{linkblue}{RGB}{0,0,139}
\definecolor{figblue}{RGB}{0,114,178}
\definecolor{figorange}{RGB}{230,159,0}
\colorlet{figorangetext}{figorange!80!black}

\usepackage{amsmath}
\allowdisplaybreaks[4]
\usepackage{amssymb}
\usepackage{mathtools}
\usepackage{amsthm}

\newcommand{\newsiblingtheorem}[2]{%
  \newtheorem{#1}[theorem]{#2}%
  \AddToHook{env/#1/begin}{\crefalias{theorem}{#1}}}

\theoremstyle{plain}
\newtheorem{theorem}{Theorem}
\newsiblingtheorem{lemma}{Lemma}
\newsiblingtheorem{proposition}{Proposition}
\newsiblingtheorem{corollary}{Corollary}
\newsiblingtheorem{claim}{Claim}
\newsiblingtheorem{observation}{Observation}

\theoremstyle{remark}
\newsiblingtheorem{remark}{Remark}

\DeclarePairedDelimiter{\ceil}{\lceil}{\rceil}
\DeclarePairedDelimiter{\floor}{\lfloor}{\rfloor}

\newcommand{\cH}{\mathcal{H}}
\newcommand{\cX}{\mathcal{X}}
\newcommand{\cB}{\mathcal{B}}
\newcommand{\VC}{\operatorname{VC}}
\newcommand{\DIS}{\operatorname{DIS}}
\newcommand{\diam}{\operatorname{diam}}
\newcommand{\sn}{\mathfrak{s}}
\newcommand{\el}{\mathfrak{e}}
\newcommand{\Tdim}{\mathfrak{t}}
\newcommand{\Ldim}{\mathrm{L}}
\newcommand{\Ib}{\overline{I}}

\usepackage[numbers]{natbib}
\usepackage{hyperref}
\hypersetup{
    colorlinks=true,
    linkcolor=linkblue,
    citecolor=linkblue,
    urlcolor=linkblue,
    linktocpage=true,
    breaklinks=true,
    pdftitle={Shattering, Stars, and Thresholds}
}
\usepackage[capitalize,noabbrev]{cleveref}
\crefname{claim}{Claim}{Claims}
\crefname{observation}{Observation}{Observations}
\crefname{remark}{Remark}{Remarks}

\newenvironment{keywords}{\vspace{-\baselineskip} \leftskip 30pt \rightskip 30pt \noindent \ignorespaces \small {\bfseries Keywords:}}{\par}

\title{Shattering, Stars, and Thresholds}

\author{
    Steve Hanneke\thanks{Department of Computer Science, Purdue University, USA. Email: \texttt{steve.hanneke@gmail.com}} \and
    Amirreza Shaeiri\thanks{Department of Computer Science, Purdue University, USA. Email: \texttt{amirreza.shaeiri@gmail.com}}
}

\date{December 2026}

\newcommand{\joinpanel}[4]{%
\begin{scope}[xshift=#1]
  \foreach \row [count=\r] in {#2} {
    \foreach \v [count=\c] in \row {
      \pgfmathtruncatemacro{\blk}{(\r<4 && \c<4) ? 1 : ((\r>3 && \c>3) ? 2 : 0)}
      \pgfmathsetmacro{\x}{\c-1+(\c>3)*0.3}
      \pgfmathsetmacro{\y}{-\r+1-(\r>3)*0.3}
      \ifnum\v=1
        \ifcase\blk \def\fc{black!42}\or \def\fc{figblue}\or \def\fc{figorange}\fi
        \ifnum\blk=2 \def\tc{black!80}\else \def\tc{white}\fi
      \else
        \ifcase\blk \def\fc{black!9}\or \def\fc{figblue!16}\or \def\fc{figorange!22}\fi
        \def\tc{black!45}
      \fi
      \fill[\fc,rounded corners=1.2pt] (\x+0.07,\y-0.07) rectangle (\x+0.93,\y-0.93);
      \node[\tc,font=\scriptsize] at (\x+0.5,\y-0.5) {$\v$};
    }
  }
  \node[figblue] at (1.5,0.55) {$Y_1$};
  \node[figorangetext] at (4.3,0.55) {$Y_2$};
  \node[figblue,anchor=east] at (-0.1,-1.5) {$F_1$};
  \node[figorangetext,anchor=east] at (-0.1,-4.3) {$F_2$};
  \node[anchor=base] at (2.65,-6.2) {#3};
  \node[anchor=base] at (2.65,-7.15) {#4};
\end{scope}}

\begin{document}

\pagenumbering{roman}
\maketitle

\thispagestyle{empty}

\begin{abstract}
We prove that every finite binary concept class of VC dimension $d$, star number $\sn$, and threshold dimension $\Tdim$ has at most $(1+\sn+\Tdim)^{O(d)}$ concepts, and that the linear dependence on $d$ in the exponent cannot be improved. These three parameters are tied to PAC, active, and online learning, respectively. On a domain of $m$ points, both $\sn$ and $\Tdim$ are at most $m$, so we recover the polynomial growth in the Sauer--Shelah--Perles Lemma. However, our bound goes further by extending the lemma to infinite domains and giving improved bounds for classes with more structure.

Our bound is equivalent to a Ramsey theorem for bipartite graphs of bounded VC dimension on one side, which sharpens the polynomial bound of Hons (2026). Moreover, by adapting our proof technique, we determine the Erd\H{o}s--Hajnal exponent of graphs of VC dimension $d$ to be $\Theta(1/d)$, improving the lower bounds of Nguyen et al.\ (2025) and Sun et al.\ (2026). For these graphs, we also obtain the optimal dependence on the VC dimension in polynomial versions of the theorems of R\"odl and Nikiforov, both closely connected to the Erd\H{o}s--Hajnal conjecture. Finally, our cardinality bound proves a conjecture of Balogh and Bollob\'as (2005) on unavoidable traces, improving the bound of Anstee and Lu (2014).\\
\end{abstract}


\clearpage

\pagenumbering{arabic}
\setcounter{tocdepth}{2}{\setlength{\parskip}{0.25em}\tableofcontents}

\clearpage

\section{Introduction}\label{sec:intro}

The Sauer--Shelah--Perles Lemma is one of the classical and foundational results of extremal combinatorics and statistical learning theory. It states that a binary concept class of VC dimension $d$ on a domain of $m$ points has at most $\sum_{i=0}^{d}\binom{m}{i}$ concepts. Historically, Vapnik and Chervonenkis \cite{VC71} showed that for fixed $d$ the number of concepts grows at most polynomially in $m$. The sharp binomial bound was obtained independently by Sauer \cite{Sau72} and by Perles and Shelah \cite{She72}. This polynomial growth underlies the proof that finite VC dimension characterizes both uniform convergence of empirical frequencies \cite{VC71} and PAC learnability \cite{BEHW89}. Over its half-century history, the lemma has stood at the confluence of many disciplines, and it plays a central role in applications of VC theory across computer science, discrete mathematics, model theory, probability theory, and game theory.

The lemma leaves two natural questions open. The first concerns the domain. In particular, the lemma gives no bound when the domain is infinite. In fact, even for VC dimension one, the number of concepts can be arbitrarily large, as the following two classes show. Identify each concept with the set of points that it labels one, and let $x_1,x_2,\ldots,x_m$ be distinct points. The first class consists of the empty set and the $m$ singletons $\{x_1\},\{x_2\},\ldots,\{x_m\}$. The second consists of the $m+1$ sets $\{x_1,x_2,\ldots,x_i\}$ for $i=0,1,\ldots,m$. For $m=4$, with the concepts as rows and the points as columns, the two classes are the matrices
\[
\begin{pmatrix}0&0&0&0\\1&0&0&0\\0&1&0&0\\0&0&1&0\\0&0&0&1\end{pmatrix}
\qquad\text{and}\qquad
\begin{pmatrix}0&0&0&0\\1&0&0&0\\1&1&0&0\\1&1&1&0\\1&1&1&1\end{pmatrix}.
\]

Indeed, both classes have $m+1$ concepts, and $m$ is arbitrary. However, they are large for different reasons. The first contains a large \emph{star}: a set of points, a concept called the \emph{center}, and, for each of these points, a concept that disagrees with the center at this point and agrees with it at all the others. The second contains a large \emph{threshold}: a sequence of points and, for each of these points, a concept that contains this point and all the points before it, but none of the points after it.

The second question concerns classes with more structure than a bounded VC dimension, and here stars and thresholds appear again. The \emph{star number} $\sn(\cH)$ of a class $\cH$ is the number of points in the largest star whose points are in the domain of $\cH$ and whose concepts are in $\cH$. It was introduced by Hanneke and Yang \cite{HY15}, who established its central role in determining the minimax label complexity of active learning. We now turn to thresholds. The \emph{threshold dimension} $\Tdim(\cH)$ of a class $\cH$ is the number of points in the largest threshold whose points are in the domain of $\cH$ and whose concepts are in $\cH$. It goes back to Shelah's order property \cite{She78}, and it is finite if and only if the Littlestone dimension of $\cH$, denoted by $\Ldim(\cH)$, is finite \cite[Theorem~3 in the arXiv version]{ALMM19}. The Littlestone dimension characterizes both online learnability \cite{Lit88,BDPSS09} and approximate differentially private PAC learnability \cite{ALMM19,BLM20,ABLMM22}. Thus, for the classes that admit label savings in active learning, or that are learnable online or privately, more is known than a bound on the VC dimension, and it is natural to ask how much these additional structures restrict their size.

The two examples show that neither the star number nor the threshold dimension alone gives a bound on the number of concepts that is independent of the domain size: the first class has threshold dimension one, and the second has star number at most two. Qualitatively, the two together suffice. Indeed, Hanneke \cite{Han24} showed that every class with a finite star number and a finite Littlestone (equivalently, threshold) dimension is finite. Quantitatively, he proved that every finite class $\cH$ satisfies $\log|\cH| \le \sn(\cH) \, \Ldim(\cH)$. The resulting bound on $|\cH|$ is exponential in the star number, whereas in both of our examples the number of concepts is only linear in the larger of the star number and the threshold dimension. For each fixed VC dimension $d$, a polynomial bound in these two quantities already follows from a Ramsey theorem of Hons \cite{Hon26} and Assouad's bound on the dual VC dimension \cite{Ass83} (see \cref{sec:bipartite-intro}). What remains is to determine how the degree of such a polynomial must depend on $d$.

On a domain of $m$ points, the Sauer--Shelah--Perles Lemma bounds the number of concepts by a polynomial of degree $d$ in $m$. Since neither a star nor a threshold can have more than $m$ points, we would like to replace $m$ by the star number and the threshold dimension while keeping the degree linear in $d$. This motivates the central question of this paper.
\begin{center}
\emph{Does every finite concept class $\cH$ of VC dimension $d$ have at most $\bigl(1+\sn(\cH)+\Tdim(\cH)\bigr)^{O(d)}$ concepts?}
\end{center}

The answer is positive. \Cref{thm:main} gives this bound, and \cref{prop:sharp} shows that the exponent has to grow linearly with $d$. This bound addresses both questions left open by the lemma: it does not depend on the size of the domain, which may be infinite, and it can be smaller for classes with more structure, as measured by the star number and the threshold dimension.

The central question also has a combinatorial side. A concept class can be viewed as a bipartite graph in which every concept is joined to the points it contains. Without their first rows, the two matrices above show an \emph{induced matching}, in which each concept is joined only to its own point, and a \emph{half-graph}, in which the $i$-th concept is joined to the first $i$ points. In general, every threshold is a half-graph. A star without its center splits into two parts: the points that the center labels zero, together with their concepts, form an induced matching, and the points that it labels one, together with theirs, form the bipartite complement of an induced matching. In this language, \cref{thm:main} becomes a Ramsey theorem: if a bipartite graph has $n$ vertices on one side whose neighborhoods are distinct and form a family of VC dimension $d\ge1$, then it contains one of these three patterns with $\Omega(n^{c/d})$ vertices on each side, where $c>0$ is a universal constant. This sharpens a theorem of Hons \cite{Hon26}, which implies such a statement with some exponent $c_d>0$ in place of $c/d$ (\cref{sec:bipartite-intro}).

Essentially the same three patterns appear in a problem of Balogh and Bollob\'as \cite{BB05} on unavoidable traces: how many concepts can a class have if it contains none of these patterns with $q$ vertices on each side? They conjectured the bound $q^{O(q)}$. Such a class has VC dimension, star number, and threshold dimension $O(q)$, so \cref{thm:main} proves their conjecture (\cref{thm:traces}).

Finally, our method extends to general graphs. In a graph on $n$ vertices, it can happen that all cliques and independent sets have size only $O(\log n)$. Erd\H{o}s and Hajnal \cite{EH77,EH89} conjectured that this cannot happen when a given induced subgraph is excluded: every graph without it has a clique or an independent set whose size is at least a fixed positive power of $n$. Nguyen, Scott, and Seymour \cite{NSS25} proved the conjecture for graphs whose neighborhoods, viewed as concepts on the set of vertices, have bounded VC dimension. We adapt the proof of \cref{thm:main} and improve the exponent in this case: every graph on $n$ vertices whose neighborhoods have VC dimension $D\ge1$ has a clique or an independent set of size $n^{\Omega(1/D)}$. This is optimal up to a constant factor in the exponent (\cref{sec:graphs-intro}).

\subsection{Main Results}\label{sec:results}

We begin with the definitions used in our results. Throughout, $\cX$ is an arbitrary set, whose elements we call \emph{points}, and a \emph{concept class} is a nonempty set $\cH\subseteq\{0,1\}^{\cX}$, whose members are called \emph{concepts}. For $Y\subseteq\cX$, we write $h\!\upharpoonright_Y$ for the restriction of a concept $h$ to $Y$, and ${F\!\upharpoonright_Y}=\{{h\!\upharpoonright_Y}:h\in F\}$ for a set $F$ of concepts. A finite set $S\subseteq\cX$ is \emph{shattered} by $\cH$ if ${\cH\!\upharpoonright_S}=\{0,1\}^S$, that is, if every labeling of $S$ by zeros and ones is realized by some concept of $\cH$. The \emph{VC dimension} $\VC(\cH)$ is the largest size of a shattered set \cite{VC71}, or $\infty$ if arbitrarily large finite sets are shattered. All dimensions and orders below are suprema in the same sense, and the supremum of the empty set is zero. We write $\log$ for the base-two logarithm, and constants in asymptotic notation are universal unless stated otherwise.

Formally, a star of order $q\ge0$ in $\cH$ consists of a center $h_0\in\cH$, \emph{rays} $h_1,\ldots,h_q\in\cH$, and distinct points $x_1,\ldots,x_q\in\cX$ such that, for all $i,j\in\{1,\ldots,q\}$, we have $h_i(x_j)\ne h_0(x_j)$ if and only if $i=j$. In other words, on these points, the labeling of the center remains realizable by $\cH$ when any single one of its labels is changed. The star number $\sn(\cH)$ is the largest order of a star in $\cH$ \cite{HY15}.

Similarly, a threshold of order $q\ge1$ in $\cH$ consists of concepts $h_1,\ldots,h_q\in\cH$ and distinct points $x_1,\ldots,x_q\in\cX$ such that, for all $i,j\in\{1,\ldots,q\}$, we have $h_i(x_j)=1$ if and only if $i\le j$. This is the threshold described above, with its concepts and points in reverse order. The threshold dimension $\Tdim(\cH)$ is the largest order of a threshold in $\cH$ \cite{She78,ALMM19}. We write $\sn$ and $\Tdim$ when the class is clear.

Every shattered set of size $q\ge1$ is the set of points of a star of order $q$ and of a threshold of order $q$, so $\VC(\cH)\le\min\{\sn(\cH),\Tdim(\cH)\}$. Thus the VC dimension is the smallest of the three parameters, and in our main result, which answers the central question, it is the only one in the exponent.

\begin{theorem}\label{thm:main}
There is a universal constant $C>0$ such that every finite concept class $\cH$ satisfies
\[
|\cH|\le\bigl(1+\sn(\cH)+\Tdim(\cH)\bigr)^{C\cdot\VC(\cH)}.
\]
\end{theorem}

Let us compare this bound with the Sauer--Shelah--Perles Lemma. On a domain of $m$ points, \cref{thm:main} gives $|\cH|\le(1+2m)^{C\cdot\VC(\cH)}$, which is the polynomial growth of the lemma, up to the constant in the exponent (\cref{sec:sauer}). However, the bound can be much smaller for classes with more structure. For example, if the VC dimension $d$ is fixed, and the star number and the threshold dimension are at most $m^{\delta}$ for a small constant $\delta>0$, then the class has only $m^{O(\delta d)}$ concepts, while the lemma allows a number of order $m^d$.

A related classical result for classes of finite VC dimension is Haussler's packing bound \cite{Hau95}, which limits the number of concepts that are pairwise far apart under a given distribution. Interestingly, our method gives another proof of this bound, up to a factor of three in the exponent (\cref{prop:packing}).

The exponent in \cref{thm:main} must grow linearly with the VC dimension, as the following classes show. Each of them is a product of $d$ classes on disjoint blocks of points. In each block, a concept is either empty or a nonempty initial segment of one of $m$ disjoint sequences of $z$ points, so that each block combines the two examples above (\cref{sec:sharp}).

\begin{proposition}\label{prop:sharp}
For all integers $d\ge1$, $m\ge2$, and $z\ge1$, there is a finite concept class $\cH$ with
\[
|\cH|=(1+mz)^d,\qquad \VC(\cH)=d,\qquad \sn(\cH)=dm,\qquad \Tdim(\cH)=dz.
\]
For $z=1$, this class moreover satisfies $\Ldim(\cH)=d$.
\end{proposition}

To see what this means for the exponent, take $z=m$. Then $|\cH|=(1+m^2)^d$, while $1+\sn(\cH)+\Tdim(\cH)=1+2dm$. Letting $m\to\infty$ with $d$ fixed, we see that the exponent in \cref{thm:main} cannot be smaller than $2d$. Our proof gives the exponent $961d$ (\cref{sec:proof-main}), and it would be interesting to determine the best constant.

What can we say if we use the Littlestone dimension in place of the VC dimension and the threshold dimension? We first recall its definition. A \emph{Littlestone tree} of depth $q$ is a complete binary tree of depth $q$ whose internal nodes are labeled by points, with the two edges below every internal node labeled $0$ and $1$. The tree is \emph{shattered} by $\cH$ if every path from the root to a leaf is realized by some $h\in\cH$, that is, $h(x)=b$ whenever the path leaves a node labeled $x$ along the edge labeled $b$. The \emph{Littlestone dimension} $\Ldim(\cH)$ is the largest depth of a Littlestone tree shattered by $\cH$ \cite{Lit88}.

Recall Hanneke's bound $|\cH|\le2^{\sn(\cH)\,\Ldim(\cH)}$ \cite[Theorem~6]{Han24}. A short induction shows that the dependence on the star number is in fact polynomial, of degree equal to the Littlestone dimension.

\begin{theorem}\label{thm:littlestone}
Every finite concept class $\cH$ of star number $\sn$ and Littlestone dimension $L$ satisfies
\[
|\cH|\le1+\sn+\sn^2+\cdots+\sn^L\le(1+\sn)^L.
\]
\end{theorem}

This bound is not comparable with \cref{thm:main}. Its exponent is exactly the Littlestone dimension, with no additional constant, but this dimension can be much larger than the VC dimension. For example, the class of \cref{prop:sharp} with $d=1$ and $z=m$ has VC dimension one and Littlestone dimension of order $\log m$. Here, \cref{thm:main} gives the bound $m^{O(1)}$, while \cref{thm:littlestone} only gives $m^{\Theta(\log m)}$. For each fixed $L\ge1$, the degree $L$ is best possible, by the classes of \cref{prop:sharp} with $d=L$ and $z=1$ (\cref{sec:littlestone}).

\Cref{thm:main} also has a consequence for the eluder dimension, which Russo and Van Roy \cite{RV13} introduced to study exploration in bandit problems, and which is now also used in reinforcement learning (see, for example, \cite{FRSX21}). Informally, it measures how long a sequence of points can be if the label of each point is not determined by the labels of the previous ones. Formally, for $h\in\cH$, a sequence of points $x_1,\ldots,x_q$ is an \emph{eluder sequence} centered at $h$ if, for every $i\in\{1,\ldots,q\}$, some $h_i\in\cH$ satisfies $h_i(x_i)\ne h(x_i)$ and $h_i(x_j)=h(x_j)$ for all $j<i$. The \emph{eluder dimension} $\el(\cH)$ is the largest length of an eluder sequence centered at a concept of $\cH$. Here, we follow \cite[Definition~8]{Han24} and keep the center fixed along the sequence, while the original definition allows it to vary.

Stars and thresholds both give eluder sequences. Indeed, the points of a star of order $q$ form an eluder sequence of length $q$, and the points of a threshold of order $q$, without the last one, form an eluder sequence of length $q-1$ (\cref{sec:eluder}). Therefore, \cref{thm:main} implies that every large class of small VC dimension has a large eluder dimension.

\begin{corollary}\label{cor:eluder}
There is a universal constant $c>0$ such that every finite concept class $\cH$ with $|\cH|\ge2$ satisfies
\[
\el(\cH)+1\ge|\cH|^{c/\VC(\cH)}.
\]
\end{corollary}

For fixed VC dimension, this improves exponentially on Hanneke's bound $\el(\cH)\ge\log|\cH|$ \cite[Theorem~11]{Han24}, and the exponent has the optimal order, since the class of \cref{prop:sharp} with $z=1$ has $(1+m)^d$ concepts on only $dm$ points. Without a bound on the VC dimension, no such improvement is possible, since the class of all $2^m$ concepts on $m$ points attains Hanneke's bound \cite[Theorem~30]{Han24}.

In the other direction, the star number and the threshold dimension together bound the eluder dimension from above. Indeed, an eluder sequence of length $q$ together with its center uses $q+1$ distinct concepts \cite{LKFS22,Han24}, so \cref{thm:main} bounds $\el(\cH)$ by a polynomial of degree $O(\VC(\cH))$ in these two quantities. For fixed VC dimension, polynomial bounds in both directions also follow from Hons's theorem \cite{Hon26} by the same arguments.

The eluder dimension, the star number, and the threshold dimension can also be measured relative to one fixed concept, by recording disagreements with this concept instead of labels. In this setting, Li et~al.\ \cite[Theorems~8 and~9]{LKFS22} proved that the first is at most exponential in the other two, and that a polynomial bound is not possible in general. For classes of VC dimension $d$, we obtain a polynomial bound of degree $O(d)$ (\cref{prop:centered}).

\subsection{Bipartite Patterns}\label{sec:bipartite-intro}

We now turn to the combinatorial side of \cref{thm:main}. Recall that a class $\cH$ can be viewed as a bipartite graph, with the concepts on one side and the points on the other, in which a concept $h$ is joined to a point $x$ if $h(x)=1$. Every bipartite graph also gives a concept class, formed by the neighborhoods of the vertices on one side. We are interested in three patterns in this graph. Each of them consists of $q$ concepts and $q$ points, and we call $q$ its order. For $q=4$, with the concepts as rows and the points as columns, the patterns are
\[
I_4=\begin{pmatrix}1&0&0&0\\0&1&0&0\\0&0&1&0\\0&0&0&1\end{pmatrix},\qquad
\Ib_4=\begin{pmatrix}0&1&1&1\\1&0&1&1\\1&1&0&1\\1&1&1&0\end{pmatrix},\qquad
T_4=\begin{pmatrix}1&1&1&1\\0&1&1&1\\0&0&1&1\\0&0&0&1\end{pmatrix}.
\]
In the first pattern, an \emph{induced matching}, the $i$-th concept contains only the $i$-th point. In the second, an \emph{induced co-matching}, the $i$-th concept contains all of the points except the $i$-th. In the third, an \emph{induced half-graph}, the $i$-th concept contains the $i$-th point and all the points after it.

For general $q$, the corresponding matrices are the $q\times q$ identity matrix $I_q$, its complement $\Ib_q=(\mathbf{1}\{i\ne j\})_{i,j=1}^{q}$, and $T_q=(\mathbf{1}\{i\le j\})_{i,j=1}^{q}$. We say that $\cH$ \emph{contains} a $q\times q$ binary matrix $M$ if there are concepts $h_1,\ldots,h_q\in\cH$ and distinct points $x_1,\ldots,x_q\in\cX$ such that $h_i(x_j)=M_{ij}$ for all $i,j\in\{1,\ldots,q\}$, and we call these concepts and points a \emph{copy} of $M$.

By definition, a copy of $T_q$ is a threshold of order $q$. Stars are related to the other two patterns. Indeed, every star splits into two parts according to the labels of its center. The points that the center labels zero, together with their rays, form a copy of $I_a$, and the points that it labels one, together with their rays, form a copy of $\Ib_b$, where $a+b$ is the order of the star. In the other direction, a copy of $I_q$ or $\Ib_q$ contains a star of order $q-1$, whose center is one of its concepts.

Let $r(\cH)$ be the largest $q$ for which $\cH$ contains at least one of $I_q$, $\Ib_q$, and $T_q$. By the above, $1+r(\cH)$ and $1+\sn(\cH)+\Tdim(\cH)$ differ by at most a factor of three. Therefore, up to the constants, \cref{thm:main} is equivalent to the following Ramsey-type statement: every large class of small VC dimension contains a large copy of one of the three patterns (\cref{sec:equiv}).

\begin{theorem}\label{thm:ramsey}
There is a universal constant $c>0$ such that every finite concept class $\cH$ with $|\cH|\ge2$ satisfies
\[
1+r(\cH)\ge|\cH|^{c/\VC(\cH)}.
\]
\end{theorem}

That one of the three patterns must appear in every large class is a classical fact. Ding, Oporowski, Oxley, and Vertigan \cite[Corollary~2.4]{DOOV96}, and independently Alekseev \cite{Ale97}, proved that every class of $n$ concepts contains one of them, of order tending to infinity with $n$ (see also \cite{GMRT04} for set systems). These proofs give patterns of order only about $\log\log n$.

For classes of bounded VC dimension, the patterns are much larger. Hons \cite[Theorem~3 and Definition~3 in the arXiv version]{Hon26} proved that their order is polynomial in $n$ when the neighborhoods on both sides have bounded VC dimension. The VC dimension on the side of the points is the \emph{dual VC dimension} of $\cH$, and it is less than $2^{d+1}$ for every class $\cH$ of VC dimension $d$ \cite[Proposition~2.12]{Ass83}. Hence it is enough to bound the VC dimension on one side, and Hons's theorem gives $r(\cH)=\Omega_d(n^{c_d})$ for every class $\cH$ of $n$ concepts and VC dimension $d$, where $c_d>0$ depends only on $d$. \Cref{thm:ramsey} shows that we can take $c_d=c/d$ with $c$ universal. This is optimal up to the value of $c$, since the classes of \cref{prop:sharp} with $z=m$ have $(1+m^2)^d$ concepts and $r(\cH)\le dm+1$.

What if we assume nothing about the VC dimension? Let $M(q)$ be the largest number of concepts in a class, on any domain, that contains none of $I_q$, $\Ib_q$, and $T_q$. By the classical fact above, $M(q)$ is finite. Bounding it is the problem of unavoidable traces, which Balogh and Bollob\'as \cite{BB05} studied in the language of set systems. The \emph{trace} of a family of sets on a set $Y$ is the family of the intersections of its members with $Y$. The three patterns are unavoidable in the sense that every family of more than $M(q)$ sets contains one of them in its trace on some set of $q$ points.

Balogh and Bollob\'as proved a doubly exponential bound on $M(q)$ and conjectured a bound of the form $q^{O(q)}$ (see also \cite[after Theorem~1.2]{AL14}). Anstee and Lu \cite[Theorem~1.2]{AL14} improved the doubly exponential bound to $2^{O(q^2)}$. The following consequence of \cref{thm:main} proves the conjecture.

\begin{theorem}\label{thm:traces}
There is a universal constant $C>0$ such that, for every integer $q\ge2$,
\[
M(q)\le(3q-2)^{C(q-1)}.
\]
\end{theorem}

Indeed, a class that contains none of the three patterns of order $q$ has threshold dimension, and hence VC dimension, at most $q-1$. Every star splits into the first two patterns, so the star number of the class is at most $2(q-1)$. Substituting these bounds into \cref{thm:main} gives \cref{thm:traces}. In \cref{sec:traces}, we also treat the original formulation of Balogh and Bollob\'as, in which the third pattern is a chain of sets that starts with the empty set, and we extend the bound to larger alphabets.

\subsection{Graphs of Bounded VC Dimension}\label{sec:graphs-intro}

We now extend our method to general graphs. So far, the concepts and the points have been two different kinds of vertices. In a general graph, every vertex plays both roles: it is a point, and its set of neighbors is a concept. All graphs are finite and simple, and they have at least one vertex. For a graph $G$ with vertex set $V$, we write $N(x)$ for the set of neighbors of a vertex $x$, and we consider the VC dimension of the class of neighborhoods $\{N(x):x\in V\}$. In other words, the rows of the adjacency matrix of $G$ are the concepts, and its columns are the points. For example, if the vertices are points in the plane, and two of them are adjacent when their distance is at most one, then $N(x)$ consists of the other vertices in the unit disk around $x$, and the VC dimension is bounded by a constant.

We write $\alpha(G)$ and $\omega(G)$ for the largest sizes of an independent set and a clique in $G$, respectively. The subgraph of $G$ \emph{induced} by a set $S$ of vertices, denoted by $G[S]$, consists of the vertices in $S$ and all edges of $G$ between them, and an \emph{induced copy} of a graph $H$ in $G$ is an induced subgraph of $G$ that is isomorphic to $H$.

How large a clique or independent set must a graph on $n$ vertices contain? In general, the answer is only logarithmic. Every graph has a clique or an independent set of size $\Omega(\log n)$ \cite{ES35}, and in a random graph, with high probability, all cliques and independent sets have size $O(\log n)$ \cite{Erd47}. Erd\H{o}s and Hajnal \cite{EH77,EH89} conjectured that the answer changes completely when a single induced subgraph is excluded: for every graph $H$, there is $c_H>0$ such that every graph $G$ on $n$ vertices with no induced copy of $H$ satisfies $\max\{\alpha(G),\omega(G)\}\ge n^{c_H}$. The conjecture is still open.

Graphs whose neighborhoods have VC dimension at most $D$ form a special case of this conjecture. Indeed, passing to an induced subgraph cannot increase this dimension, so such a graph contains no induced copy of any graph $H$ whose neighborhoods have VC dimension larger than $D$. Thus the conjecture predicts a clique or an independent set of size $n^{c}$ for some $c>0$ that depends only on $D$. Let $c_D$ be the supremum of all such exponents $c$. It is natural to ask how $c_D$ depends on $D$.

Fox, Pach, and Suk \cite{FPS19} came close to this prediction and proved the bound $e^{(\log n)^{1-o(1)}}$ for every fixed $D$. Nguyen, Scott, and Seymour \cite{NSS25} then proved the conjecture in this case, with $c_D\ge2^{-2^{O(D)}}$, and Sun, Wang, and Zeng \cite{SWZ26} improved this to $c_D\ge(O(D))^{-D}$. In the other direction, random graphs show that $c_D=O(1/D)$ \cite[Theorem~1.6]{FPS19}, and even $c_D\le1/D+O(1/D^2)$ \cite[Remark~5.2]{SWZ26}. We close this gap and show that $c_D=\Theta(1/D)$.

\begin{theorem}\label{thm:eh}
There is a universal constant $c>0$ such that every graph $G$ on $n\ge2$ vertices whose neighborhoods have VC dimension at most $D$ satisfies
\[
\max\{\alpha(G),\omega(G)\}\ge n^{c/\max(1,D)}.
\]
\end{theorem}

\Cref{thm:eh} does not follow directly from \cref{thm:ramsey}, since a pattern between two sets of vertices says nothing about the edges within each of the two sets. Instead, we adapt the proof of \cref{thm:main}, which repeatedly joins two small patterns into a larger one, and use the symmetry of the adjacency matrix. When we join two sets of vertices, we first discard some vertices, so that every remaining vertex is adjacent to all or to none of the remaining vertices on the other side. Since adjacency is symmetric, either all pairs between the two sides are then adjacent or none are. In the first case, two cliques join into a larger clique, and in the second case, two independent sets join into a larger independent set (\cref{sec:eh}).

Cliques and independent sets are \emph{homogeneous}: either all pairs of their vertices are adjacent or none are. However, a set of size $n^{c}$ with $c<1$ is only a small part of the graph. If we allow a few errors, can the set contain a constant fraction of all vertices? R\"odl \cite{Rod86} proved that the answer is positive: for every graph $H$ and every $\varepsilon>0$, there is $\delta>0$ such that every graph on $n$ vertices with no induced copy of $H$ has a nearly homogeneous set of at least $\delta n$ vertices. Here, nearly homogeneous means that the set induces a subgraph of edge density at most $\varepsilon$ or at least $1-\varepsilon$. The original proof gives only an extremely small $\delta$, and the question is now how $\delta$ depends on $\varepsilon$. Fox and Sudakov \cite{FS08} conjectured that $\delta$ can be taken polynomial in $\varepsilon$, and Buci\'c, Fox, and Pham \cite{BFP26} proved that this conjecture is equivalent to that of Erd\H{o}s and Hajnal.

For graphs whose neighborhoods have VC dimension at most $D$, Nguyen, Scott, and Seymour \cite[Theorem~1.5]{NSS25} proved such a polynomial bound, and Sun, Wang, and Zeng \cite[Corollary~4.12]{SWZ26} obtained the exponent $(O(D))^{D}$. We improve the exponent to $O(D)$. As in these papers, we control the degree of every vertex, and not only the edge density. We call a set $S$ of vertices \emph{$\varepsilon$-restricted} if every vertex of $S$ is adjacent to at most $\varepsilon(|S|-1)$ of the other vertices of $S$, or every vertex of $S$ is adjacent to all but at most $\varepsilon(|S|-1)$ of them. The following bound is proved in the same way as \cref{thm:eh}, except that each vertex is allowed a few errors (\cref{thm:eh-general}).

\begin{corollary}\label{cor:rodl}
There is a universal constant $C_R\ge1$ such that, for every $0<\varepsilon\le1/2$, every graph on $n$ vertices whose neighborhoods have VC dimension at most $D$ has an $\varepsilon$-restricted set of at least $n\varepsilon^{C_R\max(1,D)}$ vertices.
\end{corollary}

The order of the exponent is optimal: it must be at least $D-O(1)$, by the random graphs of Sun, Wang, and Zeng mentioned above and an argument of Fox and Sudakov \cite{FS08} (\cref{rem:rodl-optimal}). When $\varepsilon$ is sufficiently small in terms of $D$, an exponent of order $D$ also follows from \cref{thm:eh} by a general theorem of Buci\'c, Fox, and Pham \cite[Theorem~17]{BFP26}, while \cref{cor:rodl} has no such restriction.

R\"odl's theorem assumes that $H$ does not appear in the graph at all. Nikiforov \cite{Nik06} showed that it is enough that $H$ appears rarely, that is, that the graph has at most $\kappa n^{h}$ induced copies of $H$, where $h$ is the number of vertices of $H$ and $\kappa>0$ depends only on $H$ and $\varepsilon$. His conclusion is also stronger: the vertices can be partitioned into parts of nearly equal size, each of which is nearly homogeneous, and the number of parts is bounded in terms of $H$ and $\varepsilon$. In particular, any one of these parts is a nearly homogeneous set that contains a constant fraction of all vertices. This consequence is the \emph{single-set form} of Nikiforov's theorem \cite[Theorem~1.5]{FNSS25}, and it is the form that we consider here. It keeps his weaker assumption, but it asks for one large nearly homogeneous set instead of a partition of all the vertices.

In our setting, the role of $H$ is played by the graphs whose neighborhoods have VC dimension greater than $D$ and that are minimal, in the sense that no proper induced subgraph has this property. There are finitely many of them, and the neighborhoods of a graph have VC dimension at most $D$ exactly when the graph contains none of them as an induced subgraph. We prove the single-set form in this setting: a graph with few induced copies of these graphs still has an $\varepsilon$-restricted set of at least $n\varepsilon^{O(\max(1,D))}$ vertices (\cref{thm:nikiforov}). The precise assumption ensures that the expected number of such copies in a random sample of $\min\{m,n\}$ vertices is at most $1/2$, where $m=\varepsilon^{-O(\max(1,D))}$. Hence, with probability at least $1/2$, the sample contains none of them, and we can apply \cref{cor:rodl} to it and transfer the set that we find there back to the whole graph.

The same conclusion holds for every graph that can be turned into one whose neighborhoods have VC dimension at most $D$ by changing at most $\varepsilon^{O(\max(1,D))}n^2$ adjacencies (\cref{cor:edits}). For both of these relaxations, Buci\'c, Fox, and Pham \cite[Theorem~17 and Section~4]{BFP26} proved polynomial bounds in a more general setting. In our case, the exponents are linear in $\max(1,D)$, which is optimal up to a constant factor (\cref{rem:nik-optimal}).

\subsection{Proof Overview}\label{sec:overview}

In this subsection, we describe the proof of \cref{thm:main} informally. We may assume that $|\cH|\ge2$, so that $d=\VC(\cH)\ge1$, and that the domain is finite, since finitely many points suffice to distinguish the concepts of $\cH$. The basic idea is simple: inside a large class of small VC dimension, we build large patterns by repeatedly joining two smaller ones.

The proof proceeds in levels. At level $\ell$, we show that every large enough subclass of $\cH$ contains a smaller subclass $F$ together with a set $Y$ of at least $(7/4)^\ell$ \emph{selected} points, at each of which $F$ is not constant. The points are selected in such a way that many selected points force $F$ to contain a large pattern. At level zero, it suffices to take two distinct concepts and a point at which they differ. To go up one level, we join two pairs $(F_1,Y_1)$ and $(F_2,Y_2)$ from the previous level, and for this, the subclass that we start from has to be larger by a factor of $2^{O(d)}$, in a suitable measure of size. Hence, starting from $\cH$ itself, we obtain $\Omega(\log|\cH|/d)$ levels, counting level zero. On the other hand, the patterns in $\cH$ are bounded in terms of the star number and the threshold dimension, so there can be only $O(\log(1+\sn(\cH)+\Tdim(\cH)))$ levels. Comparing the two bounds gives \cref{thm:main}.

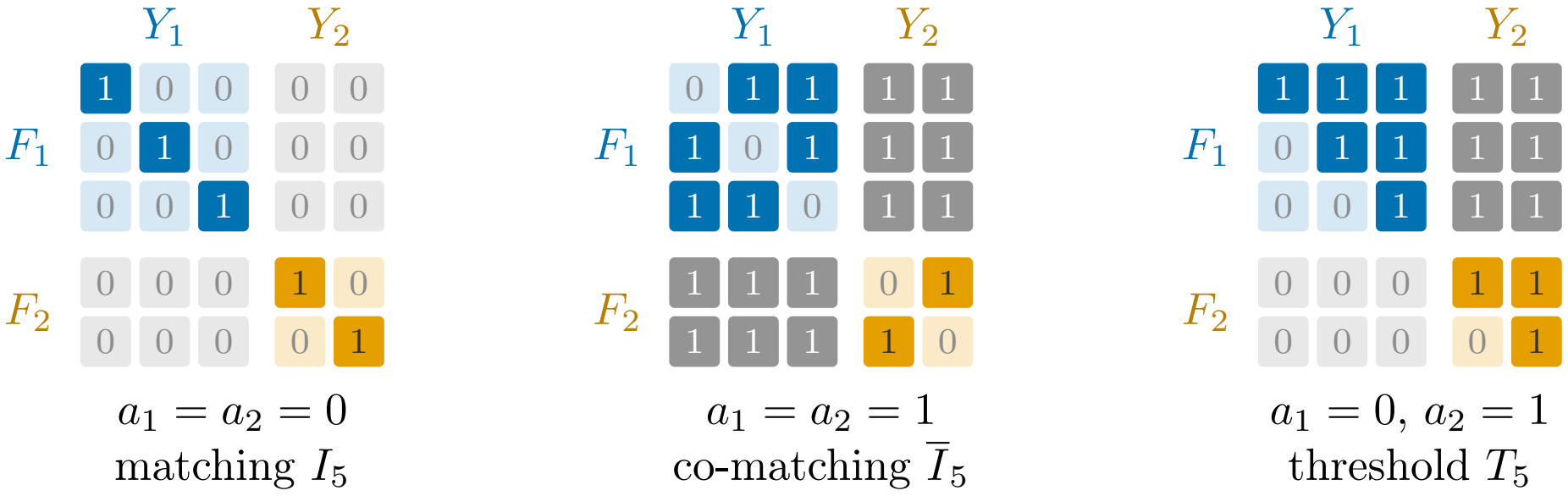
\begin{figure}[t]
\centering
\begin{tikzpicture}[x=0.46cm,y=0.46cm,font=\small,trim left=0.03cm,trim right=11.61cm]
\joinpanel{0cm}{{1,0,0,0,0},{0,1,0,0,0},{0,0,1,0,0},{0,0,0,1,0},{0,0,0,0,1}}{$a_1=a_2=0$}{matching $I_5$}
\joinpanel{4.6cm}{{0,1,1,1,1},{1,0,1,1,1},{1,1,0,1,1},{1,1,1,0,1},{1,1,1,1,0}}{$a_1=a_2=1$}{co-matching $\Ib_5$}
\joinpanel{9.2cm}{{1,1,1,1,1},{0,1,1,1,1},{0,0,1,1,1},{0,0,0,1,1},{0,0,0,0,1}}{$a_1=0$, $a_2=1$}{threshold $T_5$}
\end{tikzpicture}
\caption{Joining two subclasses. The rows shown are the concepts of $F_1$ and $F_2$ that witness the two diagonal patterns, of orders $3$ and $2$. The columns are the corresponding points of $Y_1$ and $Y_2$. Ones are solid and zeros pale. In the gray blocks, $F_1$ equals $a_2$ on $Y_2$ and $F_2$ equals $a_1$ on $Y_1$. In each panel, the two patterns join to form a pattern of order $5$ of the same kind.}
\label{fig:join}
\end{figure}

\paragraph{Joining two subclasses.}
We first explain how two patterns are joined. Let $F_1$ and $F_2$ be subclasses with selected sets $Y_1$ and $Y_2$, and consider the matrix of $F_1\cup F_2$ on $Y_1\cup Y_2$. The patterns of the two subclasses lie in its diagonal blocks, while the off-diagonal blocks record the values of $F_1$ on $Y_2$ and of $F_2$ on $Y_1$. To control these blocks, we require $F_2$ to be constant at every point of $Y_1$, and $F_1$ at every point of $Y_2$. Even then, the values of these constants decide which pattern grows. Suppose that $F_2$ takes the same value $a_1$ at all points of $Y_1$, and $F_1$ the same value $a_2$ at all points of $Y_2$. Writing $0$ and $1$ for constant blocks, we obtain the joined patterns
\[
\begin{pmatrix} I&0\\ 0&I \end{pmatrix},\qquad
\begin{pmatrix} \Ib&1\\ 1&\Ib \end{pmatrix},\qquad
\begin{pmatrix} T&1\\ 0&T \end{pmatrix}
\]
for $a_1=a_2=0$, for $a_1=a_2=1$, and for $a_1=0$ and $a_2=1$ (\cref{fig:join}). The case $a_1=1$ and $a_2=0$ is the same with the two sides exchanged.

For a subclass $F$ and a set $Y$ of points, let $\iota(F,Y)$, $\bar\iota(F,Y)$, and $\tau(F,Y)$ be the largest orders of the patterns $I$, $\Ib$, and $T$, respectively, with concepts in $F$ and points in $Y$. In each of the cases above, one of these three orders of the union is at least the sum of its values on the two sides, and the other two do not decrease. Hence the product $P(F,Y)=\iota(F,Y)\,\bar\iota(F,Y)\,\tau(F,Y)$ of the union is at least the sum of the products of the two sides. We track this product because no single order grows in this way in all of the cases.

In general, the value of $F_2$ at a point of $Y_1$ depends on the point, and we can join the patterns only on points with the same value. For this reason, the proof keeps an invariant for all subsets of the selected points: every $Y'\subseteq Y$ satisfies $|Y'|\le\beta P(F,Y')^2$, where $\beta$ depends only on the level.

To check the invariant for the union and a set $Y'\subseteq Y_1\cup Y_2$, we keep on each side the points of $Y'$ that receive the more frequent value. These are at least half of the points of $Y'$ on that side. Let $P$ be the product of the union on $Y'$. As we saw above, the products of the two sides on the points that we keep sum to at most $P$, so on one side the product is at most $P/2$. By the invariant, this side keeps at most $\beta(P/2)^2$ points, and hence it has at most $2\beta(P/2)^2=\beta P^2/2$ points in $Y'$: the square absorbs the factor of two lost by keeping only half of the points. On the other side, there is no need to discard any points. Its product on all of its points in $Y'$ is at most $P$, so it has at most $\beta P^2$ points in $Y'$. Hence the union satisfies the invariant with $3\beta/2$ in place of $\beta$ (\cref{lem:join}).

At level zero, all three orders are one, so the invariant holds with $\beta=1$, and at level $\ell$ it holds with $\beta=(3/2)^\ell$. Since there are at least $(7/4)^\ell$ selected points, we obtain $(7/4)^\ell\le|Y|\le(3/2)^\ell P(F,Y)^2$. Moreover, $\iota$ and $\bar\iota$ are at most $\sn(\cH)+1$, and $\tau$ is at most $\Tdim(\cH)$ (\cref{obs:star-orders}). Therefore, $(7/6)^\ell\le(\sn(\cH)+1)^4\,\Tdim(\cH)^2$, which bounds the number of levels as claimed above.

\paragraph{Finding subclasses that can be joined.}
Recall that two subclasses can be joined when each of them is constant at the points selected for the other. It is therefore easiest to join subclasses that vary on few points. A natural choice is a subclass of concepts that are close to each other, but closeness alone does not prevent one subclass from varying exactly at the points selected for another. Instead, we produce many candidates from the previous level, each a subclass with its selected points, and we use multiplicative weights to ensure that, at every point, only a small fraction of them vary.

Suppose that, for every probability distribution $\nu$ on the points, the previous level returns a candidate $(F,Y)$ that is \emph{light} under $\nu$. By this we mean that its \emph{region of disagreement} $\DIS(F)$, the set of points at which $F$ is not constant, has small $\nu$-measure. We start with mass one at every point. In each step, we let $\nu$ be the distribution proportional to the current masses, take a candidate that is light under $\nu$, and double the mass of every point in its region of disagreement. Since every candidate is light, the total mass grows only slowly, while the mass of a point doubles with every region of disagreement that contains it. No point can have more than the total mass, and hence, after enough candidates, every point lies in the regions of disagreement of fewer than one eighth of them.

\begin{figure}[t]
\centering
\begin{tikzpicture}[x=0.6cm,y=0.6cm,font=\small,trim left=0cm,trim right=8.4cm]
  \fill[figblue!16,rounded corners=5pt] (0.5,-0.45) rectangle (7.5,0.45);
  \fill[figorange!22,rounded corners=5pt] (5.5,-2.25) rectangle (13.5,-1.35);
  \node[figblue,anchor=south] at (4,0.5) {$\DIS(F_1)$};
  \node[figorangetext,anchor=north] at (9.5,-2.3) {$\DIS(F_2)$};
  \draw[figblue,dashed,semithick] (7,0) -- (7,-3.75);
  \draw[figorange,dashed,semithick] (6,0) -- (6,-3.75);
  \foreach \x in {0,...,14} {
    \fill[black!28] (\x,0) circle (1.5pt);
    \fill[black!28] (\x,-1.8) circle (1.5pt);
    \fill[black!28] (\x,-4) circle (1.5pt);
  }
  \foreach \x in {1,2,3,5,7} \fill[figblue] (\x,0) circle (3.6pt);
  \foreach \x in {6,9,10,12} \fill[figorange] (\x,-1.8) circle (3.6pt);
  \foreach \x in {6,7}
    \draw[black!55,line width=0.7pt] (\x-0.16,-4.16) -- (\x+0.16,-3.84) (\x-0.16,-3.84) -- (\x+0.16,-4.16);
  \foreach \x in {1,2,3,5} \fill[figblue] (\x,-4) circle (3.6pt);
  \foreach \x in {9,10,12} \fill[figorange] (\x,-4) circle (3.6pt);
  \node[figblue,anchor=east] at (-0.6,0) {$(F_1,Y_1)$};
  \node[figorangetext,anchor=east] at (-0.6,-1.8) {$(F_2,Y_2)$};
  \node[anchor=east] at (-0.6,-4) {$(F,Y)$};
  \node[anchor=north] at (7,-4.45) {$Y=\bigl(Y_1\setminus\DIS(F_2)\bigr)\cup\bigl(Y_2\setminus\DIS(F_1)\bigr)$};
\end{tikzpicture}
\caption{Pruning a pair of candidates. The three rows show the same points. Shading marks the regions of disagreement, and large dots mark the selected points. To form $(F,Y)$ with $F=F_1\cup F_2$, we discard each selected point at which the other subclass varies. Crosses mark the two discarded points.}
\label{fig:select}
\end{figure}
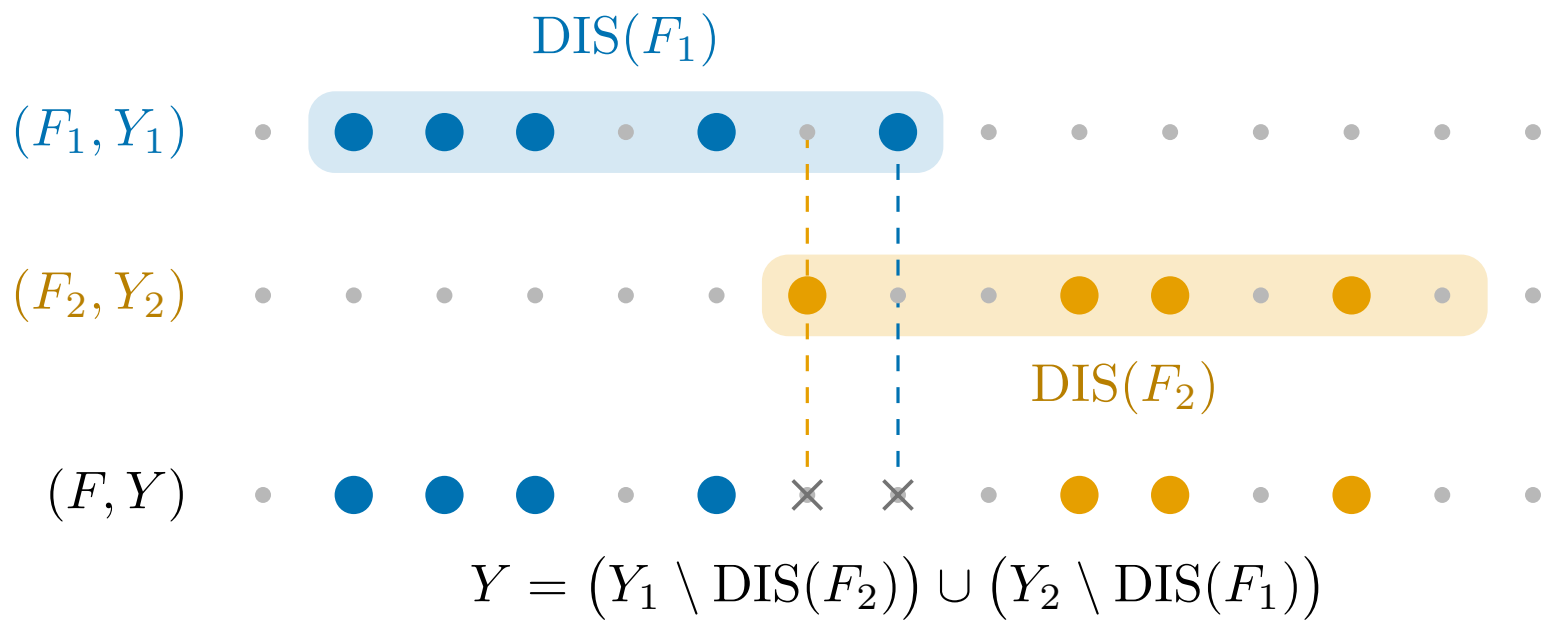

Now take any two of these candidates, and discard the selected points of each at which the other varies. A point selected for one candidate is discarded for fewer than one eighth of the choices of the other. Averaging over pairs, we therefore find two candidates that together keep more than $2\cdot\frac78=\frac74$ times as many points as a candidate has on average (\cref{fig:select}).

\paragraph{Weighted shattering and close concepts.}
We still have to explain why a light candidate exists for every $\nu$. To this end, each level is proved for an arbitrary weight $w\colon\cX\to[0,\infty)$ on the points. We define the $w$-distance between two concepts as the total weight of the points at which they differ. A level starts from a large enough subclass $A$ whose concepts are pairwise at $w$-distance $O(d)$, and it returns a candidate $(F,Y)$ with $F\subseteq A$ and with a region of disagreement of weight $O(d)$. To obtain a candidate that is light under $\nu$, we apply the previous level with the weight $\gamma(w+d\nu)$ in place of $w$, where $\gamma$ is a large constant. A region of weight $O(d)$ under the new weight has $\nu$-measure $O(1/\gamma)$ and $w$-weight $O(d/\gamma)$.

When we join two such candidates, the region of disagreement of the union again has $w$-weight $O(d)$, with the same constant at every level. Indeed, fix one concept in $F_1$ and one in $F_2$. Outside $\DIS(F_1)\cup\DIS(F_2)$, the union varies exactly at the points where these two concepts differ. These points have total weight $O(d)$, since both concepts belong to $A$, and the two regions themselves add only a small fraction of $d$.

However, the concepts of $A$ need not be close under the new weight. Before we apply the previous level, we therefore have to pass to a subclass of close concepts, and we want to lose only a factor of $2^{O(d)}$ in size. This is not always possible if we measure size by the number of concepts, since a large class can have all its concepts far apart. Instead, we measure the size of a subclass $F$ by the ratio
\[
R_w(F)=\frac{|F|}{Z_w(F)^3},\qquad\text{where}\qquad Z_w(F)=\sum_{S\text{ shattered by }F}\ \prod_{x\in S}w(x).
\]
Thus $Z_w(F)$ counts the sets shattered by $F$, each with the product of the weights of its points. The empty set always counts as one, and for $w=0$ it is the only set that contributes, so $R_0(F)=|F|$.

To see why this ratio helps, let $F$ be a subclass of maximum ratio. We claim that at least half of its concepts are close to each other. Consider first a point $x$ that splits $F$ into two halves of equal size, according to the label of $x$. Neither half has a larger ratio than $F$, so the value of $Z_w$ on each half is at least $2^{-1/3}Z_w(F)$, and the two values add up to more than $\frac32Z_w(F)$. This is where we use the third power, since without it we would only know that they add up to at least $Z_w(F)$. The excess comes from the sets $S$ that are shattered by both halves, and for each of them, $F$ also shatters $S\cup\{x\}$. It follows that the shattered sets that contain $x$ contribute at least a fraction $w(x)/2$ of $Z_w(F)$.

Let us now sum these contributions over all points $x$. Every shattered set is counted once for each of its points, and hence at most $d$ times. Therefore, the points that split $F$ into two equal halves have total weight at most $2d$. A similar argument applies to the points that split $F$ unevenly, and it shows that the concepts of $F$ lie, on average, within $w$-distance $d$ of their majority vote. Hence at least half of the concepts are within $w$-distance $2d$ of it. These concepts are close to each other, and together they keep at least half of the ratio (\cref{lem:close}). In particular, if all concepts of a class are far apart, then its ratio is at most two, no matter how large the class is.

Finally, changing the weight from $w$ to $\gamma(w+d\nu)$ multiplies $Z_w(F)$ by at most $2^{O(d)}$ for every subclass $F$, since shattered sets have at most $d$ points and the added weight $d\nu$ is only $d$ in total (\cref{lem:reweight}). Therefore, going down one level costs a factor of $2^{O(d)}$ in the ratio. We start with the zero weight, for which all distances are zero and the ratio of $\cH$ is $|\cH|$. At level zero, a ratio larger than one suffices, since the subclass then contains two distinct concepts. This gives $\Omega(\log|\cH|/d)$ levels, and comparing with the upper bound on the number of levels completes the proof.

\subsection{Additional Related Work}\label{sec:related}

We now compare our techniques with those of earlier work. Our use of weighted shattering in \cref{lem:close} is based on the inductive step of the classical proofs of the Sauer--Shelah--Perles Lemma: if the concepts of a class that equal zero at a point $x$ and those that equal one at $x$ both shatter a set $S$, then the class shatters $S\cup\{x\}$. Weighted forms of this observation appear in sequential prediction with abstention. Goel, Hanneke, Moran, and Shetty \cite[Appendix~B.1 of the proceedings version]{GHMS23} used this observation for shattered sets of a fixed size, with probability weights. Blanchard~et~al.\ \cite[Definition~5.1 and Lemma~B.2]{BEGNY26} used a weighted sum over all shattered sets of past examples. Up to notation, this sum is our $Z_w$, with $w(x)$ the total weight of the occurrences of $x$. Their learners abstain when both labels of the current point keep a large fraction of this sum, while in our proof the same sum finds subclasses of close concepts.

The choice of two candidates by doubling weights follows the iterative reweighting of Chazelle and Welzl \cite{CW89} and Welzl \cite{Wel92}. For a set of points and a family of sets, called ranges, they build a spanning tree on the points such that every range separates the endpoints of only a few edges. To this end, they repeatedly connect two points that are separated by ranges of small total weight, and then increase the weight of every range that separates them. In our setting, a candidate corresponds to an edge, and a point of the domain corresponds to a range.

For bipartite patterns, Hons \cite{Hon26} deduces his theorem from the Erd\H{o}s--Hajnal theorem for graphs of bounded VC dimension. He applies the latter twice to a suitable square matrix, once for the entries above the diagonal and once for those below it. The resulting exponent depends on both the primal and the dual VC dimensions. Our proof tracks the product of the three pattern orders and uses only the primal VC dimension.

For general graphs, the earlier Erd\H{o}s--Hajnal bounds for graphs of bounded VC dimension \cite{FPS19,NSS25,SWZ26} start from the \emph{ultra-strong regularity lemma}, which partitions the vertices of such a graph into parts such that almost all pairs of parts are nearly complete or nearly empty. Sun, Wang, and Zeng \cite{SWZ26} refine the argument of Nguyen, Scott, and Seymour \cite{NSS25} by an induction on the VC dimension. R\"odl and Nikiforov used Szemer\'edi's regularity lemma, which holds for all graphs, in their original proofs. Fox and Sudakov \cite{FS08} later proved both results without it, and the argument of Buci\'c, Fox, and Pham \cite{BFP26} avoids regularity as well. Our proofs of \cref{thm:eh,cor:rodl,thm:nikiforov} use no regularity lemma either.

Finally, for unavoidable traces, the doubly exponential bounds of Balogh and Bollob\'as \cite{BB05} and of Balogh, Keevash, and Sudakov \cite{BKS05} come from recursive and Ramsey-type arguments. Anstee and Lu \cite{AL14} used an inductive decomposition and multicolor Ramsey numbers. Our bound passes through the VC dimension instead.

\subsection{Organization}\label{sec:organization}

\Cref{sec:proof} proves \cref{thm:main}, and \cref{rem:one-inclusion} gives a second proof through one-inclusion graphs. \Cref{sec:dimensions} proves \cref{prop:sharp}, recovers the polynomial growth in the Sauer--Shelah--Perles Lemma (\cref{cor:sauer}), derives a version of Haussler's packing bound (\cref{prop:packing}), and establishes our results on the eluder and Littlestone dimensions (\cref{cor:eluder,prop:centered,thm:littlestone}). \Cref{sec:equiv} proves \cref{thm:ramsey} and its equivalence with \cref{thm:main}. \Cref{sec:graphs} adapts the proof of \cref{thm:main} to graphs. It proves \cref{thm:eh,cor:rodl}, extends \cref{cor:rodl} to graphs that are close in edit distance to the family of graphs whose neighborhoods have VC dimension at most $D$, or that have few forbidden induced subgraphs (\cref{cor:edits,thm:nikiforov}), and shows that the exponents in the R\"odl and Nikiforov bounds have the optimal order in $D$ (\cref{rem:rodl-optimal,rem:nik-optimal}). \Cref{sec:traces} proves \cref{thm:traces}, also in the original formulation of Balogh and Bollob\'as with chains. It then bounds the order of the patterns that $n$ distinct concepts must contain (\cref{cor:unrestricted}) and extends \cref{thm:traces} to larger alphabets (\cref{thm:multicolour}).

\section{The Cardinality Bound}\label{sec:proof}

In this section we prove \cref{thm:main}, following the outline in \cref{sec:overview}. \Cref{sec:close} introduces weighted counts of shattered sets and uses them to find subclasses of close concepts. We show how to join two subclasses in \cref{sec:join}, select points level by level in \cref{sec:select}, and complete the proof in \cref{sec:proof-main}.

We begin by reducing \cref{thm:main} to finite domains. If $|\cH|=1$, there is nothing to prove, since the right-hand side of the bound is at least one. Otherwise, for each pair of distinct concepts $h,g\in\cH$, choose a point at which they differ. Let $\cX'$ be the set of chosen points. Then $\cX'$ is finite, and $\lvert \cH\!\upharpoonright_{\cX'}\rvert=|\cH|$, since any two distinct concepts still differ at a point of $\cX'$. Moreover, for every nonempty $F\subseteq\cH$ and every $Y\subseteq\cX$, the restriction $F\!\upharpoonright_Y$ has VC dimension, star number, and threshold dimension at most those of $\cH$. Indeed, replacing each concept $h\!\upharpoonright_Y$ in a witness for $F\!\upharpoonright_Y$ by $h$ gives a witness for $\cH$ on the same points. Since the right-hand side of \cref{thm:main} is nondecreasing in each of the three parameters, it suffices to prove the theorem for $\cH\!\upharpoonright_{\cX'}$.

Throughout \cref{sec:close,sec:join,sec:select}, we therefore assume that the domain $\cX$ is finite, and we let $d\ge1$ be an integer such that every set shattered by $\cH$ has at most $d$ points. In the proof of \cref{thm:main}, $d$ is the VC dimension of $\cH$, but the lemmas below use only this upper bound.

\subsection{Weighted Shattering and Close Concepts}\label{sec:close}

To find subclasses that we can join, we measure distances between concepts by assigning weights to the points. These weights change from level to level. A \emph{weight} is a function $w:\cX\to[0,\infty)$, and we write $w(Y)=\sum_{x\in Y}w(x)$ for $Y\subseteq\cX$. In particular, a probability distribution $\nu$ on $\cX$ is a weight with $\nu(\cX)=1$. The \emph{$w$-distance} between two functions $h,g\in\{0,1\}^{\cX}$ is the weight of the set of points at which they differ,
\[
\rho_w(h,g)=w\bigl(\{x\in\cX:h(x)\ne g(x)\}\bigr),
\]
which defines a pseudometric on $\{0,1\}^{\cX}$. The \emph{$w$-diameter} of a nonempty $F\subseteq\cH$ is $\diam_w(F)=\max_{h,g\in F}\rho_w(h,g)$.

We compare the number of concepts in a subclass with a weighted count of its shattered sets. For $F\subseteq\cH$, let
\[
Z_w(F)=\sum_{S\text{ shattered by }F}\ \prod_{x\in S}w(x)
\qquad\text{and}\qquad
R_w(F)=\frac{|F|}{Z_w(F)^3}\quad\text{if }F\neq\emptyset,
\]
where the empty product is one. We call $R_w(F)$ the \emph{ratio} of $F$. The count $Z_w$ is monotone under inclusion, and $Z_w(\emptyset)=0$. For nonempty $F$, the empty set contributes one, so $Z_w(F)\ge1$ and $R_w(F)\le|F|$. At zero weight this is the only contribution, giving $Z_0(F)=1$ and $R_0(F)=|F|$. For $x\in\cX$ and $a\in\{0,1\}$, we write $F_{x,a}=\{h\in F:h(x)=a\}$.

The selection in \cref{sec:select} needs subclasses of small diameter. The next lemma shows that we can pass to such a subclass while retaining at least half the ratio.

\begin{lemma}\label{lem:close}
Let $w$ be a weight, and let $A\subseteq\cH$ be nonempty. Then there is a nonempty $B\subseteq A$ such that $\diam_w(B)\le4d$ and $R_w(B)\ge R_w(A)/2$.
\end{lemma}

\begin{proof}
Since $A$ is finite, we may choose a nonempty $F\subseteq A$ maximizing $R_w(F)$. Then $R_w(F)\ge R_w(A)$, and $R_w(G)\le R_w(F)$ for every nonempty $G\subseteq F$. We will show that the average $w$-distance from the concepts of $F$ to their majority vote is at most $d$. For $x\in\cX$, let $p_x=\min_{a}|F_{x,a}|/|F|$ be the fraction of $F$ in the smaller of the two parts $F_{x,0}$ and $F_{x,1}$.

Fix a point $x$. For each $a\in\{0,1\}$, we have $Z_w(F_{x,a})\ge(|F_{x,a}|/|F|)^{1/3}\,Z_w(F)$. Indeed, both sides vanish if $F_{x,a}$ is empty, and otherwise this inequality is equivalent to $R_w(F_{x,a})\le R_w(F)$. Since the two parts contain the fractions $p_x$ and $1-p_x$ of $F$, it follows that
\[
Z_w(F_{x,0})+Z_w(F_{x,1})\ge \bigl(p_x^{1/3}+(1-p_x)^{1/3}\bigr)\,Z_w(F)\ge (1+p_x)\,Z_w(F),
\]
where the last inequality holds because $p_x\le1/2$ and the function $p\mapsto p^{1/3}+(1-p)^{1/3}-1-p$ is concave on $[0,1]$, vanishes at $p=0$, and is positive at $p=1/2$ (as $2^{2/3}>3/2$).

On the other hand, every set shattered by $F_{x,0}$ or by $F_{x,1}$ is also shattered by $F$. If both parts shatter $S$, then $x\notin S$, since each part is constant at $x$. Moreover, $F$ shatters $S\cup\{x\}$, since every pattern on $S$ occurs with both values at $x$. Thus, $Z_w(F_{x,0})+Z_w(F_{x,1})$ is at most $Z_w(F)$ plus the sum of $\prod_{y\in S}w(y)$ over the sets $S$ shattered by both parts, as these are the only sets counted twice. Comparing with the last display, this sum is at least $p_x\,Z_w(F)$. Multiplying by $w(x)$ and noting that the sets $S\cup\{x\}$ are distinct as $S$ varies, we obtain
\[
w(x)\,p_x\,Z_w(F)\le\sum_{\substack{S\text{ shattered by }F\\ x\in S}}\ \prod_{y\in S}w(y).
\]
Summing over all $x\in\cX$ counts each set $S$ shattered by $F$ exactly $|S|\le d$ times on the right-hand side. Dividing by $Z_w(F)\ge1$, we conclude that
\[
\sum_{x\in\cX}w(x)\,p_x\le d.
\]

Now let $\mathrm{maj}_F\in\{0,1\}^{\cX}$ be the majority vote of $F$, so that $\mathrm{maj}_F(x)$ is a value $a$ maximizing $|F_{x,a}|$, with ties broken arbitrarily. At each point $x$, exactly $p_x|F|$ concepts of $F$ differ from $\mathrm{maj}_F$, and therefore $\sum_{h\in F}\rho_w(h,\mathrm{maj}_F)=|F|\sum_{x}w(x)\,p_x\le d|F|$. By Markov's inequality, the set $B=\{h\in F:\rho_w(h,\mathrm{maj}_F)\le2d\}$ contains at least half of the concepts of $F$, and in particular it is nonempty. For all $h,g\in B$, the triangle inequality gives $\rho_w(h,g)\le\rho_w(h,\mathrm{maj}_F)+\rho_w(\mathrm{maj}_F,g)\le4d$. Finally, $Z_w(B)\le Z_w(F)$ since $B\subseteq F$, and therefore
\[
R_w(B)\ge \frac{|F|/2}{Z_w(F)^3}=\frac{R_w(F)}{2}\ge \frac{R_w(A)}{2},
\]
as required.
\end{proof}

In \cref{sec:select}, the weight changes from one level to the next: we add $d$ times a probability distribution and multiply the result by a constant. The next lemma shows that such a change costs only a factor $2^{O(d)}$ in the ratio.

\begin{lemma}\label{lem:reweight}
Let $w$ be a weight.
\begin{enumerate}[label=(\roman*)]
\item For every weight $v$, every real $\gamma\ge1$, and every $A\subseteq\cH$,
\begin{equation}\label{eq:reweight}
Z_{\gamma(w+v)}(A)\le \gamma^{d}e^{v(\cX)}\,Z_w(A).
\end{equation}
\item Let $\nu$ be a probability distribution on $\cX$, and let $u=256(w+d\nu)$. Then every nonempty $A\subseteq\cH$ contains a nonempty $B$ such that $\diam_u(B)\le4d$ and $R_u(B)\ge2^{-31d}\,R_w(A)$.
\end{enumerate}
\end{lemma}

\begin{proof}
(i) Let $S$ be a set shattered by $A$. Expanding the product, and using $|S|\le d$ and $\gamma\ge1$, we have
\[
\prod_{x\in S}\gamma\bigl(w(x)+v(x)\bigr)\le \gamma^{d}\sum_{S'\subseteq S}\ \prod_{x\in S'}w(x)\prod_{x\in S\setminus S'}v(x).
\]
Every $S'\subseteq S$ is also shattered by $A$, and $S$ is determined by the pair $(S',S\setminus S')$. Therefore, summing over all sets $S$ shattered by $A$, we obtain
\[
Z_{\gamma(w+v)}(A)\le \gamma^d\sum_{S'\text{ shattered by }A}\ \prod_{x\in S'}w(x)\sum_{U\subseteq\cX}\ \prod_{x\in U}v(x)=\gamma^d\,Z_w(A)\prod_{x\in\cX}\bigl(1+v(x)\bigr),
\]
and \eqref{eq:reweight} follows since $1+v(x)\le e^{v(x)}$ for every $x$.

(ii) By (i) with $\gamma=256$ and $v=d\nu$, whose total weight is $d$, we have $Z_u(A)\le(256e)^d\,Z_w(A)$, that is, $R_u(A)\ge R_w(A)/(256e)^{3d}$. By \cref{lem:close} for the weight $u$, there is a nonempty $B\subseteq A$ with $\diam_u(B)\le4d$ and
\[
R_u(B)\ge \frac{R_u(A)}{2}\ge \frac{R_w(A)}{2(256e)^{3d}}\ge 2^{-31d}\,R_w(A),
\]
where the last inequality holds because $(256e)^3=2^{24}e^3<2^{29}$ and $d\ge1$.
\end{proof}

\begin{remark}\label{rem:repeated}
The properties of $Z_w$ listed above and the conclusions of \cref{lem:close} and \cref{lem:reweight} hold with the same proofs for finite indexed families of concepts, in which a concept may appear several times. We take subfamilies by restricting the index set and measure their size by the number of indices. As before, $d\ge1$ is any integer that bounds the size of every set shattered by the family. Indeed, shattering, and hence $Z_w$, depends only on the set of concepts in a family, while the proof of \cref{lem:close} counts each concept with its multiplicity. \Cref{sec:graphs} uses this for families indexed by the vertices of a graph.
\end{remark}

\subsection{Joining Two Subclasses}\label{sec:join}

We now turn to the matrices $I_q$, $\Ib_q$, and $T_q$ of \cref{sec:bipartite-intro}, which we use to bound the number of selected points. For $F\subseteq\cH$ and $Y\subseteq\cX$, we say that $F$ \emph{contains} a matrix $M$ on $Y$ if there is a copy of $M$ with concepts in $F$ and points in $Y$. Let $\iota(F,Y)$, $\bar\iota(F,Y)$, and $\tau(F,Y)$ be the largest orders $q$ for which $F$ contains $I_q$, $\Ib_q$, and $T_q$ on $Y$, respectively. We define the \emph{pattern product} of $F$ on $Y$ by
\[
P(F,Y)=\iota(F,Y)\,\bar\iota(F,Y)\,\tau(F,Y).
\]
Since a copy of a $q\times q$ matrix uses $q$ distinct points of $Y$, each order is at most $|Y|$. Moreover, each order, and hence the pattern product, does not decrease when $F$ or $Y$ is enlarged. By definition, $\tau(\cH,\cX)=\Tdim(\cH)$. The following observation, valid for every concept class, bounds the other two orders in terms of the star number.

\begin{observation}\label{obs:star-orders}
If $\cH$ contains $I_q$ or $\Ib_q$ on $\cX$ for some $q\ge1$, then $\sn(\cH)\ge q-1$. In particular, $\iota(\cH,\cX)\le\sn(\cH)+1$ and $\bar\iota(\cH,\cX)\le\sn(\cH)+1$, and every $F\subseteq\cH$ and $Y\subseteq\cX$ satisfy $P(F,Y)\le(\sn(\cH)+1)^2\,\Tdim(\cH)$.
\end{observation}

\begin{proof}
Let $h_1,\ldots,h_q$ and $x_1,\ldots,x_q$ form a copy of $I_q$ in $\cH$. For all $i,j\in\{1,\ldots,q-1\}$, we have $h_q(x_j)=0$ and $h_i(x_j)=\mathbf 1\{i=j\}$, so $h_i(x_j)\ne h_q(x_j)$ if and only if $i=j$. Thus, $h_q$ is the center of a star of order $q-1$ with rays $h_1,\ldots,h_{q-1}$ on the points $x_1,\ldots,x_{q-1}$, and hence $\sn(\cH)\ge q-1$. The same argument applies to a copy of $\Ib_q$, where $h_q(x_j)=1$ and $h_i(x_j)=\mathbf 1\{i\ne j\}$ for all $i,j\le q-1$. The last assertion follows since the pattern product does not decrease when $F$ or $Y$ is enlarged, and $\tau(\cH,\cX)=\Tdim(\cH)$.
\end{proof}

The points that we select for a subclass $F$ lie in its \emph{region of disagreement}
\[
\DIS(F)=\{x\in\cX:h(x)\ne g(x)\text{ for some }h,g\in F\},
\]
and we bound the size of each subset of the selected points in terms of its own pattern product. For $\beta>0$, we say that a set $Y\subseteq\cX$ is \emph{$\beta$-bounded} for $F$ if $Y\subseteq\DIS(F)$ and
\[
|Y'|\le \beta\,P(F,Y')^2\qquad\text{for every }Y'\subseteq Y.
\]
Every subset of a $\beta$-bounded set for $F$ is again $\beta$-bounded for $F$, so selected points can be discarded freely.

The next lemma is the joining rule. It shows that two subclasses can be joined when the concepts of each of them agree at every point selected for the other, at the cost of a factor $3/2$ in $\beta$ (see also \cref{fig:join}).

\begin{lemma}\label{lem:join}
Let $\beta>0$ and $F_1,F_2\subseteq\cH$, and let $Y_1$ and $Y_2$ be $\beta$-bounded for $F_1$ and $F_2$, respectively. Suppose that $Y_1\cap\DIS(F_2)=\emptyset$ and $Y_2\cap\DIS(F_1)=\emptyset$. Then $Y_1$ and $Y_2$ are disjoint, and $Y_1\cup Y_2$ is $\frac32\beta$-bounded for $F_1\cup F_2$.
\end{lemma}

\begin{proof}
Since $Y_1\subseteq\DIS(F_1)$ and $Y_2\cap\DIS(F_1)=\emptyset$, the sets $Y_1$ and $Y_2$ are disjoint. Moreover, $Y_1\cup Y_2\subseteq\DIS(F_1)\cup\DIS(F_2)\subseteq\DIS(F_1\cup F_2)$. Now fix $Y\subseteq Y_1\cup Y_2$, and let $P=P(F_1\cup F_2,Y)$. We need to show that $|Y|\le\frac32\beta P^2$. If $Y\subseteq Y_i$ for some $i$, then $|Y|\le\beta P(F_i,Y)^2\le\beta P^2$, so we may assume that $Y$ meets both $Y_1$ and $Y_2$.

The concepts of $F_2$ agree at every point of $Y\cap Y_1$, since $Y_1\cap\DIS(F_2)=\emptyset$. Splitting $Y\cap Y_1$ according to their common value, we find a bit $a_1\in\{0,1\}$ and a set $Y_1'\subseteq Y\cap Y_1$ with $|Y_1'|\ge|Y\cap Y_1|/2$ such that every concept of $F_2$ equals $a_1$ on $Y_1'$. Similarly, there are a bit $a_2$ and a set $Y_2'\subseteq Y\cap Y_2$ with $|Y_2'|\ge|Y\cap Y_2|/2$ such that every concept of $F_1$ equals $a_2$ on $Y_2'$. For $i\in\{1,2\}$, let $P_i=P(F_i,Y_i')$.

We claim that $P_1+P_2\le P$. Let $M$ be one of the three patterns $I$, $\Ib$, and $T$. For $i\in\{1,2\}$, take a copy of $M_{q_i}$ in $F_i$ on $Y_i'$, where $q_i$ is the corresponding order of $F_i$ on $Y_i'$. The points of the two copies are distinct, since $Y_1'$ and $Y_2'$ are disjoint, and they lie in $Y$. Listing the concepts and points of one copy before those of the other gives a matrix with diagonal blocks $M_{q_1}$ and $M_{q_2}$. Its off-diagonal blocks are constant, since the concepts of $F_1$ equal $a_2$ at the points of $Y_2'$, and the concepts of $F_2$ equal $a_1$ at the points of $Y_1'$. We take $M=I$ if $a_1=a_2=0$ and $M=\Ib$ if $a_1=a_2=1$. If $a_1\ne a_2$, we take $M=T$ and list first the copy from $F_i$ with $a_i=0$. Writing $0$ and $1$ for constant blocks, we obtain the matrices
\[
\begin{pmatrix} I&0\\0&I \end{pmatrix},\qquad
\begin{pmatrix}\Ib&1\\1&\Ib\end{pmatrix},\qquad
\begin{pmatrix} T&1\\0&T\end{pmatrix},
\]
which are $I_{q_1+q_2}$, $\Ib_{q_1+q_2}$, and $T_{q_1+q_2}$, respectively. Hence, if $a_1=a_2=0$, then $\iota(F_1\cup F_2,Y)\ge\iota(F_1,Y_1')+\iota(F_2,Y_2')$, and since the other two orders do not decrease when $F$ or $Y$ is enlarged,
\[
P\ge \bigl(\iota(F_1,Y_1')+\iota(F_2,Y_2')\bigr)\,\bar\iota(F_1\cup F_2,Y)\,\tau(F_1\cup F_2,Y)\ge P_1+P_2.
\]
The other two cases are the same with the roles of the three orders exchanged. This proves the claim.

By the claim and by symmetry, we may assume that $P_1\le P/2$. Since $Y_1'\subseteq Y_1$ and $Y_1$ is $\beta$-bounded for $F_1$, we have
\[
|Y\cap Y_1|\le 2|Y_1'|\le 2\beta P_1^2\le \tfrac12\beta P^2.
\]
Since $Y\cap Y_2\subseteq Y_2$, we also have $|Y\cap Y_2|\le\beta P(F_2,Y\cap Y_2)^2\le\beta P^2$. As $Y_1$ and $Y_2$ are disjoint, it follows that $|Y|=|Y\cap Y_1|+|Y\cap Y_2|\le\frac32\beta P^2$, as required.
\end{proof}

\subsection{Selecting Points}\label{sec:select}

We select points level by level. At level $\ell$ we start with a class $A$ of $w$-diameter at most $4d$ and ratio $R_w(A)>2^{31d\ell}$. The next lemma gives a subclass with a $(3/2)^\ell$-bounded set of at least $(7/4)^\ell$ points. It also bounds the weight of the region of disagreement, so that we can apply \cref{lem:join} at the next level without discarding too many of the selected points.

\begin{lemma}\label{lem:select}
Let $\ell\ge0$ be an integer, let $w$ be a weight, and let $A\subseteq\cH$ be nonempty with $\diam_w(A)\le4d$ and $R_w(A)>2^{31d\ell}$. Then there are $F\subseteq A$ and $Y\subseteq\cX$ such that $w(\DIS(F))\le8d$, $|Y|\ge(7/4)^\ell$, and $Y$ is $(3/2)^\ell$-bounded for $F$.
\end{lemma}

\begin{proof}
The proof proceeds by induction on $\ell$, simultaneously for all weights $w$ and all subclasses $A$, since both the weight and the subclass may change in the induction step.

\medskip
\noindent\textbf{Base case: $\ell=0$.}
Since $|A|\ge R_w(A)>1$, the subclass $A$ contains two distinct concepts $h$ and $g$. Let $x$ be a point with $h(x)\ne g(x)$, and take $F=\{h,g\}$ and $Y=\{x\}$. Then $|Y|=1$ and $w(\DIS(F))=\rho_w(h,g)\le\diam_w(A)\le4d$. Since $h$ and $g$ realize both labels at $x$, we have $Y\subseteq\DIS(F)$ and $F$ contains $I_1=T_1=(1)$ and $\Ib_1=(0)$ on $Y$. Hence $P(F,\{x\})\ge1$, and $Y$ is $1$-bounded for $F$.

\medskip
\noindent\textbf{Induction step: $\ell\ge1$.}
Assume that the statement holds for $\ell-1$, and fix $w$ and $A$ as in the lemma. We first use the induction hypothesis to build candidates for the two subclasses to be joined.

\begin{claim}\label{cl:candidates}
For every probability distribution $\nu$ on $\cX$, there are $F'\subseteq A$ and a $(3/2)^{\ell-1}$-bounded set $Y'$ for $F'$ such that $|Y'|\ge(7/4)^{\ell-1}$,
\[
w(\DIS(F'))\le\frac{d}{32},\qquad\text{and}\qquad \nu(\DIS(F'))\le\frac{1}{32}.
\]
\end{claim}

\begin{proof}
Let $u=256(w+d\nu)$. By \cref{lem:reweight}(ii), there is a nonempty $B\subseteq A$ with $\diam_u(B)\le4d$ and $R_u(B)\ge2^{-31d}\,R_w(A)>2^{31d(\ell-1)}$. The induction hypothesis, applied with the weight $u$ to the subclass $B$, gives $F'\subseteq B$ and a $(3/2)^{\ell-1}$-bounded set $Y'$ for $F'$ with $|Y'|\ge(7/4)^{\ell-1}$ and $u(\DIS(F'))\le8d$. Since $u(\DIS(F'))=256\,w(\DIS(F'))+256d\,\nu(\DIS(F'))$, both inequalities follow.
\end{proof}

We call a pair $(F',Y')$ as in \cref{cl:candidates} a \emph{candidate} for $\nu$.

\paragraph{Doubling.}
Next we choose $N$ candidates one after another, where $N$ is a positive integer such that $|\cX|(33/32)^N<2^{N/8}$. Such an $N$ exists since $(33/32)^8<e^{1/4}<2$. Let $\nu_1$ be the uniform distribution on $\cX$. For $i=1,\ldots,N$, let $(F_i,Y_i)$ be a candidate for $\nu_i$, and let $\nu_{i+1}$ be obtained from $\nu_i$ by doubling the mass of each point of $\DIS(F_i)$ and normalizing. That is, $\nu_{i+1}(x)=2\nu_i(x)/(1+\nu_i(\DIS(F_i)))$ for every $x\in\DIS(F_i)$, and $\nu_{i+1}(x)=\nu_i(x)/(1+\nu_i(\DIS(F_i)))$ for every other point $x$.

We claim that every point lies in $\DIS(F_i)$ for fewer than $N/8$ indices $i$. To see this, fix $x\in\cX$, and let $\kappa(x)$ be the number of indices $i\in\{1,\ldots,N\}$ with $x\in\DIS(F_i)$. It follows from the definition of $\nu_2,\ldots,\nu_{N+1}$ that
\[
1\ge \nu_{N+1}(x)=\frac{2^{\kappa(x)}}{|\cX|}\prod_{i=1}^{N}\frac{1}{1+\nu_i(\DIS(F_i))}\ge \frac{2^{\kappa(x)}}{|\cX|}\Bigl(\frac{32}{33}\Bigr)^{N},
\]
where the last inequality holds because $\nu_i(\DIS(F_i))\le1/32$ by \cref{cl:candidates}. Thus, $2^{\kappa(x)}\le|\cX|(33/32)^N$, which is less than $2^{N/8}$ by the choice of $N$, and so $\kappa(x)<N/8$, as claimed.

\paragraph{Joining two candidates.}
For $i,j\in\{1,\ldots,N\}$, let $Y_{ij}=Y_i\setminus\DIS(F_j)$ be the set of points selected for $F_i$ at which the concepts of $F_j$ agree (see also \cref{fig:select}). Fix $i$. Each $x\in Y_i$ lies in $Y_{ij}$ for $N-\kappa(x)>\frac78N$ choices of $j$. Summing over $x\in Y_i$ gives $\sum_{j=1}^N|Y_{ij}|>\frac78N|Y_i|$. Since exchanging $i$ and $j$ leaves the sum over all pairs unchanged, we obtain
\[
\sum_{i,j=1}^{N}\bigl(|Y_{ij}|+|Y_{ji}|\bigr)>\frac74N\sum_{i=1}^{N}|Y_i|\ge N^2\Bigl(\frac74\Bigr)^{\ell},
\]
so some pair $(i,j)$ satisfies $|Y_{ij}|+|Y_{ji}|>(7/4)^\ell$. Let $F=F_i\cup F_j$, a subclass of $A$, and let $Y=Y_{ij}\cup Y_{ji}$. As a subset of $Y_i$, the set $Y_{ij}$ is $(3/2)^{\ell-1}$-bounded for $F_i$, and $Y_{ij}\cap\DIS(F_j)=\emptyset$ by definition. The same holds with $i$ and $j$ exchanged. Hence, by \cref{lem:join}, the sets $Y_{ij}$ and $Y_{ji}$ are disjoint and $Y$ is $(3/2)^\ell$-bounded for $F$. In particular, $|Y|=|Y_{ij}|+|Y_{ji}|>(7/4)^\ell$.

\paragraph{The region of disagreement.}
The subclasses $F_i$ and $F_j$ are nonempty, since $Y_i$ and $Y_j$ are nonempty subsets of $\DIS(F_i)$ and $\DIS(F_j)$. Fix $h\in F_i$ and $g\in F_j$. Outside $\DIS(F_i)\cup\DIS(F_j)$, the union disagrees exactly where $h$ and $g$ differ. Thus,
\[
\DIS(F)\subseteq\DIS(F_i)\cup\DIS(F_j)\cup\{x\in\cX:h(x)\ne g(x)\},
\]
and therefore $w(\DIS(F))\le\frac{d}{32}+\frac{d}{32}+\rho_w(h,g)\le\frac{d}{16}+4d\le8d$, where we used \cref{cl:candidates} and the facts that $h,g\in A$ and $\diam_w(A)\le4d$. This completes the proof.
\end{proof}

\subsection{Proof of Theorem~\ref{thm:main}}\label{sec:proof-main}

We now start the selection with the zero weight and count the levels.

\begin{proof}[Proof of \cref{thm:main}]
By the reduction at the beginning of this section, we may assume that $\cX$ is finite and $|\cH|\ge2$. Let $d=\VC(\cH)$. Any two distinct concepts differ at some point $x$, so $\{x\}$ is shattered and $d\ge1$. Let $\ell\ge0$ be the largest integer such that $|\cH|>2^{31d\ell}$. We apply \cref{lem:select} with the zero weight and $A=\cH$, for which $\diam_0(\cH)=0$ and $R_0(\cH)=|\cH|>2^{31d\ell}$. It gives $F\subseteq\cH$ and a $(3/2)^\ell$-bounded set $Y$ for $F$ with $|Y|\ge(7/4)^\ell$. Taking $Y'=Y$ in the definition of boundedness and using \cref{obs:star-orders}, we obtain
\[
\Bigl(\frac74\Bigr)^{\ell}\le |Y|\le \Bigl(\frac32\Bigr)^{\ell}P(F,Y)^2\le \Bigl(\frac32\Bigr)^{\ell}(\sn+1)^4\,\Tdim^2\le \Bigl(\frac32\Bigr)^{\ell}(1+\sn+\Tdim)^6.
\]
Thus, $(7/6)^\ell\le(1+\sn+\Tdim)^6$. Since $(7/6)^5=16807/7776>2$, we have $\log(7/6)>1/5$, and taking logarithms gives $\ell<30\log(1+\sn+\Tdim)$. On the other hand, $|\cH|\le2^{31d(\ell+1)}$ by the choice of $\ell$. Since $\sn\ge d\ge1$, we have $\log(1+\sn+\Tdim)\ge1$, and it follows that
\[
\log|\cH|\le 31d(\ell+1)\le 31^2\,d\log(1+\sn+\Tdim),
\]
that is, $|\cH|\le(1+\sn+\Tdim)^{961d}$, which proves \cref{thm:main} with $C=961$.
\end{proof}

\begin{remark}\label{rem:one-inclusion}
We retain the assumptions that $\cX$ is finite and $d\ge\max\{1,\VC(\cH)\}$. Replacing $Z_w$ by the expected number of patterns on a random set of points gives a second proof of \cref{thm:main} through the one-inclusion graph. For a weight $w$, let $Y_w\subseteq\cX$ be a random set that contains each point $x$ independently with probability $1-e^{-w(x)}$, and let $\Phi_w(F)=\mathbb E\,\lvert F\!\upharpoonright_{Y_w}\rvert$ for $F\subseteq\cH$. Then $\Phi_w(F)$ is a polynomial in the numbers $e^{-w(x)}$. As with $Z_w$, we have $\Phi_w(\emptyset)=0$ and $\Phi_w(F)\le\Phi_w(G)$ for $F\subseteq G$. For nonempty $F$, we have $\Phi_w(F)\ge1$ and $\Phi_0(F)=1$.

The one-inclusion graph of a class $\mathcal G\subseteq\{0,1\}^{Y}$ has the concepts of $\mathcal G$ as vertices, and two concepts that differ at exactly one point $y\in Y$ are joined by an edge in direction $y$. Haussler, Littlestone, and Warmuth~\cite{HLW94} showed that this graph has at most $\VC(\mathcal G)\,|\mathcal G|$ edges.

Fix a nonempty $F\subseteq\cH$ and a point $x$, and let $\partial_x$ denote the partial derivative with respect to $w(x)$. For $Y\subseteq\cX\setminus\{x\}$, consider the one-inclusion graph of $F\!\upharpoonright_{Y\cup\{x\}}$. Restricting to $Y$ identifies precisely the pairs of patterns joined by an edge in direction $x$. Thus $\Delta(Y)=\lvert F\!\upharpoonright_{Y\cup\{x\}}\rvert-\lvert F\!\upharpoonright_{Y}\rvert$ is the number of these edges.

Let $Y'=Y_w\setminus\{x\}$, whose distribution does not depend on $w(x)$. Since $x$ lies in $Y_w$ with probability $1-e^{-w(x)}$, independently of $Y'$, we have $\Phi_w(F)=\mathbb E\,\lvert F\!\upharpoonright_{Y'}\rvert+(1-e^{-w(x)})\,\mathbb E\,\Delta(Y')$, and hence $\partial_x\Phi_w(F)=e^{-w(x)}\,\mathbb E\,\Delta(Y')\ge0$.

This identity has two consequences. First, the one-inclusion graph of $F\!\upharpoonright_{Y_w}$ has $\Delta(Y')$ edges in direction $x$ if $x\in Y_w$, and none otherwise, so their expected number is $(1-e^{-w(x)})\,\mathbb E\,\Delta(Y')=(e^{w(x)}-1)\,\partial_x\Phi_w(F)$. Summing over $x$, and using $w(x)\le e^{w(x)}-1$, the edge bound, and $\VC(F\!\upharpoonright_{Y_w})\le d$, we obtain
\begin{equation}\label{eq:edges}
\sum_{x\in\cX}w(x)\,\partial_x\Phi_w(F)\le d\,\Phi_w(F).
\end{equation}
Second, each $F_{x,a}$ is constant at $x$, so it realizes as many patterns on $Y_w$ as on $Y'\cup\{x\}$. On the latter set the two subclasses realize disjoint sets of patterns, so $\Phi_w(F_{x,0})+\Phi_w(F_{x,1})=\mathbb E\,{\lvert F\!\upharpoonright_{Y'\cup\{x\}}\rvert}=\mathbb E\,{\lvert F\!\upharpoonright_{Y'}\rvert}+\mathbb E\,\Delta(Y')$. Therefore,
\begin{equation}\label{eq:forcing}
\partial_x\Phi_w(F)=\Phi_w(F_{x,0})+\Phi_w(F_{x,1})-\Phi_w(F)\le \Phi_w(F),
\end{equation}
where the inequality holds since $\Phi_w(F_{x,a})\le\Phi_w(F)$ for both $a$.

Now let $A\subseteq\cH$ be nonempty, and let $F$ maximize $|F|/\Phi_w(F)^3$ among the nonempty subclasses of $A$. With $p_x$ as in the proof of \cref{lem:close}, the same maximality argument gives $\Phi_w(F_{x,0})+\Phi_w(F_{x,1})\ge(1+p_x)\,\Phi_w(F)$, and so $p_x\,\Phi_w(F)\le\partial_x\Phi_w(F)$ by \eqref{eq:forcing}. Multiplying by $w(x)$, summing over $x$, and applying \eqref{eq:edges}, we again get $\sum_xw(x)\,p_x\le d$, and the rest of the proof of \cref{lem:close} is unchanged.

For \cref{lem:reweight}, let $\nu$ be a probability distribution on $\cX$. We pass from $w$ to $256(w+d\nu)$ in two steps. For $0\le\theta\le d$, \eqref{eq:forcing} and $\nu(\cX)=1$ show that the derivative of $\ln\Phi_{w+\theta\nu}(A)$ with respect to $\theta$ is at most one, so $\Phi_{w+d\nu}(A)\le e^d\,\Phi_w(A)$. Next, for $1\le\gamma\le256$, \eqref{eq:edges} at the weight $\gamma(w+d\nu)$ shows that the derivative of $\ln\Phi_{\gamma(w+d\nu)}(A)$ with respect to $\gamma$ is at most $d/\gamma$, so $\Phi_{256(w+d\nu)}(A)\le256^d\,\Phi_{w+d\nu}(A)$. Altogether, $\Phi_{256(w+d\nu)}(A)\le(256e)^d\,\Phi_w(A)$, which is the case of \eqref{eq:reweight} used in the proof of \cref{lem:reweight}(ii). Since the rest of the proof of \cref{thm:main} uses $Z_w$ only through these two lemmas and the properties shared by $\Phi_w$, it goes through with $\Phi_w$ instead of $Z_w$.
\end{remark}

\section{Sharpness and Learning Dimensions}\label{sec:dimensions}

We prove \cref{prop:sharp}, recover polynomial growth on finite domains, derive a version of Haussler's packing bound, and treat the eluder and Littlestone dimensions.

\subsection{Sharpness}\label{sec:sharp}

The classes of \cref{prop:sharp} show that the exponent in \cref{thm:main} must grow linearly with the VC dimension. We now define these classes and verify their parameters. Let $d\ge1$, $m\ge2$, and $z\ge1$ be integers, and let $\cX$ be a set of $dmz$ points. We partition $\cX$ into $d$ \emph{blocks} of $mz$ points, and every block into $m$ \emph{chains} of $z$ points. The points of every chain are listed in a fixed order, and a \emph{prefix} of a chain is the set of its first $j$ points, for some $j\in\{1,\ldots,z\}$. We identify a concept with the set of points at which it equals one. Let $\cH$ consist of all sets $h\subseteq\cX$ whose intersection with every block is either empty or a prefix of one of the chains of this block.

\begin{proof}[Proof of \cref{prop:sharp}]
A concept of $\cH$ is determined by its intersections with the $d$ blocks. In each block there are $1+mz$ possibilities, one for the empty set and $z$ for each of the $m$ chains. Since the intersections can be chosen independently, $|\cH|=(1+mz)^d$.

Moreover, the VC dimension of $\cH$ is $d$. Choose the first point of one chain in each block. These $d$ points are shattered, since every subset of them is itself a concept of $\cH$. Conversely, a shattered set contains at most one point of each block. Indeed, if two points of a block lie on different chains, then no concept contains both of them, and if they lie on the same chain, then every concept that contains the later point also contains the earlier one.

Next we argue that $\sn(\cH)=dm$. The empty concept is the center of a star of order $dm$, whose points are the first points of all $dm$ chains, and whose ray for each such point $x$ is the concept $\{x\}$. For the upper bound, consider a star with center $h_0\in\cH$, rays $h_1,\ldots,h_q$, and points $x_1,\ldots,x_q$. We claim that every block contains at most $m$ of the points $x_i$, so that $q\le dm$. Fix a block, and let $S$ be the set of the points $x_i$ that lie in it. By the definition of a star, for every $x_i\in S$ the sets $h_i\cap S$ and $h_0\cap S$ differ exactly in the point $x_i$. There are two cases to consider.

If $h_0\cap S$ is empty, then $h_i\cap S=\{x_i\}$ for every $x_i\in S$. Since $h_i$ contains every point preceding $x_i$ on its chain, $x_i$ must be the first point of $S$ on that chain. Thus $|S|\le m$.

Suppose now that $h_0\cap S$ is nonempty. Then $h_0$ meets the block in a prefix of some chain, and this chain contains all points of $S$. To see this, suppose that some $x_i\in S$ lies on another chain. Then $x_i\notin h_0$, so $h_i$ contains $x_i$ together with the nonempty set $h_0\cap S$, and therefore meets two chains of the block, which no concept does. Now order the points of $S$ along the chain of $h_0$. Every concept meets $S$ in an initial segment of this order, since it meets the chain in a prefix or not at all. To obtain another initial segment by changing a single label, we must delete the last point of $h_0\cap S$ or add the next point of $S$, if there is one. Since the label of every $x_i\in S$ can be changed in this way, $|S|\le2\le m$, which proves the claim.

For the threshold dimension, note that every concept of $\cH$ has at most $dz$ points, while the first concept of a copy of $T_q$ contains all $q$ points of the copy, so $\Tdim(\cH)\le dz$. For equality, choose one chain in each block and concatenate the chains, listing the points of each in reverse order. Every nonempty suffix is a concept, since it consists of a prefix of one chain and all the chosen chains that follow it. These suffixes realize $T_{dz}$.

Finally, let $z=1$. Labeling every node at depth $i-1$ of a complete binary tree of depth $d$ by the $i$-th point of a shattered set of size $d$ gives a shattered Littlestone tree, so $\Ldim(\cH)\ge d$. For the upper bound, note that no point labels two nodes on the same path from the root to a leaf of a shattered tree. Indeed, suppose that a point $x$ occurs twice and the path takes the edge labeled $a$ at the first occurrence. Taking the edge labeled $1-a$ at the second occurrence would give a path that no concept realizes. Hence, in a shattered tree of depth $\Ldim(\cH)$, the path that always takes the edge labeled one passes through $\Ldim(\cH)$ nodes labeled by distinct points. Any concept realizing this path contains all these points. Since for $z=1$ every concept contains at most one point in each block, it follows that $\Ldim(\cH)\le d$.
\end{proof}

\subsection{The Sauer--Shelah--Perles Lemma}\label{sec:sauer}

For fixed VC dimension, the Sauer--Shelah--Perles Lemma \cite{Sau72,She72} bounds the size of a class on $m$ points by a polynomial in $m$. We now show that \cref{thm:main} recovers this polynomial growth, up to the constant in the exponent.

\begin{corollary}\label{cor:sauer}
Let $C$ be the constant of \cref{thm:main}. Every concept class $\cH$ on a domain of $m$ points satisfies
\[
|\cH|\le(1+2m)^{C\cdot\VC(\cH)}.
\]
\end{corollary}

\begin{proof}
A star or a threshold of order $q$ uses $q$ distinct points, so $\sn(\cH)\le m$ and $\Tdim(\cH)\le m$, and the bound follows from \cref{thm:main}.
\end{proof}

\begin{remark}\label{rem:sauer-not-independent}
\Cref{cor:sauer} follows without invoking the Sauer--Shelah--Perles Lemma itself. However, in \cref{lem:close} we use the same shattering observation as in the classical proof (see \cref{sec:related}).
\end{remark}

\subsection{Haussler's Packing Bound}\label{sec:packing}

Next, we turn to Haussler's packing bound. Haussler \cite{Hau95} proved that a class $\cH$ whose concepts pairwise disagree on sets of probability at least $\varepsilon$ has at most $(O(1/\varepsilon))^{\VC(\cH)}$ concepts. His proof uses random restrictions and the bound of Haussler, Littlestone, and Warmuth \cite{HLW94} on the number of edges of one-inclusion graphs. This edge bound also gives a second proof of \cref{thm:main}, which uses the expected number of distinct restrictions of a subclass to a random set of points instead of $Z_w$ (\cref{rem:one-inclusion}). Conversely, the lemmas of \cref{sec:close} give a bound of the same form as Haussler's, with $3\VC(\cH)$ in place of $\VC(\cH)$ in the exponent.

\begin{proposition}\label{prop:packing}
Let $\cH$ be a concept class on a finite domain $\cX$, let $\mu$ be a probability distribution on $\cX$, and let $0<\varepsilon\le1$. If every two distinct concepts $h,g\in\cH$ satisfy $\mu(\{x\in\cX:h(x)\ne g(x)\})\ge\varepsilon$, then
\[
|\cH|\le2\Bigl(\frac{5e}{\varepsilon}\Bigr)^{3\VC(\cH)}.
\]
\end{proposition}

\begin{proof}
Let $d=\VC(\cH)$. If $d=0$, then $|\cH|=1$, since two distinct concepts shatter $\{x\}$ for every point $x$ at which they differ. We may therefore assume that $d\ge1$ and apply the results of \cref{sec:close} with the weight $w=(5d/\varepsilon)\mu$. Then $\rho_w(h,g)\ge5d>4d$ for every two distinct concepts $h,g\in\cH$. By \cref{lem:close}, there is a nonempty $B\subseteq\cH$ with $\diam_w(B)\le4d$ and $R_w(B)\ge R_w(\cH)/2$. Thus $B$ consists of a single concept. A single concept shatters only the empty set, so $R_w(B)=1$ and $R_w(\cH)\le2$, that is, $|\cH|\le2Z_w(\cH)^3$.

To bound $Z_w(\cH)$, we apply \eqref{eq:reweight} of \cref{lem:reweight} starting from the zero weight, with $A=\cH$, $v=d\mu$, and $\gamma=5/\varepsilon\ge1$. This gives
\[
Z_w(\cH)=Z_{\gamma v}(\cH)\le\gamma^{d}e^{v(\cX)}\,Z_0(\cH)=\Bigl(\frac{5e}{\varepsilon}\Bigr)^{d},
\]
since $v(\cX)=d$ and $Z_0(\cH)=1$. We conclude that $|\cH|\le2(5e/\varepsilon)^{3d}$, as required.
\end{proof}

\subsection{Eluder Dimension}\label{sec:eluder}

We prove the polynomial lower bound on the eluder dimension in \cref{cor:eluder}, show that its exponent has the optimal order, and bound the eluder dimension at a fixed center polynomially in the star number and the threshold dimension at that center (\cref{prop:centered}). \Cref{cor:eluder} follows from \cref{thm:main} once the star number and the threshold dimension are bounded in terms of the eluder dimension.

\begin{proof}[Proof of \cref{cor:eluder}]
Consider first a star with center $h_0\in\cH$, rays $h_1,\ldots,h_q$, and points $x_1,\ldots,x_q$. For every $i$, the ray $h_i$ differs from $h_0$ at $x_i$ and agrees with $h_0$ at $x_1,\ldots,x_{i-1}$. Thus $x_1,\ldots,x_q$ is an eluder sequence centered at $h_0$, so $\el(\cH)\ge\sn(\cH)$.

Next, let $h_1,\ldots,h_q\in\cH$ and $x_1,\ldots,x_q$ form a copy of $T_q$, so that $h_i(x_j)=1$ if and only if $i\le j$. For every $i<q$, the concept $h_i$ equals one at $x_i$, while $h_q$ equals zero there, and both of them equal zero at $x_1,\ldots,x_{i-1}$. Thus, $x_1,\ldots,x_{q-1}$ is an eluder sequence centered at $h_q\in\cH$, and $\el(\cH)\ge\Tdim(\cH)-1$.

Moreover, $\el(\cH)\ge\sn(\cH)\ge1$, since two distinct concepts and a point at which they differ form a star of order one. Altogether,
\[
1+\sn(\cH)+\Tdim(\cH)\le2\el(\cH)+2=2\bigl(\el(\cH)+1\bigr)\le\bigl(\el(\cH)+1\bigr)^2,
\]
where the last inequality holds since $\el(\cH)\ge1$. By \cref{thm:main}, it follows that $|\cH|\le(\el(\cH)+1)^{2C\cdot\VC(\cH)}$, where $C$ is the constant of the theorem, so the corollary holds with $c=1/(2C)$.
\end{proof}

To see that the exponent has the correct order, take the class of \cref{prop:sharp} with $z=1$. Its star number is $dm$, and its domain has $dm$ points. Since the eluder dimension is at least the star number and an eluder sequence cannot repeat a point, $\el(\cH)=dm$. Thus any exponent $g(d)$ for which $\el(\cH)+1\ge|\cH|^{g(d)}$ holds for all finite classes of VC dimension $d$ must satisfy $dm+1\ge(m+1)^{d g(d)}$. Letting $m\to\infty$ with $d$ fixed gives $g(d)\le1/d$.

We next bound the length of an eluder sequence in terms of stars and thresholds with the same center. Following Li et al.\ \cite[Definition~4]{LKFS22}, fix $h\in\cH$ and let $\el_h$ and $\sn_h$ be the largest length of an eluder sequence and the largest order of a star centered at $h$, respectively. Let $\Tdim_h$ be the largest $q$ for which there are concepts $h_1,\ldots,h_q$ and points $x_1,\ldots,x_q$ with $h_i(x_j)\ne h(x_j)$ exactly when $i\le j$. Equivalently, we measure thresholds after complementing each column on which $h$ is one.

The centered and the ordinary threshold dimensions are comparable: $\Tdim-1\le\sup_{h\in\cH}\Tdim_h\le2\Tdim$. For the first inequality, a copy of $T_q$ with $q\ge2$ gives a centered threshold of order $q-1$ by taking its last row as the center and deleting its last column. For the second, group the points of a centered threshold according to their labels under $h$. The points labeled zero, if any, give an ordinary threshold with their corresponding rows. If there are points labeled one, the corresponding submatrix has ones precisely below the diagonal. Delete its first row, append the row of $h$, and reverse the order of both the rows and the columns. This again gives an ordinary threshold, so each group has size at most $\Tdim$.

\begin{proposition}\label{prop:centered}
There is a universal constant $C>0$ such that every concept class $\cH$ of finite VC dimension $d$ and every $h\in\cH$ satisfy
\[
\el_h+1\le(1+\sn_h+\Tdim_h)^{Cd}.
\]
\end{proposition}

\begin{proof}
Fix an eluder sequence $x_1,\ldots,x_m$ of positive length centered at $h$, with witnesses $h_1,\ldots,h_m$. In particular, $d\ge1$. The rows $g_i(j)=\mathbf{1}\{h_i(x_j)\ne h(x_j)\}$ have VC dimension at most $d$, since complementing columns preserves shattering. They have ones on the diagonal and zeros below it, so they are distinct. As in \cite[Theorem~8]{LKFS22}, color each pair $i<j$ by $g_i(j)$. A set of color zero gives a star centered at $h$, and a set of color one gives a threshold centered at $h$.

We now adapt the selection argument of \cref{sec:select} to this coloring. For a set $U$ of indices, let $p_a(U)$ be the largest size of a subset all of whose pairs have color $a$, and put $P(U)=p_0(U)p_1(U)$. We identify each set of indices with the corresponding set of rows when computing distances, disagreement regions, and $R_w$. Let $K=3\cdot2^{31}$. We claim that for any weight $w$ on the indices and any integer $\ell\ge0$, every nonempty set of indices $A$ with $\diam_w(A)\le4d$ and $R_w(A)\ge K^{d\ell}$ contains a set $Y$ satisfying
\[
w(\DIS(Y))\le8d,\qquad |Y|\ge(7/4)^\ell,\qquad
|U|\le(3/2)^\ell P(U)^2\quad(U\subseteq Y).
\]
We induct on $\ell$, starting with a singleton for $\ell=0$. For $\ell\ge1$, split $A$ in order into two nearly equal halves $A_1,A_2$. Each has at least $|A|/3$ elements and hence ratio at least $R_w(A)/3$ by monotonicity of $Z_w$. For either half and any distribution $\nu$ on the indices, \cref{lem:reweight}(ii) with $u=256(w+d\nu)$ gives a subclass of $u$-diameter at most $4d$ and ratio at least $R_w(A)/(3\cdot2^{31d})\ge K^{d(\ell-1)}$ under $u$. Induction gives a set $Y_i$ in that half satisfying the size and product bounds at level $\ell-1$, with
\[
w(\DIS(Y_i))\le d/32,\qquad \nu(\DIS(Y_i))\le1/32.
\]

Since the indices in $A_1$ precede those in $A_2$, the rows of $A_1$ determine all the colors between the two halves. We therefore choose $Y_2$ first, using any distribution, and then choose $Y_1$ with $\nu$ uniform on $Y_2$. Set $Y=Y_1\cup(Y_2\setminus\DIS(Y_1))$. We keep at least $31/32$ of $Y_2$, so $|Y|\ge(7/4)^\ell$. Outside the two disagreement regions, the rows of $Y$ differ only where two fixed rows, one from each set, differ. Thus $w(\DIS(Y))\le2d/32+\diam_w(A)\le8d$.

It remains to check the product bound. Fix $U\subseteq Y$ and write $U_i=U\cap Y_i$. Each $j\in U_2$ lies outside $\DIS(Y_1)$, so the color $g_i(j)$ is independent of $i\in Y_1$. We may therefore choose a bit $a$ and a subset $U_2'\subseteq U_2$ of size at least $|U_2|/2$ such that all pairs between $U_1$ and $U_2'$ have color $a$. Joining sets of color $a$ in $U_1$ and $U_2'$ gives $p_a(U)\ge p_a(U_1)+p_a(U_2')$, and monotonicity of $p_{1-a}$ gives $P(U)\ge P(U_1)+P(U_2')$.

At least one of $P(U_1)$ and $P(U_2')$ is therefore at most $P(U)/2$. Write $\beta=(3/2)^{\ell-1}$. Since $|U_2|\le2|U_2'|$, induction gives $\min\{|U_1|,|U_2|\}\le2\beta(P(U)/2)^2$. Also, $|U_i|\le\beta P(U_i)^2\le\beta P(U)^2$ for each $i$. Thus $|U|\le(3/2)\beta P(U)^2$, as claimed.

Finally, apply the claim to all $m$ indices with $w=0$ and $\ell=\floor{\log m/(d\log K)}$. Taking $U=Y$ gives $(7/6)^\ell\le P(Y)^2\le(\sn_h\Tdim_h)^2$, and in particular $\sn_h,\Tdim_h\ge1$. Since $m<K^{d(\ell+1)}$, we obtain $\log(m+1)=O(d\log(1+\sn_h+\Tdim_h))$. Taking the supremum over sequences proves the result, the case $\el_h=0$ being immediate.
\end{proof}

\subsection{Littlestone Dimension}\label{sec:littlestone}

We now prove \cref{thm:littlestone}, which bounds $|\cH|$ by a polynomial in the star number whose degree is the Littlestone dimension, and we show that this degree is best possible. The induction step is to cover all but one concept by at most $\sn$ subclasses of smaller Littlestone dimension. We use a variant of the specifying-set argument of Hanneke \cite[Appendix~G]{Han24} and Hanneke and Yang \cite[Theorem~13 and Lemma~44]{HY15}.

\begin{proof}[Proof of \cref{thm:littlestone}]
We induct on $L=\Ldim(\cH)$. If $L=0$, then $|\cH|=1$, since two distinct concepts shatter a tree of depth one. Suppose $L\ge1$.

We first fix a reference labeling. For each point $x$, at most one of $\cH_{x,0}$ and $\cH_{x,1}$ shatters a tree of depth $L$. Otherwise, placing the two trees below a root labeled $x$ gives a shattered tree of depth $L+1$. We may therefore choose $f\colon\cX\to\{0,1\}$ so that each nonempty class $\cH_x=\cH_{x,1-f(x)}$ has Littlestone dimension at most $L-1$. For example, $f(x)$ can be the prediction of Littlestone's Standard Optimal Algorithm \cite{Lit88}.

Next, we choose the concept that is left out. For $g\in\cH$, let $D_g=\{x:g(x)\ne f(x)\}$. Choose $h\in\cH$ with $D_h$ minimal under inclusion. Then $h$ is the unique concept agreeing with $f$ on $\cX\setminus D_h$. Indeed, any such $g$ satisfies $D_g\subseteq D_h$, so $D_g=D_h$ by minimality. Since the labels are binary, this forces $g=h$.

Hence, for each $g\ne h$ in $\cH$, we may choose a point outside $D_h$ where $g$ differs from $f$. Among these finitely many points choose an inclusion-minimal set $Q$ on which only $h$ agrees with $f$. For every $x\in Q$, minimality of $Q$ gives a concept $h_x\ne h$ that agrees with $f$ on $Q\setminus\{x\}$ and therefore differs from $h$ precisely at $x$ on $Q$. These concepts form a star centered at $h$, so $|Q|\le\sn$.
Since only $h$ agrees with $f$ on $Q$, every concept other than $h$ belongs to $\cH_x$ for some $x\in Q$. Each such subclass has Littlestone dimension at most $L-1$ and star number at most $\sn$, so induction gives
\[
|\cH|\le1+\sum_{x\in Q}|\cH_x|\le1+\sn\bigl(1+\sn+\cdots+\sn^{L-1}\bigr)=1+\sn+\sn^2+\cdots+\sn^L.
\]
The second inequality of the theorem follows from the binomial theorem.
\end{proof}

To see that the degree $L$ is best possible, note that for fixed $L\ge1$, the classes of \cref{prop:sharp} with $d=L$ and $z=1$ have Littlestone dimension $L$, star number $\sn=Lm$, and size $(1+m)^L=(1+\sn/L)^L$. Thus no polynomial of degree less than $L$ in $\sn$ can suffice.

\section{Bipartite Ramsey Patterns}\label{sec:equiv}

In this section, we prove \cref{thm:ramsey}: every finite class $\cH$ with $|\cH|\ge2$ contains one of $I_q$, $\Ib_q$, and $T_q$ for some $q$ with $1+q\ge|\cH|^{c/\VC(\cH)}$, that is, its bipartite graph has an induced matching, an induced co-matching, or an induced half-graph of order $q$. We also show that \cref{thm:ramsey} is equivalent to \cref{thm:main}, up to the constants. To obtain this bipartite formulation of \cref{thm:main}, we split a star according to the labels of its center. Throughout this section, concept classes are finite.

\begin{lemma}\label{lem:star-split}
Every concept class $\cH$ satisfies $\sn(\cH)\le\iota(\cH,\cX)+\bar\iota(\cH,\cX)$ and
\[
\tfrac12\bigl(1+r(\cH)\bigr)\le1+\sn(\cH)+\Tdim(\cH)\le3\bigl(1+r(\cH)\bigr).
\]
\end{lemma}

\begin{proof}
Let $q=\sn(\cH)$, and consider a star of order $q$ with center $h_0$, rays $h_1,\ldots,h_q$, and points $x_1,\ldots,x_q$: that is, $h_i(x_j)\ne h_0(x_j)$ if and only if $i=j$, for all $i,j\in\{1,\ldots,q\}$. Partition the indices according to $h_0(x_i)$. If the first group, where $h_0(x_i)=0$, is nonempty, its rays and points form an identity matrix. Similarly, if the second group is nonempty, its rays and points form a complemented identity matrix. Thus the two groups have sizes at most $\iota(\cH,\cX)$ and $\bar\iota(\cH,\cX)$, respectively. Their sizes sum to $q$, proving the first inequality.

Write $r=r(\cH)$. We have $\sn\le2r$ and $\Tdim\le r$, while \cref{obs:star-orders} gives $r\le\max\{\sn+1,\Tdim\}$. The two remaining inequalities follow.
\end{proof}

\begin{proof}[Proof of \cref{thm:ramsey} and its equivalence with \cref{thm:main}]
For $|\cH|\ge2$, two concepts differ at some point, so $r(\cH)\ge\Tdim\ge1$. Thus $1+r(\cH)$ and $1+\sn+\Tdim$ are both at least two and, by \cref{lem:star-split}, differ by at most a factor of three. Each is therefore at most the cube of the other. Substitution in \cref{thm:main} gives \cref{thm:ramsey} with $c=1/(3C)$, and conversely \cref{thm:ramsey} gives \cref{thm:main} with $C=3/c$. The case $|\cH|=1$ of \cref{thm:main} is immediate.
\end{proof}

\section{Graphs of Bounded VC Dimension}\label{sec:graphs}

In this section, we prove the results of \cref{sec:graphs-intro}. The two main ones state that a graph on $n$ vertices whose neighborhoods have VC dimension at most $D$ has a clique or an independent set of size $n^{\Omega(1/\max(1,D))}$ (\cref{thm:eh}) and, for every $0<\varepsilon\le1/2$, an $\varepsilon$-restricted set of at least $n\varepsilon^{O(\max(1,D))}$ vertices (\cref{cor:rodl}). We apply the method of \cref{sec:proof} to the family of such graphs. This gives \cref{thm:eh-general}, a version of \cref{thm:eh} for nearly homogeneous sets, from which \cref{thm:eh,cor:rodl} follow directly. We then extend \cref{cor:rodl} to graphs that are close in edit distance to this family or have few forbidden induced subgraphs. Throughout this section, $D\ge0$ is an integer and $d=\max(1,D)$.

\subsection{Nearly Homogeneous Sets}\label{sec:eh}

In this subsection, we prove \cref{thm:eh}. We begin with the general statement behind it, which provides a large set of vertices that spans few edges or few non-edges. For $b=1$ in the theorem below, this set is a clique or an independent set, and larger values of $b$ are used in \cref{sec:rodl}.

\begin{theorem}\label{thm:eh-general}
Let $K=3\cdot2^{31}$ and $\lambda=7/(4\sqrt2)$, and let $G$ be a graph on $n$ vertices whose neighborhoods have VC dimension at most $D$. For all integers $\ell\ge0$ and $b\ge1$ with $n\ge bK^{d\ell}$, there is a set $S$ of at least $b\lambda^{\ell}$ vertices such that $G[S]$ has at most $(2\ell+1)(b-1)|S|$ edges or at most $(2\ell+1)(b-1)|S|$ non-edges.
\end{theorem}

To prove \cref{thm:eh-general}, we turn the vertices of $G$ into concepts. Until the proof of \cref{thm:eh-general} is complete, $G$ is as in that theorem, $V$ is its vertex set, and we write $x\sim y$ if the vertices $x$ and $y$ are adjacent. Every vertex $y$ defines the concept $h_y\in\{0,1\}^V$ given by $h_y(x)=\mathbf{1}\{x\sim y\}$, the indicator function of $N(y)$. Thus, the matrix of concepts and points is the adjacency matrix of $G$.

The proof of \cref{thm:eh-general} follows the argument of \cref{sec:proof} on this matrix. Since rows and columns are indexed by the same vertices, the vertices selected for a set are now taken from that set itself. Consider first the case $b=1$. Each kept vertex is adjacent to all or none of the kept vertices on the other side of a join. If both sides are nonempty, symmetry forces all pairs between them to have the same adjacency. We can therefore join two cliques or two independent sets. For larger $b$, we allow each vertex up to $b-1$ exceptions on the other side and obtain nearly homogeneous sets.

We fix an integer $b\ge1$ and define two quantities whose product replaces the pattern product of \cref{sec:join}. For $a\in\{0,1\}$, we say that a pair $\{x,y\}$ of distinct vertices is \emph{wrong for $a$} if $\mathbf{1}\{x\sim y\}\ne a$, so that the pairs wrong for $0$ are the edges and the pairs wrong for $1$ are the non-edges. For an integer $\ell\ge0$ and a set $Y\subseteq V$, let $p_{a,\ell}(Y)$ denote the largest size of a set $S\subseteq Y$ that contains at most $(2\ell+1)(b-1)|S|$ pairs wrong for $a$. We suppress the dependence on $b$. Since the empty set qualifies, $p_{a,\ell}(Y)$ is well defined, and it does not decrease when $\ell$ or $Y$ grows. For $b=1$, the numbers $p_{1,\ell}(Y)$ and $p_{0,\ell}(Y)$ are the largest sizes of a clique and of an independent set contained in $Y$.

The next lemma joins two disjoint sets of vertices. Each vertex must have at most $b-1$ neighbors or at most $b-1$ non-neighbors in the other set. As in \cref{lem:join}, one factor of the product $p_{0,\ell}\,p_{1,\ell}$ on the union is at least the sum of its values on the two sets at level $\ell-1$, and the other factor cannot decrease. The lower bound on this product for all subsets plays the role of $\beta$-boundedness in \cref{lem:join}.

\begin{lemma}\label{lem:join-errors}
Let $\ell\ge1$ be an integer, and let $Y_1,Y_2\subseteq V$ be disjoint. Suppose that, for each $i\in\{1,2\}$, every $x\in Y_i$ has a bit $a_x\in\{0,1\}$ such that $\mathbf{1}\{x\sim y\}\ne a_x$ for at most $b-1$ vertices $y\in Y_{3-i}$. Suppose moreover that
\[
p_{0,\ell-1}(Y')\,p_{1,\ell-1}(Y')\ge 2^{1-\ell}\,|Y'|^2
\]
for every $Y'$ that is contained in $Y_1$ or in $Y_2$. Then $p_{0,\ell}(Y')\,p_{1,\ell}(Y')\ge2^{-\ell}|Y'|^2$ for every $Y'\subseteq Y_1\cup Y_2$.
\end{lemma}

\begin{proof}
Let $Y'\subseteq Y_1\cup Y_2$, and let $Y'_i=Y'\cap Y_i$ for $i\in\{1,2\}$. If $Y'_1$ or $Y'_2$ is empty, then $Y'$ is contained in $Y_1$ or in $Y_2$, and the conclusion follows from the hypothesis, since $p_{0,\ell}\ge p_{0,\ell-1}$ and $p_{1,\ell}\ge p_{1,\ell-1}$. So we may assume that both are nonempty and, by symmetry, that $|Y'_1|\le|Y'_2|$.

To decide which factor grows, let $a$ be a most frequent value of $a_x$ over $x\in Y'_1$, and let $Y^-=\{x\in Y'_1:\ a_x\ne a\}$, so that $|Y^-|\le|Y'_1|/2\le|Y'_1\setminus Y^-|$. We claim that $|Y^-|\le2(b-1)$. To see this, count the pairs $(x,y)\in Y'_1\times Y'_2$ with $a_x\ne a_y$. Each $y\in Y'_2$ belongs to at least $|Y^-|$ such pairs, since each bit occurs at least $|Y^-|$ times on $Y'_1$. Charge each such pair to the unique endpoint whose bit differs from $\mathbf{1}\{x\sim y\}$. By hypothesis, each vertex is charged at most $b-1$ times. Thus,
\[
|Y^-|\,|Y'_2|\le (b-1)\bigl(|Y'_1|+|Y'_2|\bigr)\le 2(b-1)\,|Y'_2|,
\]
and the claim follows.

Using the claim, we now show that the factor for $a$ grows. By the definition of $p_{a,\ell-1}$, each $Y'_i$ contains a set $S_i$ of size $p_{a,\ell-1}(Y'_i)$ with at most $(2\ell-1)(b-1)|S_i|$ pairs wrong for $a$. A pair $\{x,y\}$ with $x\in S_1$ and $y\in S_2$ that is wrong for $a$ either has $x\in Y^-$, or has $a_x=a\ne\mathbf{1}\{x\sim y\}$. There are at most $|Y^-|\,|S_2|\le2(b-1)|S_2|$ pairs of the first kind and at most $(b-1)|S_1|$ pairs of the second kind. Thus, $S_1\cup S_2$ contains at most
\[
(2\ell-1)(b-1)\bigl(|S_1|+|S_2|\bigr)+(b-1)|S_1|+2(b-1)|S_2|\le (2\ell+1)(b-1)\,|S_1\cup S_2|
\]
pairs wrong for $a$, and therefore $p_{a,\ell}(Y')\ge p_{a,\ell-1}(Y'_1)+p_{a,\ell-1}(Y'_2)$. For the other bit, we have $p_{1-a,\ell}(Y')\ge p_{1-a,\ell-1}(Y'_i)$ for both $i$. Multiplying these bounds and using the hypothesis, we obtain
\[
p_{0,\ell}(Y')\,p_{1,\ell}(Y')\ge \sum_{i=1}^{2}p_{a,\ell-1}(Y'_i)\,p_{1-a,\ell-1}(Y'_i)\ge 2^{1-\ell}\bigl(|Y'_1|^2+|Y'_2|^2\bigr)\ge 2^{-\ell}|Y'|^2,
\]
where the last inequality holds because $|Y'_1|^2+|Y'_2|^2\ge(|Y'_1|+|Y'_2|)^2/2$. This completes the proof.
\end{proof}

We now turn to the selection of vertices. To apply the results of \cref{sec:close}, we identify a set $A\subseteq V$ with the family of concepts $(h_y)_{y\in A}$. Distinct vertices may have the same neighborhood, so this family may contain repeated concepts, and $|A|$ counts vertices, not distinct concepts. For a weight $w$ on $V$, the quantities $\diam_w(A)$, $Z_w(A)$, and $R_w(A)$, as well as the set $\DIS(A)$, are those of this family. Every set shattered by such a family has at most $D\le d$ vertices, so, by \cref{rem:repeated}, these results apply with this $d$.

In each set that we build, we also keep a reference vertex, whose adjacencies supply the bits $a_x$ of \cref{lem:join-errors}. For $F\subseteq V$, $z\in F$, and $x\in V$, the \emph{errors} of $x$ on $F$ with respect to $z$ are the vertices $y\in F$ with $h_y(x)\ne h_z(x)$, that is, the vertices of $F$ whose adjacency to $x$ differs from that of $z$. Let
\[
f_{F,z}(x)=\min\Bigl\{1,\ \frac1b\,\bigl|\{y\in F:\ h_y(x)\ne h_z(x)\}\bigr|\Bigr\}.
\]
This quantity is less than $1$ exactly when $x$ makes at most $b-1$ errors on $F$. In that case, $\mathbf{1}\{x\sim y\}\ne h_z(x)$ for at most $b-1$ vertices $y\in F$, which is the condition of \cref{lem:join-errors} with the bit $a_x=h_z(x)$. Moreover, $f_{F,z}$ vanishes outside $\DIS(F)$, and for $b=1$ it is the indicator function of $\DIS(F)$. The next lemma is the counterpart of \cref{lem:select}; for $b=1$, its condition (i) is the bound $w(\DIS(F))\le8d$ of that lemma.

\begin{lemma}\label{lem:select-errors}
Let $\ell\ge0$ be an integer, let $w$ be a weight on $V$, and let $A\subseteq V$ be nonempty with $\diam_w(A)\le4d$ and $R_w(A)\ge bK^{d\ell}$. Then there are $F\subseteq A$, $z\in F$, and $Y\subseteq F$ such that
\begin{enumerate}[label=(\roman*)]
\item $\sum_{x\in V}w(x)\,f_{F,z}(x)\le8d$,
\item $|Y|\ge b(7/4)^{\ell}$, and
\item $p_{0,\ell}(Y')\,p_{1,\ell}(Y')\ge2^{-\ell}|Y'|^2$ for every $Y'\subseteq Y$.
\end{enumerate}
\end{lemma}

\begin{proof}
We proceed by induction on $\ell$, for all weights $w$ and sets $A$ simultaneously.

\medskip
\noindent\textbf{Base case: $\ell=0$.}
Since $Z_w(A)\ge1$, we have $|A|=R_w(A)\,Z_w(A)^3\ge b$. Let $F\subseteq A$ be any set of $b$ vertices, let $z\in F$ be arbitrary, and let $Y=F$, so that (ii) holds. Every $Y'\subseteq Y$ contains at most $\binom{|Y'|}{2}\le(b-1)|Y'|$ pairs, so $Y'$ itself shows that $p_{0,0}(Y')=p_{1,0}(Y')=|Y'|$, which gives (iii). For (i), we use $\min\{1,s\}\le s$ and exchange the order of summation:
\[
\sum_{x\in V}w(x)\,f_{F,z}(x)\le \frac1b\sum_{y\in F}\rho_w(h_y,h_z)\le \frac{b-1}{b}\cdot4d<8d,
\]
where the second inequality holds because $\rho_w(h_z,h_z)=0$ and $\diam_w(A)\le4d$.

\medskip
\noindent\textbf{Induction step: $\ell\ge1$.}
Assume that the statement holds for $\ell-1$, and fix $w$ and $A$ as in the lemma. \Cref{lem:join-errors} needs disjoint sets, so we build the two sides of the join in different halves of $A$. Since $|A|\ge R_w(A)\ge bK^{d\ell}\ge2$, we can split $A$ into disjoint sets $A_1$ and $A_2$ of sizes $\floor{|A|/2}$ and $\ceil{|A|/2}$, both at least $|A|/3$. Then $R_w(A_i)\ge R_w(A)/3$ for both $i$, since $Z_w(A_i)\le Z_w(A)$.

\paragraph{Candidates.}
As in \cref{lem:select}, we first build candidates from the induction hypothesis, now in each half. Let $i\in\{1,2\}$, let $\nu$ be a probability distribution on $V$, and let $u=256(w+d\nu)$. By \cref{lem:reweight}(ii), applied to $A_i$, there is a nonempty $B\subseteq A_i$ with $\diam_u(B)\le4d$ and
\[
R_u(B)\ge 2^{-31d}\,R_w(A_i)\ge \frac{R_w(A)}{3\cdot2^{31d}}\ge bK^{d(\ell-1)},
\]
where the last inequality holds because $3\cdot2^{31d}\le K^d$. The induction hypothesis, applied at the weight $u$ to the set $B$, gives $F\subseteq B$, $z\in F$, and $Y\subseteq F$ that satisfy (ii) and (iii) for $\ell-1$, and $\sum_{x}u(x)\,f_{F,z}(x)\le8d$. We call $(F,z,Y)$ a \emph{candidate} in $A_i$ for $\nu$. Since $u\ge256w$ and $u\ge256d\nu$, every such candidate satisfies
\[
\sum_{x\in V}w(x)\,f_{F,z}(x)\le \frac{d}{32}\qquad\text{and}\qquad \nu\bigl(\{x:\ f_{F,z}(x)=1\}\bigr)\le \sum_{x\in V}\nu(x)\,f_{F,z}(x)\le \frac1{32}.
\]

\paragraph{Doubling.}
In each half, we build $N$ candidates in succession, where $N$ is a positive integer such that $n(33/32)^N<2^{N/8}$. Such an $N$ exists since $33/32<2^{1/8}$. Fix $i\in\{1,2\}$, and let $\kappa_{i,0}\equiv0$ on $V$. For $j=1,\ldots,N$, let $\nu_{i,j}$ be the probability distribution on $V$ with $\nu_{i,j}(x)$ proportional to $2^{\kappa_{i,j-1}(x)}$. Choose a candidate $(F_{i,j},z_{i,j},Y_{i,j})$ in $A_i$ for $\nu_{i,j}$, write $f_{i,j}=f_{F_{i,j},z_{i,j}}$, and set $\kappa_{i,j}=\kappa_{i,j-1}+{\mathbf{1}\{f_{i,j}=1\}}$. Equivalently, for $j<N$, we obtain $\nu_{i,j+1}$ from $\nu_{i,j}$ by doubling the mass of each vertex $x$ with $f_{i,j}(x)=1$ and normalizing.

We claim that for each $i\in\{1,2\}$ and every $x\in V$, fewer than $N/8$ indices $j$ satisfy $f_{i,j}(x)=1$. Indeed, at step $j$ the vertices $x$ with $f_{i,j}(x)=1$ have total $\nu_{i,j}$-mass at most $1/32$. Thus $\sum_{x}2^{\kappa_{i,j}(x)}\le\frac{33}{32}\sum_{x}2^{\kappa_{i,j-1}(x)}$. Iterating, we obtain $2^{\kappa_{i,N}(x)}\le n(33/32)^N<2^{N/8}$. The claim follows since $\kappa_{i,N}(x)$ counts precisely these indices.

\paragraph{Choosing a pair.}
We now choose one candidate from each half. For every pair $(j_1,j_2)\in\{1,\ldots,N\}^2$, we keep the vertices $x\in Y_{1,j_1}$ with $f_{2,j_2}(x)<1$ and the vertices $x\in Y_{2,j_2}$ with $f_{1,j_1}(x)<1$, that is, the selected vertices that make at most $b-1$ errors on the set of the other candidate. By the above, every vertex of $Y_{1,j_1}$ is kept for more than $7N/8$ indices $j_2$, and every vertex of $Y_{2,j_2}$ for more than $7N/8$ indices $j_1$. Summing over all $N^2$ pairs, the total number of kept vertices is at least
\[
\frac{7N}{8}\sum_{j=1}^{N}\bigl(|Y_{1,j}|+|Y_{2,j}|\bigr)\ge \frac{7N}{8}\cdot2N\cdot b\Bigl(\frac74\Bigr)^{\ell-1}=N^2\,b\Bigl(\frac74\Bigr)^{\ell},
\]
by (ii) for the candidates. Hence, some pair keeps at least $b(7/4)^{\ell}$ vertices. Let $(F_1,z_1,Y_1)$ and $(F_2,z_2,Y_2)$ be its two candidates, write $f_i=f_{F_i,z_i}$, and let
\[
Y_1^*=\{x\in Y_1:\ f_2(x)<1\}\qquad\text{and}\qquad Y_2^*=\{x\in Y_2:\ f_1(x)<1\}
\]
be the kept vertices. We set $F=F_1\cup F_2$, $z=z_1$, and $Y=Y_1^*\cup Y_2^*$.

\paragraph{The joined set.}
We check that $F$, $z$, and $Y$ satisfy the conclusions of the lemma. We have $F\subseteq A$, $z\in F$, and $Y\subseteq F$. Since $F_1\subseteq A_1$ and $F_2\subseteq A_2$, the sets $F_1$ and $F_2$ are disjoint, and hence so are $Y_1^*\subseteq F_1$ and $Y_2^*\subseteq F_2$. Thus, $|Y|=|Y_1^*|+|Y_2^*|\ge b(7/4)^{\ell}$, which is (ii).

For (i), we claim that every $x\in V$ satisfies
\[
f_{F,z}(x)\le f_1(x)+f_2(x)+\mathbf{1}\{h_{z_1}(x)\ne h_{z_2}(x)\}.
\]
Indeed, if $h_{z_1}(x)=h_{z_2}(x)$, then we may count the errors of $x$ on $F_1$ and $F_2$ separately, using the reference vertex of each set. The inequality then follows from $\min\{1,s+s'\}\le\min\{1,s\}+\min\{1,s'\}$ for all $s,s'\ge0$. Otherwise, the right-hand side is at least $1$. Multiplying by $w(x)$ and summing over $x$, we obtain
\[
\sum_{x\in V}w(x)\,f_{F,z}(x)\le \frac{d}{32}+\frac{d}{32}+\rho_w(h_{z_1},h_{z_2})\le \frac{d}{16}+4d\le 8d,
\]
where we used the bound $d/32$ for candidates and the facts that $z_1,z_2\in A$ and $\diam_w(A)\le4d$.

For (iii), we apply \cref{lem:join-errors} to $Y_1^*$ and $Y_2^*$, with the bits $a_x=h_{z_2}(x)$ for $x\in Y_1^*$ and $a_x=h_{z_1}(x)$ for $x\in Y_2^*$. Every $x\in Y_1^*$ satisfies $f_2(x)<1$, so at most $b-1$ vertices $y\in F_2$, and in particular at most $b-1$ vertices $y\in Y_2^*$, satisfy $\mathbf{1}\{x\sim y\}\ne a_x$; the same holds with the roles of the two sides exchanged. Moreover, every subset of $Y_i^*$ is a subset of $Y_i$, so the remaining hypothesis of \cref{lem:join-errors} is (iii) for the two candidates. The lemma gives (iii) for $Y$. This completes the proof.
\end{proof}

\begin{proof}[Proof of \cref{thm:eh-general}]
We apply \cref{lem:select-errors}, with the given $\ell$ and $b$, to $w\equiv0$ and $A=V$. Its hypotheses hold, since $\diam_0(V)=0$ and $R_0(V)=|V|=n\ge bK^{d\ell}$. We obtain a set $Y$ with $|Y|\ge b(7/4)^{\ell}$, and (iii) with $Y'=Y$ gives a bit $a\in\{0,1\}$ such that
\[
p_{a,\ell}(Y)\ge \bigl(p_{0,\ell}(Y)\,p_{1,\ell}(Y)\bigr)^{1/2}\ge 2^{-\ell/2}|Y|\ge b\Bigl(\frac{7}{4\sqrt2}\Bigr)^{\ell}=b\lambda^{\ell}.
\]
Therefore, some $S\subseteq Y$ with $|S|\ge b\lambda^{\ell}$ contains at most $(2\ell+1)(b-1)|S|$ pairs wrong for $a$. These pairs are the edges of $G[S]$ if $a=0$ and its non-edges if $a=1$.
\end{proof}

\begin{proof}[Proof of \cref{thm:eh}]
Let $c=\log\lambda/(2\log K)$ and $\ell=\floor{\log n/(d\log K)}$, so that $n\ge K^{d\ell}$. If $\ell=0$, then $n<K^d$, and any two vertices form a clique or an independent set. Hence $\max\{\alpha(G),\omega(G)\}\ge2>\lambda^{1/2}=K^c>n^{c/d}$. If $\ell\ge1$, then \cref{thm:eh-general} with $b=1$ gives a clique or an independent set of size at least $\lambda^{\ell}$. Since $\ell\ge(\ell+1)/2>\log n/(2d\log K)$, we have $\lambda^{\ell}>n^{c/d}$, as required.
\end{proof}

\subsection{Polynomial R\"odl and Nikiforov Bounds}\label{sec:rodl}

We now prove \cref{cor:rodl}, which guarantees an $\varepsilon$-restricted set of at least $n\varepsilon^{C_R\max(1,D)}$ vertices, and we then extend it to graphs that are close to the family in edit distance (\cref{cor:edits}) and to graphs with few forbidden induced subgraphs (\cref{thm:nikiforov}). The proof of \cref{cor:rodl} uses the errors allowed in \cref{thm:eh-general}. For fixed $b$, the lower bound on $|S|$ in \cref{thm:eh-general} grows exponentially with $\ell$, whereas the bound on the average degree in $G[S]$ or its complement grows at most linearly. We therefore choose $\ell$ depending only on $\varepsilon$, and we take $b$ as large as $n$ allows.

\begin{proof}[Proof of \cref{cor:rodl}]
Let $\ell=\ceil{42\log(1/\varepsilon)}$. Then $\lambda^{\ell}\ge16(2\ell+1)/\varepsilon$. To see this, first note that $2\ell+1\le\lambda^{\ell/2}$ for all $\ell\ge42$. Indeed, $\lambda^{21}>85$, and increasing $\ell$ by one multiplies $2\ell+1$ by at most $87/85$ and $\lambda^{\ell/2}$ by $\lambda^{1/2}>87/85$. Moreover, $\lambda^{\ell/2}\ge\lambda^{21\log(1/\varepsilon)}\ge(1/\varepsilon)^6\ge16/\varepsilon$, since $21\log\lambda>6$ and $1/\varepsilon\ge2$.

Let $b=\floor{nK^{-d\ell}}$. If $b=0$, then a single vertex is an $\varepsilon$-restricted set of size $1>nK^{-d\ell}$. Otherwise, $n\ge bK^{d\ell}$, and \cref{thm:eh-general} gives a set $S$ with $|S|\ge b\lambda^{\ell}\ge16(2\ell+1)b/\varepsilon$ and a graph $H\in\{G,\overline G\}$, where $\overline G$ denotes the complement of $G$, such that $H[S]$ has at most $(2\ell+1)(b-1)|S|$ edges. The degrees in $H[S]$ therefore sum to at most $2(2\ell+1)(b-1)|S|$, so fewer than $|S|/2$ vertices have degree greater than $4(2\ell+1)b$ in $H[S]$. The remaining vertices form a set $S'$ with $|S'|>|S|/2$, and $H[S']$ has maximum degree at most
\[
4(2\ell+1)b\le \frac{\varepsilon|S|}{4}\le \varepsilon\bigl(|S'|-1\bigr),
\]
where the last inequality uses $|S'|-1\ge|S|/2-1\ge|S|/4$, as $|S|\ge4$. Thus, $S'$ is $\varepsilon$-restricted, and $|S'|\ge|S|/2\ge b\ge nK^{-d\ell}/2$, where the last inequality holds because $nK^{-d\ell}\ge1$.

In both cases, we have found an $\varepsilon$-restricted set of size at least $nK^{-d\ell}/2$. Since $1/\varepsilon\ge2$, we have $\ell\le42\log(1/\varepsilon)+1\le43\log(1/\varepsilon)$, and hence
\[
2K^{d\ell}\le 2\cdot2^{43d\log K\log(1/\varepsilon)}=2\varepsilon^{-43d\log K}\le \varepsilon^{-(1+43\log K)d},
\]
where the last inequality uses $2\le\varepsilon^{-d}$. Therefore, the corollary holds with $C_R=1+43\log K$. This completes the proof.
\end{proof}

\begin{remark}\label{rem:rodl-optimal}
The exponent in \cref{cor:rodl} must grow at least linearly with $D$. Fix $D\ge5$ and suppose that the corollary holds with exponent $E\ge0$ in place of $C_R D$. Sun, Wang, and Zeng \cite[Remark~5.2]{SWZ26} showed that for every $\delta>0$ and all sufficiently large $n$ there is a graph $G$ on $n$ vertices whose neighborhoods have VC dimension at most $D$ and for which
\[
\max\{\alpha(G),\omega(G)\}\le n^{\rho_D+\delta},
\qquad
\rho_D=\frac{D(D-1)}{(D-2)(D-3)(D+2)}.
\]
Following Fox and Sudakov \cite{FS08}, take $\varepsilon=n^{-1/(E+1)}$, which is at most $1/2$ for large $n$. Then $G$ has an $\varepsilon$-restricted set $S$ with $|S|\ge n\varepsilon^E=1/\varepsilon$. In $G[S]$ or its complement, every vertex has degree at most $\varepsilon(|S|-1)$. Greedily selecting a vertex and deleting it and its neighbors removes at most $2\varepsilon|S|$ vertices per step. This gives a clique or an independent set in $G$ of size at least $1/(2\varepsilon)=n^{1/(E+1)}/2$. Comparing exponents and letting $\delta$ tend to zero gives $1/(E+1)\le\rho_D$, or equivalently
\[
E\ge\frac{1}{\rho_D}-1=D-3-\frac{6(D-2)}{D(D-1)}.
\]
\end{remark}

We now extend \cref{cor:rodl}, first to graphs that can be brought into the family by changing a small number of edges. As in \cite[Theorem~17]{BFP26}, the number of edits is measured relative to $n^2$.

\begin{corollary}\label{cor:edits}
Let $0<\varepsilon\le1/2$, $d=\max(1,D)$, $\eta=\varepsilon/64$, and $t=\ceil{\eta^{-C_Rd}}$, where $C_R$ is the constant of \cref{cor:rodl}. Suppose that changing at most $\eta n^2/(2t^2)$ adjacencies in an $n$-vertex graph $G$ gives a graph $G'$ whose neighborhoods have VC dimension at most $D$. Then $G$ has an $\varepsilon$-restricted set of at least $n/(2t)$ vertices.
\end{corollary}

\begin{proof}
By \cref{cor:rodl}, $G'$ has an $\eta$-restricted set $S$ of size $s\ge n\eta^{C_Rd}\ge n/t$. Complementing both graphs if necessary, we may assume that $G'[S]$ has maximum degree at most $\eta(s-1)$. Each edit increases the degree sum by at most two, so in $G[S]$ this sum is at most
\[
\eta s(s-1)+\eta n^2/t^2\le2\eta s^2=\varepsilon s^2/32.
\]
Deleting vertices of degree greater than $\varepsilon s/4$ leaves a set $S'$ of more than $7s/8$ vertices. If $s\ge2$, then $|S'|-1\ge s/4$, so $S'$ is $\varepsilon$-restricted. The case $s=1$ is immediate.
\end{proof}

We next allow a few forbidden induced subgraphs. Let $\cB_D$ be the family, up to isomorphism, of graphs whose neighborhoods have VC dimension greater than $D$ and that are minimal with this property under taking induced subgraphs. Since this dimension cannot increase on passing to an induced subgraph, it is at most $D$ precisely when the graph contains no induced copy of a member of $\cB_D$. For later use, note that every $B\in\cB_D$ has between $2^{D+1}$ and $2^{D+1}+D+1$ vertices. Indeed, take a shattered set of $D+1$ vertices and one witness for each of its $2^{D+1}$ traces. The witnesses are distinct, and by minimality they and the shattered set together exhaust $V(B)$. In particular, $\cB_D$ is finite.

To count forbidden copies, we let $N_B(G)$, for $B\in\cB_D$, be the number of vertex sets $U$ for which $G[U]$ is isomorphic to $B$. For comparison, Fox et al.\ \cite{FNSS25} count induced embeddings, of which there are $|\operatorname{Aut}(B)|\,N_B(G)$.

Following Buci\'c, Fox, and Pham \cite[Section~4]{BFP26}, we control all the forbidden graphs at once by weighting their counts according to their orders.

\begin{theorem}\label{thm:nikiforov}
Let $d=\max(1,D)$, $0<\varepsilon\le1/2$, and $\eta=\varepsilon/64$. Set $t=\ceil{\eta^{-C_Rd}}$ and $m=t^{12}$, where $C_R$ is the constant of \cref{cor:rodl}. If a graph $G$ on $n$ vertices satisfies
\[
\sum_{B\in\cB_D}N_B(G)\,(m/n)^{|V(B)|}\le1/2,
\]
then $G$ has an $\varepsilon$-restricted set of size at least $n/(2t^3)$. Moreover, $t\le(1/\varepsilon)^{8C_Rd}$ and $m\le(1/\varepsilon)^{96C_Rd}$.
\end{theorem}

In particular, the restricted set has size at least $n\varepsilon^{24C_Rd}/2$. The hypothesis holds if $N_B(G)\le(n/m)^{|V(B)|}/(2|\cB_D|)$ for every $B\in\cB_D$. Thus $m$, whose exponent in $1/\varepsilon$ is linear in $d$, sets the scale of the $|V(B)|$-th root of $N_B(G)/n^{|V(B)|}$.

\begin{proof}[Proof of \cref{thm:nikiforov}]
The bounds on $t$ and $m$ follow from $1/\varepsilon\ge2$: since $\eta^{-C_Rd}\ge1$, $64\le\varepsilon^{-6}$, and $2\le\varepsilon^{-C_Rd}$, we have $t\le2\eta^{-C_Rd}\le2\varepsilon^{-7C_Rd}\le\varepsilon^{-8C_Rd}$, and hence $m=t^{12}\le\varepsilon^{-96C_Rd}$.

For the main assertion, we apply \cref{cor:rodl} to a sample of $m$ vertices to find a large set $J$ that is sparse in $G$ or in its complement. To transfer this sparsity to a set of about $n/t^3$ vertices of $G$, we use a short list of vertices of $J$ to estimate, for each vertex of $G$, the fraction of $J$ adjacent to it. Let $V$ be the vertex set of $G$, and note that $t\ge1/\eta=64/\varepsilon\ge128$, since $C_Rd\ge1$.

\paragraph{Small graphs.}
If $n<m$, any forbidden copy would contribute more than one to the sum. Thus $G$ itself has neighborhood VC dimension at most $D$, and \cref{cor:rodl} gives an $\varepsilon$-restricted set of size at least $n\varepsilon^{C_Rd}\ge n/t$. We may therefore assume $n\ge m$.

\paragraph{The minimizer.}
We choose the set of about $n/t^3$ vertices by minimizing its number of edges plus a penalty. Let $k=\ceil{n/t^3}$, and note that $4\le t^9\le k\le n$, since $n\ge m=t^{12}$. For $H\in\{G,\overline G\}$, $x\in V$, and $U\subseteq V$, let $N_H(x)$ be the neighborhood of $x$ in $H$, let $\deg_H(x,U)=|N_H(x)\cap U|$, and let $e_H(U)$ be the number of edges of $H[U]$. For a list $Y=(y_1,\ldots,y_{t^8})$ of vertices, possibly with repetitions, let
\[
q_{H,Y}(x)=t^{-8}\,\bigl|\{i:\ y_i\in N_H(x)\}\bigr|
\]
be the fraction of the list that is adjacent to $x$ in $H$, and let $U_{H,Y}$ be the set $U\subseteq V$ of size $k$ that minimizes
\[
e_H(U)+2k\sum_{x\in U}q_{H,Y}(x),
\]
with ties broken by a fixed order on the subsets of $V$. The second term penalizes vertices adjacent to a large fraction of the list. Although we choose $Y$ only after seeing the sample, $H$ and $Y$ alone determine $U_{H,Y}$. This allows us to take a union bound over all lists of sample positions.

\paragraph{Sampling.}
To apply \cref{cor:rodl}, we need a sample containing no forbidden copy. For the exchange argument below, we also want at least half the vertices of $J$ to lie outside $U_{H,Y}$. Since we will have $|J|\ge m/t$, the following suffices.

\begin{claim}\label{cl:nik-sample}
There is a set $X\subseteq V$ of $m$ vertices with the following two properties: (a) the neighborhoods of $G[X]$ have VC dimension at most $D$; and (b) for both $H\in\{G,\overline G\}$ and every list $Y$ of $t^8$ vertices of $X$, the set $U_{H,Y}$ satisfies $|U_{H,Y}\cap X|<m/(2t)$.
\end{claim}

\begin{proof}[Proof of \cref{cl:nik-sample}]
Let $(s_1,\ldots,s_m)$ be a uniformly random sequence of $m$ distinct vertices, and let $X=\{s_1,\ldots,s_m\}$. For every fixed set $U$ of at most $m$ vertices, we have
\[
\Pr[U\subseteq X]=\prod_{i=0}^{|U|-1}\frac{m-i}{n-i}\le \Bigl(\frac{m}{n}\Bigr)^{|U|}.
\]
If \textup{(a)} fails, then $X$ contains the vertex set of an induced copy of some $B\in\cB_D$. By the union bound, the probability of this event is at most $\sum_{B\in\cB_D}N_B(G)\,(m/n)^{|V(B)|}\le1/2$.

Property (b) fails with probability less than $1/2$. To see this, fix $H\in\{G,\overline G\}$ and a list of positions $(i_1,\ldots,i_{t^8})\in\{1,\ldots,m\}^{t^8}$. Expose the vertices at the distinct positions in the list. This fixes both the list $Y=(s_{i_1},\ldots,s_{i_{t^8}})$ and the set $U=U_{H,Y}$. The remaining positions are filled uniformly without replacement from at least $n-t^8$ vertices, of which at most $k$ lie in $U$. Since $k\le n/t^3+1$ and $n\ge t^{12}$, the fraction of the remaining vertices that lie in $U$ is at most $k/(n-t^8)\le3/t^3$.

We now bound the probability that $U$ contains many vertices of $X$. Let $j=\ceil{m/(4t)}$. If $|U\cap X|\ge m/(2t)$, then at least $j$ unexposed positions carry vertices of $U$, since the exposed positions carry at most $t^8\le m/(4t)$ vertices. Fix $j$ unexposed positions and reveal them one at a time. Each draw from $U$ can only decrease the fraction of remaining vertices in $U$, so all $j$ positions carry vertices of $U$ with probability at most $(3/t^3)^j$. Since there are at most $\binom{m}{j}\le(3m/j)^j\le(12t)^j$ ways to choose these positions, the conditional probability that $|U\cap X|\ge m/(2t)$ is at most $(36/t^2)^j\le t^{-j}$, where the last inequality holds because $t\ge36$. Summing over the two graphs $H$ and the $m^{t^8}=t^{12t^8}$ lists of positions, we find that (b) fails with probability at most
\[
2\,t^{12t^8-j}\le 2\,t^{12t^8-t^{11}/4}\le 2t^{-2}<\frac12,
\]
where we used $j\ge t^{11}/4$ and $t\ge128$. Therefore, some $X$ has both properties. This proves the claim.
\end{proof}

\paragraph{Transferring sparsity.}
Fix $X$ as in \cref{cl:nik-sample}. Applying \cref{cor:rodl} to $G[X]$ with $\eta\le1/2$ in place of $\varepsilon$, we obtain a set $J\subseteq X$ with $|J|\ge m\eta^{C_Rd}\ge m/t$ and a graph $H\in\{G,\overline G\}$ such that $H[J]$ has maximum degree at most $\eta(|J|-1)$. From now on we fix $H$ and write $\deg_U(x)$, $q_Y(x)$, and $U_Y$ for $\deg_H(x,U)$, $q_{H,Y}(x)$, and $U_{H,Y}$, respectively. Let $p(x)=\deg_J(x)/|J|$ be the fraction of $J$ adjacent to $x$ in $H$, for $x\in V$. Then $p(x)\le\eta$ for $x\in J$.

Now draw a list $Y=(y_1,\ldots,y_{t^8})$ of independent uniformly random vertices of $J$. For every $x\in V$, the number $t^8\,q_Y(x)$ has the binomial distribution with $t^8$ trials and success probability $p(x)$, so that
\[
\mathbb{E}\,\bigl|q_Y(x)-p(x)\bigr|\le \sqrt{\operatorname{Var}\bigl(q_Y(x)\bigr)}\le \frac{1}{2t^4}.
\]
By linearity of expectation, we can fix an outcome with $\sum_{x\in V}|q_Y(x)-p(x)|\le n/(2t^4)$, which is at most $\eta k$ since $k\ge n/t^3$ and $t\ge1/\eta$. Let $U=U_Y$. Since $Y$ is a list of vertices of $X$, \cref{cl:nik-sample} gives $|U\cap J|\le|U\cap X|<m/(2t)\le|J|/2$.

We claim that $e_H(U)\le3\eta k^2$. Indeed, let $x\in V\setminus U$ and $y\in U$. The set $(U\setminus\{y\})\cup\{x\}$ has $k$ vertices and at most $e_H(U)-\deg_U(y)+\deg_U(x)$ edges in $H$, so the minimality of $U$ gives
\[
\deg_U(x)-\deg_U(y)+2k\,q_Y(x)-2k\,q_Y(y)\ge 0.
\]
Averaging over $y\in U$ and using $\sum_{y\in U}\deg_U(y)=2e_H(U)$, we get $\deg_U(x)+2k\,q_Y(x)\ge2e_H(U)/k+2\sum_{y\in U}q_Y(y)$ for every $x\notin U$. We sum this inequality over $x\in J\setminus U$. There are at least $|J|/2$ such vertices, and we may add the nonnegative terms for $x\in J\cap U$ on the left. Thus
\[
\sum_{x\in J}\deg_U(x)+2k\sum_{x\in J}q_Y(x)\ge |J|\Bigl(\frac{e_H(U)}{k}+\sum_{y\in U}q_Y(y)\Bigr).
\]
By double counting, $\sum_{x\in J}\deg_U(x)=\sum_{y\in U}\deg_J(y)=|J|\sum_{y\in U}p(y)$. Moreover, $\sum_{x\in J}q_Y(x)=t^{-8}\sum_{i}\deg_J(y_i)\le\eta|J|$, since every $y_i$ lies in $J$. Dividing by $|J|$, we obtain
\[
\frac{e_H(U)}{k}\le \sum_{y\in U}\bigl(p(y)-q_Y(y)\bigr)+2\eta k\le \eta k+2\eta k,
\]
and the claim follows.

\paragraph{Pruning.}
Finally, we remove the vertices of large degree. By the claim, the degrees in $H[U]$ sum to $2e_H(U)\le6\eta k^2=\frac{3}{32}\varepsilon k^2$, so fewer than $3k/8$ vertices of $U$ have more than $\varepsilon k/4$ neighbors in $U$. The remaining vertices form a set $U'$ with $|U'|>5k/8$, and $H[U']$ has maximum degree at most $\varepsilon k/4\le\varepsilon(|U'|-1)$, since $|U'|-1\ge k/2-1\ge k/4$. Therefore, $U'$ is $\varepsilon$-restricted, and $|U'|\ge k/2\ge n/(2t^3)$. This completes the proof.
\end{proof}

\begin{remark}\label{rem:nik-optimal}
The exponents in \cref{cor:edits,thm:nikiforov} have the correct order in $D$. For the size of the restricted set, this follows from \cref{rem:rodl-optimal} by taking zero edits or zero forbidden copies. Even to guarantee a set of size at least $\gamma n$ for some $\gamma=\gamma(D,\varepsilon)>0$, the exponents governing the edit tolerance and the scale $m$ must grow at least linearly in $D$.

Fix $D\ge5$. Both constructions below use the following property of random graphs. In a random graph with independent edges of fixed probability $p$, every set of at least a fixed positive fraction of the vertices has density arbitrarily close to $p$ with high probability. Indeed, for any fixed tolerance the Chernoff bound gives a failure probability exponentially small in $n^2$ for each of at most $2^n$ sets.

For the copy bound in \cref{thm:nikiforov}, we first note that each $B\in\cB_D$ has at least $(D+1)2^{D-1}$ edges. Indeed, the witnesses for a shattered set of $D+1$ vertices give $(D+1)2^D$ incidences with that set, counting each edge at most twice. For a random graph $G$ with edge probability $2\varepsilon$, counting injections gives
\[
\mathbb E\sum_{B\in\cB_D}N_B(G)(m/n)^{|V(B)|}
\le\sum_{B\in\cB_D}m^{|V(B)|}(2\varepsilon)^{|E(B)|}.
\]
If $m\le\varepsilon^{-a}$ for fixed $a<(D+1)2^{D-1}/(2^{D+1}+D+1)$, this finite sum tends to zero with $\varepsilon$. For sufficiently small $\varepsilon$, the copy bound in \cref{thm:nikiforov} with this $m$ holds with probability at least $1/2$ by Markov's inequality. For large $n$, with high probability all sets of size at least $\gamma n$ have density strictly between $\varepsilon$ and $1-\varepsilon$. Thus the copy bound can hold even when no such set is $\varepsilon$-restricted. Hence the exponent of $1/\varepsilon$ in $m$ must be at least $(D+1)2^{D-1}/(2^{D+1}+D+1)$, which grows linearly in $D$.

For edits, let $k=\ceil{\varepsilon^{-1/(2\rho_D)}}$, with $\rho_D$ as in \cref{rem:rodl-optimal}. For sufficiently small $\varepsilon$, Sun, Wang, and Zeng \cite[Remark~5.2]{SWZ26} give a graph $F$ on $k$ vertices of neighborhood VC dimension at most $D$ with $\max\{\alpha(F),\omega(F)\}\le k^{3\rho_D/2}<1/(5\varepsilon)$. Let $n$ be a sufficiently large multiple of $k$. Replace each vertex by an independent set of size $n/k$, making two parts complete or anticomplete according to adjacency in $F$. A shattered set meets each part at most once and projects to a shattered set in $F$, so the resulting graph still has neighborhood VC dimension at most $D$. Placing a random graph of edge probability $1/2$ inside each part thus gives a graph $G$ within $n^2/(2k)\le\varepsilon^{1/(2\rho_D)}n^2/2$ edits of the family. By the property of random graphs above, we can ensure that every set of at least $4\varepsilon\gamma n$ vertices within a single part has density between $1/3$ and $2/3$.

To see that $G$ has no $\varepsilon$-restricted set of at least $\gamma n$ vertices, suppose that $|S|\ge\gamma n$ and $H[S]$ has maximum degree at most $\varepsilon(|S|-1)$ for some $H\in\{G,\overline G\}$. If a part contained $s>4\varepsilon|S|$ vertices of $S$, their average degree in $H[S]$ would be at least $(s-1)/3>\varepsilon(|S|-1)$ for large $n$. Repeatedly choose a remaining vertex $x$ of $S$ and discard its part and all parts joined to it in $H$. At most $4\varepsilon|S|$ vertices of $S$ lie in the part of $x$, and all other vertices of $S$ discarded in this step are neighbors of $x$ in $H$. Each step therefore removes at most $5\varepsilon|S|$ vertices of $S$, so the chosen parts give a clique or an independent set of size at least $1/(5\varepsilon)$ in $F$, a contradiction. Hence the exponent of $\varepsilon$ in the edit tolerance must be at least $1/(2\rho_D)$, which grows linearly in $D$.
\end{remark}

\section{Unavoidable Traces}\label{sec:traces}

In this section we prove \cref{thm:traces} and extend it to classes over larger alphabets. The binary bound is a direct consequence of \cref{thm:main}.

\subsection{Binary Traces}\label{sec:binary-traces}

Recall that $M(q)$ is the largest number of concepts in a class, on any domain, that contains none of $I_q$, $\Ib_q$, and $T_q$. Balogh and Bollob\'as \cite{BB05} and Balogh, Keevash, and Sudakov \cite{BKS05} state the problem with a chain as the third pattern. A class contains the \emph{chain} of order $q$ if there are concepts $h_1,\ldots,h_q$ and distinct points $x_1,\ldots,x_{q-1}$ such that $h_i(x_j)=1$ if and only if $j<i$. On these points the concepts are the indicators of the $q$ prefixes of $x_1,\ldots,x_{q-1}$, including the empty prefix.

\begin{observation}\label{rem:chain}
For every $q\ge2$, the largest number of concepts in a class that contains none of $I_q$, $\Ib_q$, and the chain of order $q$ lies between $M(q-1)$ and $M(q)$.
\end{observation}

\begin{proof}
Deleting the last column of $T_q$ and reversing the order of the rows and of the remaining columns gives the chain of order $q$. Thus every class avoiding this chain also avoids $T_q$, so the maximum is at most $M(q)$. Deleting the empty prefix from the chain and again reversing both orders gives $T_{q-1}$. Since $I_q$ and $\Ib_q$ contain $I_{q-1}$ and $\Ib_{q-1}$, respectively, the other inequality follows.
\end{proof}

\begin{proof}[Proof of \cref{thm:traces}]
Let $q\ge2$, and let $\cH$ be a class that contains none of $I_q$, $\Ib_q$, and $T_q$. Since every subclass of $\cH$ has the same property, we may assume that $\cH$ is finite. Then $\VC(\cH)\le\Tdim(\cH)\le q-1$ (see \cref{sec:results}), and $\sn(\cH)\le\iota(\cH,\cX)+\bar\iota(\cH,\cX)\le2(q-1)$ by \cref{lem:star-split}. Therefore, \cref{thm:main} gives
\[
|\cH|\le\bigl(1+2(q-1)+(q-1)\bigr)^{C(q-1)}=(3q-2)^{C(q-1)}.
\]
This completes the proof.
\end{proof}

By \cref{rem:chain}, the bound of \cref{thm:traces} also holds in the formulation with chains, which proves the conjecture of Balogh and Bollob\'as \cite{BB05}.

For fixed VC dimension, \cref{thm:ramsey} guarantees a pattern of polynomial order in the size $n$ of the class. Without a dimension bound, we can instead invert $M$.

\begin{corollary}\label{cor:unrestricted}
For every integer $n\ge2$, the smallest value of $r(\cH)$ over all classes $\cH$ with $n$ concepts is the largest integer $q$ with $M(q)<n$. In particular, this value is $\Omega(\log n/\log\log n)$.
\end{corollary}

\begin{proof}
Let $q$ be the minimum of $r(\cH)$ over classes of size $n$. We have $q\ge1$, since two distinct concepts differ at some point. By definition, $M(j)<n$ exactly when every class of size $n$ contains a pattern of order $j$, that is, when $j\le q$. Hence $q$ is the largest such $j$, and \cref{thm:traces} gives $n\le M(q+1)\le(3q+1)^{Cq}$. Either $q\ge\log n$ or $\log n\le Cq\log(3\log n+1)$, giving $q=\Omega(\log n/\log\log n)$ in both cases.
\end{proof}

For comparison, the bound $M(q)\le2^{O(q^2)}$ of Anstee and Lu \cite[Theorem~1.2]{AL14} shows only that the smallest value of $r(\cH)$ is $\Omega(\sqrt{\log n})$.

\subsection{Traces over Larger Alphabets}\label{sec:multicolour}

We now extend \cref{thm:traces} from binary classes to classes over a finite alphabet. In this setting, a theorem of Ding et al.\ \cite[Theorem~2.3]{DOOV96} implies that the analogue of $M(q)$ is finite, and Anstee and Lu \cite{AL14} obtained a quantitative bound. In contrast to $M(q)$, we allow different bounds on the orders of identities, which now include co-identities, and of thresholds. In our upper bound, the smaller of the two orders controls the exponent, and we give matching lower bounds when the two orders are sufficiently far apart.

To make this precise, fix an integer $k\ge2$, let $[k]=\{0,1,\ldots,k-1\}$, and consider classes $\cH\subseteq[k]^{\cX}$. For such classes, containment of a matrix with entries in $[k]$ and, for the proof, the region of disagreement $\DIS(F)$, the distance $\rho_w(h,g)=w(\{x\in\cX:h(x)\ne g(x)\})$, and the diameter $\diam_w(F)$ are defined by the same formulas as for binary classes. For distinct symbols $a,b\in[k]$ and an integer $j\ge1$, let $I_j(a,b)$ and $T_j(a,b)$ be the matrices obtained from $I_j$ and $T_j$ by replacing every $0$ by $a$ and every $1$ by $b$. Thus, $I_j(0,1)=I_j$, $I_j(1,0)=\Ib_j$, and $T_j(0,1)=T_j$, while the complement $T_j(1,0)$ of $T_j$ has ones precisely below the diagonal. Our $I_j(a,b)$ is denoted by $I_j(b,a)$ in \cite{AL14}.

We can now define the analogue of $M(q)$. For integers $p,q\ge1$, let $M_k(p,q)$ be the largest number of concepts in a class $\cH\subseteq[k]^{\cX}$, on any domain $\cX$, that contains neither $I_{p+1}(a,b)$ nor $T_{q+1}(a,b)$ for any distinct $a,b\in[k]$.

Unlike in $M(q)$, here $p$ and $q$ bound the orders allowed rather than the orders excluded, and even for $k=2$ we exclude both a threshold and its complement. For $q\ge2$, the functions $M$ and $M_2$ are related by
\[
M_2(q-1,q-1)\le M(q)\le M_2(q,q).
\]
The first inequality is immediate. For the second, observe that $T_{q+1}(1,0)$ contains $T_q$ after deleting the first row and last column and reversing both orders. We prove the following bounds on $M_k(p,q)$.

\begin{theorem}\label{thm:multicolour}
For every integer $k\ge2$, there is a constant $C_k>0$ depending only on $k$ such that the following holds.
\begin{enumerate}[label=(\roman*)]
    \item For all integers $p,q\ge1$, we have $\log M_k(p,q)\le C_k\min\{p,q\}\log(1+p+q)$.
    \item For all integers $p\ge1$ and $q>p^2$, we have $\log M_k(p,q)\ge\frac14\,p\log(1+q)$.
    \item For all integers $q\ge2$ and $p\ge q^2$, we have $\log M_k(p,q)\ge\frac14\,q\log p$.
\end{enumerate}
Consequently, $\log M_k(p,q)=\Theta_k\bigl(\min\{p,q\}\log(1+p+q)\bigr)$ in the ranges of \textup{(ii)} and \textup{(iii)}.
\end{theorem}

For equal orders, Anstee and Lu \cite[Theorem~1.2]{AL14} proved, in the transposed setting where concepts are columns, that $M_k(q-1,q-1)\le2^{O_k(q^2)}$. \Cref{thm:multicolour} improves this to $q^{O_k(q)}$.

The proof of the upper bound follows that of \cref{thm:main}. We apply the weighted shattering argument of \cref{sec:close} to a binary class that records, for every point $x$ and symbol $a$, whether a concept takes the value $a$ at $x$. This class lives on the pairs $(x,a)$, but we still measure distances and select points on $\cX$. In the joining step, the three patterns of \cref{sec:join} become squares, defined below, with one symbol above the diagonal and one below it. In the following lemmas, $\cX$ is finite and $\cH\subseteq[k]^{\cX}$ is a class with at least two concepts.

\paragraph{Indicators.}
We first define this binary class. For $h\in[k]^{\cX}$, define $\widehat h:\cX\times[k]\to\{0,1\}$ by $\widehat h(x,a)=\mathbf{1}\{h(x)=a\}$, and for $F\subseteq\cH$ let $\widehat F=\{\widehat h:h\in F\}$. We call the elements of $\cX\times[k]$ \emph{questions}, since $\widehat h(x,a)$ answers whether $h(x)=a$. The map $h\mapsto\widehat h$ is injective, so $|\widehat F|=|F|$. In place of $d$, we use $d_G=\VC(\widehat\cH)$, where the subscript $G$ stands for the \emph{graph dimension} of $\cH$ \cite[Definition~3]{DSBS15}. Since $|\cH|\ge2$, two distinct concepts $h,g\in\cH$ differ at some point $x$, and then $\widehat h(x,h(x))=1\ne\widehat g(x,h(x))$, so that $\widehat\cH$ shatters $\{(x,h(x))\}$ and $d_G\ge1$.

To run the lemmas of \cref{sec:close} on $\widehat\cH$, we transfer weights to the questions: every weight $w$ on $\cX$ induces the weight $\widehat w(x,a)=w(x)/2$ on $\cX\times[k]$. If $h(x)\ne g(x)$, then $\widehat h$ and $\widehat g$ differ on exactly two of the $k$ questions at $x$, namely $(x,h(x))$ and $(x,g(x))$. If $h(x)=g(x)$, they agree on all $k$ questions. Thus the factor $1/2$ ensures that $\rho_{\widehat w}(\widehat h,\widehat g)=\rho_w(h,g)$ for all $h,g\in[k]^{\cX}$. The loss in the ratio under a change of weights now depends on $k$, because a probability distribution on $\cX$ induces a weight of total mass $k/2$ on the questions. The following lemma is the counterpart of \cref{lem:reweight}(ii).

\begin{lemma}\label{lem:multi-reweight}
Let $w$ be a weight on $\cX$, let $\nu$ be a probability distribution on $\cX$, and let $u=256(w+d_G\nu)$. Every nonempty $A\subseteq\cH$ contains a nonempty $B$ with $\diam_u(B)\le4d_G$ and
\[
R_{\widehat u}(\widehat B)\ge2^{-(25+3k)d_G}\,R_{\widehat w}(\widehat A).
\]
\end{lemma}

\begin{proof}
We apply the lemmas of \cref{sec:close} to the class $\widehat\cH$ on the finite domain $\cX\times[k]$, whose shattered sets have at most $d_G$ elements. Since $\widehat u=256(\widehat w+d_G\widehat\nu)$, \cref{lem:reweight}(i) with $\gamma=256$ and $v=d_G\widehat\nu$, whose total weight is $d_Gk/2$, gives $Z_{\widehat u}(\widehat A)\le(256e^{k/2})^{d_G}\,Z_{\widehat w}(\widehat A)$, that is, $R_{\widehat u}(\widehat A)\ge R_{\widehat w}(\widehat A)/(256e^{k/2})^{3d_G}$. By \cref{lem:close} for the weight $\widehat u$, there is a nonempty $B\subseteq A$ with $\diam_u(B)=\diam_{\widehat u}(\widehat B)\le4d_G$ and
\[
R_{\widehat u}(\widehat B)\ge \frac{R_{\widehat u}(\widehat A)}{2}\ge \frac{R_{\widehat w}(\widehat A)}{2(256e^{k/2})^{3d_G}}\ge 2^{-(25+3k)d_G}\,R_{\widehat w}(\widehat A),
\]
where the last inequality holds because $e^{3/2}<2^3$ and $d_G\ge1$.
\end{proof}

\paragraph{Squares.}
We now turn to the joining step. For $F\subseteq\cH$, $Y\subseteq\cX$, and symbols $a\le b$ in $[k]$, a \emph{square of type $(a,b)$} and order $j$ in $F$ on $Y$ consists of concepts $h_1,\ldots,h_j\in F$, not necessarily distinct, and distinct points $y_1,\ldots,y_j\in Y$ such that $h_i(y_{i'})=a$ whenever $i<i'$ and $h_i(y_{i'})=b$ whenever $i>i'$. If $a=b$, we also require that $h_i(y_i)\ne a$ for every $i$. Thus, a square of type $(a,b)$ has $a$ above its diagonal and $b$ below it, and its diagonal is free if $a<b$ and avoids $a$ if $a=b$. Reversing the order of the concepts and of the points exchanges the two sides of the diagonal, and therefore we need only the types with $a\le b$. Let $\sigma_{ab}(F,Y)$ be the largest order of a square of type $(a,b)$ in $F$ on $Y$ (or zero if there is none), and, in place of the pattern product $P$ of \cref{sec:join}, let
\[
P_k(F,Y)=\prod_{a\le b}\sigma_{ab}(F,Y),
\]
a product of $k(k+1)/2$ factors, each nondecreasing in $F$ and in $Y$. For $k=2$, the squares of types $(0,0)$ and $(1,1)$ are the copies of $I_j$ and $\Ib_j$, and a copy of $T_j$, with its concepts and points listed in reverse order, is a square of type $(0,1)$. Since the diagonal of a square of type $(0,1)$ is unrestricted, $P_2$ can differ from $P$.

If $Y\subseteq\DIS(F)$ is nonempty, then $P_k(F,Y)\ge1$. Indeed, fix $y\in Y$. For $a<b$, any concept of $F$ gives a square of type $(a,b)$ and order one on $\{y\}$. For $a=b$, it suffices to choose $h\in F$ with $h(y)\ne a$, which is possible since $y\in\DIS(F)$.

We adapt the notion of boundedness from \cref{sec:join}, with exponent $k$ in place of $2$ for a reason explained below. For $\beta>0$, we say that a set $Y\subseteq\cX$ is \emph{$\beta$-bounded over $[k]$} for $F\subseteq\cH$ if $Y\subseteq\DIS(F)$ and $|Y'|\le\beta P_k(F,Y')^k$ for every $Y'\subseteq Y$. We omit ``over $[k]$'' in the rest of this subsection. As before, every subset of a $\beta$-bounded set for $F$ is again $\beta$-bounded for $F$, and by the previous paragraph, $\{x\}$ is $1$-bounded for $F$ whenever $x\in\DIS(F)$.

The next lemma is the counterpart of \cref{lem:join}. As there, at each point selected for one of the two joined subclasses, the concepts of the other subclass take a common value. In the binary case, the more frequent of the two values occurs at least at half of these points, but over $[k]$ the most frequent symbol may occur only at a fraction $1/k$ of them. The $k$-th power in the definition of boundedness makes up for this loss, since halving $P_k$ divides $P_k^k$ by $2^k\ge2k$.

\begin{lemma}\label{lem:multi-join}
Let $\beta>0$ and $F_1,F_2\subseteq\cH$, and let $Y_1$ and $Y_2$ be $\beta$-bounded for $F_1$ and $F_2$, respectively. Suppose that $Y_1\cap\DIS(F_2)=\emptyset$ and $Y_2\cap\DIS(F_1)=\emptyset$. Then $Y_1$ and $Y_2$ are disjoint, and $Y_1\cup Y_2$ is $\frac32\beta$-bounded for $F_1\cup F_2$.
\end{lemma}

\begin{proof}
Since $Y_1\subseteq\DIS(F_1)$ and $Y_2\cap\DIS(F_1)=\emptyset$, the sets $Y_1$ and $Y_2$ are disjoint, and $Y_1\cup Y_2\subseteq\DIS(F_1\cup F_2)$. Now fix $Y\subseteq Y_1\cup Y_2$, and let $P=P_k(F_1\cup F_2,Y)$. We need to show that $|Y|\le\frac32\beta P^k$. If $Y\subseteq Y_i$ for some $i$, then $|Y|\le\beta P_k(F_i,Y)^k\le\beta P^k$. Otherwise, $Y$ meets both $Y_1\subseteq\DIS(F_1)$ and $Y_2\subseteq\DIS(F_2)$, so that $F_1$ and $F_2$ are nonempty. For each $i\in\{1,2\}$, the concepts of $F_{3-i}$ agree at every point of $Y_i$, since $Y_i\cap\DIS(F_{3-i})=\emptyset$. Partition $Y\cap Y_i$ according to their common value at each point. Let $Y_i'$ be a largest part and $a_i$ the corresponding symbol. Then $|Y\cap Y_i|\le k|Y_i'|$.

We claim that $P_k(F_1,Y_1')+P_k(F_2,Y_2')\le P$. By symmetry we may assume that $a_2\le a_1$. Put $a=a_2$ and $b=a_1$. For $i=1,2$, take a square of type $(a,b)$ and order $\sigma_{ab}(F_i,Y_i')$ in $F_i$ on $Y_i'$. List the concepts and points of the first square before those of the second. The points are distinct, since $Y_1'$ and $Y_2'$ are disjoint, and the two squares form the diagonal blocks of the resulting matrix. The concepts of $F_1$ equal $a$ on $Y_2'$ and those of $F_2$ equal $b$ on $Y_1'$, so the matrix is a square of type $(a,b)$ in $F_1\cup F_2$ on $Y_1'\cup Y_2'$. The other factors of $P$ are at least the corresponding factors of $P_k(F_1,Y_1')$ and of $P_k(F_2,Y_2')$, so
\[
P\ge \bigl(\sigma_{ab}(F_1,Y_1')+\sigma_{ab}(F_2,Y_2')\bigr)\prod_{(a',b')\ne(a,b)}\max_{i\in\{1,2\}}\sigma_{a'b'}(F_i,Y_i')\ge P_k(F_1,Y_1')+P_k(F_2,Y_2'),
\]
where the product is over the pairs $a'\le b'$ in $[k]$ other than $(a,b)$, and the claim follows.

By the claim, $P_k(F_i,Y_i')\le P/2$ for some $i$. For this $i$, we have $|Y\cap Y_i|\le k|Y_i'|\le k\beta(P/2)^k$, since $Y_i'\subseteq Y_i$. Moreover, $|Y\cap Y_{3-i}|\le\beta P_k(F_{3-i},Y\cap Y_{3-i})^k\le\beta P^k$. Since $k2^{-k}\le1/2$ for $k\ge2$, we conclude that $|Y|\le(1+k2^{-k})\beta P^k\le\frac32\beta P^k$, as required.
\end{proof}

With \cref{lem:multi-reweight,lem:multi-join}, the selection of points in \cref{sec:select} carries over. For a candidate $(F,Y)$ (see \cref{cl:candidates}), we still double the mass of the points of $\DIS(F)\subseteq\cX$, not of questions.

\begin{lemma}\label{lem:multi-select}
Let $\ell\ge0$ be an integer, let $w$ be a weight on $\cX$, and let $A\subseteq\cH$ be nonempty with $\diam_w(A)\le4d_G$ and $R_{\widehat w}(\widehat A)>2^{(25+3k)d_G\ell}$. Then there are $F\subseteq A$ and $Y\subseteq\cX$ such that $w(\DIS(F))\le8d_G$, $|Y|\ge(7/4)^\ell$, and $Y$ is $(3/2)^\ell$-bounded for $F$.
\end{lemma}

\begin{proof}
We use induction on $\ell$, as in \cref{lem:select}. For $\ell=0$, we have $|A|\ge R_{\widehat w}(\widehat A)>1$, so choose distinct $h,g\in A$ and a point $x$ where they differ. Then $F=\{h,g\}$ satisfies $w(\DIS(F))=\rho_w(h,g)\le4d_G$, and $Y=\{x\}$ is $1$-bounded for $F$, as noted after the definition of boundedness.

The induction step follows the proof of \cref{lem:select}, with $d_G$ in place of $d$, $R_{\widehat w}(\widehat A)$ in place of $R_w(A)$, $2^{(25+3k)d_G}$ in place of $2^{31d}$, and \cref{lem:multi-reweight,lem:multi-join} in place of \cref{lem:reweight,lem:join}. As before, discarding points preserves boundedness.
\end{proof}

So far, we have not used the forbidden matrices. They enter the proof only through the following bounds.

\begin{observation}\label{obs:multi-bounds}
Suppose that $\cH$ contains neither $I_{p+1}(a,b)$ nor $T_{q+1}(a,b)$ for any distinct $a,b\in[k]$. Then $d_G=O_k(\min\{p,q\})$. Moreover, for all $F\subseteq\cH$ and $Y\subseteq\cX$, we have $\sigma_{aa}(F,Y)\le(k-1)p$ for every $a\in[k]$, and $\sigma_{ab}(F,Y)\le2q+1$ for all $a<b$ in $[k]$.
\end{observation}

\begin{proof}
We bound $d_G$ through the Natarajan dimension $d_N$ of $\cH$, the largest size of a set of points to each of which one can assign two distinct symbols so that every choice of one symbol per point is realized by a concept. By the comparison of Ben-David et al.\ (see \cite[Definition~4 and (2)]{DSBS15}), we have $d_G\le4.67(\log k)d_N$. Fix such a set of $d_N$ points. Some unordered pair of symbols is assigned to $t\ge d_N/\binom{k}{2}$ of them. All binary patterns over that pair occur on these $t$ points, including an identity and a threshold of order $t$. Thus $d_N\le\binom{k}{2}\min\{p,q\}$, which together with the comparison above gives $d_G=O_k(\min\{p,q\})$.

To bound $\sigma_{aa}$, take a square of type $(a,a)$ with concepts $h_1,\ldots,h_j$ and points $y_1,\ldots,y_j$. Group the indices $i$ according to the symbol $h_i(y_i)\ne a$. Each nonempty group of size $t$ with common symbol $b$ gives a copy of $I_t(a,b)$, so $t\le p$ and hence $j\le(k-1)p$.

Finally, let $a<b$, and consider a square of type $(a,b)$ and order $j$ with concepts $h_1,\ldots,h_j$ and points $y_1,\ldots,y_j$. If $j=1$, the bound is immediate. Otherwise, put $r=\floor{j/2}$. The concepts $h_1,h_3,\ldots,h_{2r-1}$ on the points $y_2,y_4,\ldots,y_{2r}$ form a copy of $T_r(b,a)$, since $2s-1<2s'$ exactly when $s\le s'$. Thus $r\le q$ and $j\le2q+1$.
\end{proof}

\begin{proof}[Proof of \cref{thm:multicolour}]
To show the upper bound, let $\cH\subseteq[k]^{\cX}$ be a class that contains neither $I_{p+1}(a,b)$ nor $T_{q+1}(a,b)$ for any distinct $a,b\in[k]$. It suffices to bound the finite subclasses of $\cH$, which have the same property. For each pair of distinct concepts in such a subclass, keep one point at which they differ. Restricting to these points preserves the size of the subclass and cannot introduce a forbidden matrix. Since the bound is trivial for a single concept, we may assume that $\cX$ and $\cH$ are finite and that $|\cH|\ge2$.

As in the proof of \cref{thm:main}, let $\ell\ge0$ be the largest integer with $|\cH|>2^{(25+3k)d_G\ell}$. Since $\diam_0(\cH)=0$ and $R_0(\widehat\cH)=|\cH|$, \cref{lem:multi-select} with $w=0$ and $A=\cH$ gives $F\subseteq\cH$ and $Y\subseteq\cX$ with $(7/4)^\ell\le|Y|\le(3/2)^\ell P_k(F,Y)^k$. By \cref{obs:multi-bounds}, each of the $k(k+1)/2$ factors of $P_k(F,Y)$ is at most $(k-1)p$ or $2q+1$, and hence at most $k(1+p+q)$. It follows that
\[
(7/6)^\ell\le P_k(F,Y)^k\le\bigl(k(1+p+q)\bigr)^{k^2(k+1)/2},
\]
so that $\ell=O_k(\log(1+p+q))$. By the choice of $\ell$ and \cref{obs:multi-bounds}, we conclude that
\[
\log|\cH|\le(25+3k)\,d_G\,(\ell+1)=O_k\bigl(\min\{p,q\}\log(1+p+q)\bigr).
\]

For both lower bounds, we use classes with values in $\{0,1\}\subseteq[k]$. Such a class contains no matrix $I_j(a,b)$ or $T_j(a,b)$ with $j\ge2$ and $\{a,b\}\ne\{0,1\}$, since such a matrix contains both symbols $a$ and $b$. Moreover, since $I_j(0,1)=I_j$, $I_j(1,0)=\Ib_j$, and $T_j(0,1)=T_j$, a binary class is counted by $M_k(p,q)$ as soon as it contains none of $I_{p+1}$, $\Ib_{p+1}$, $T_{q+1}$, and $T_{q+1}(1,0)$.

For \textup{(ii)}, let $q>p^2$ and put $z=\floor{q/p}$. Take $\cX$ to be the union of $p$ disjoint sequences of $z$ points each. Let $\cH$ consist of the indicators of the sets that meet every sequence in a prefix, that is, in its first $i$ points for some $0\le i\le z$. There are $z+1$ choices of a prefix in each sequence, so $|\cH|=(z+1)^p$. It remains to check the forbidden matrices. In a copy of $I_j$ or $\Ib_j$ with $j\ge2$, formed by concepts $h_1,\ldots,h_j$, the sets $\{i:h_i(x)=1\}$ for the points $x$ of the copy are pairwise incomparable under inclusion. On the other hand, if $x$ precedes $y$ in a sequence, then every concept that is one at $y$ is also one at $x$. Hence, the points of such a copy lie in distinct sequences, and $j\le p$. Moreover, a copy of $T_j$ or of $T_j(1,0)$ uses $j$ distinct points, so $j\le pz\le q$. Therefore, $\cH$ is counted by $M_k(p,q)$, and
\[
M_k(p,q)\ge(z+1)^p>(q/p)^p\ge q^{p/2},
\]
where the last inequality uses $p^2<q$. Since $q^2\ge1+q$, it follows that $\log M_k(p,q)\ge\frac14\,p\log(1+q)$, which proves part (ii).

For \textup{(iii)}, let $q\ge2$ and $p\ge q^2$. Let $\cX$ be the union of $q-1$ disjoint blocks of $\floor{p/(q-1)}$ points each, and let $\cH$ consist of the indicators of all sets that meet each block in at most one point. There are $1+\floor{p/(q-1)}$ choices in each block, so $|\cH|=\bigl(1+\floor{p/(q-1)}\bigr)^{q-1}$. The domain has at most $p$ points, so neither $I_{p+1}$ nor $\Ib_{p+1}$ occurs. Both $T_{q+1}$ and its complement have a row with at least $q$ ones, whereas each concept has at most $q-1$. Hence
\[
M_k(p,q)\ge\bigl(1+\floor{p/(q-1)}\bigr)^{q-1}
\ge p^{(q-1)/2}\ge p^{q/4},
\]
where we used $q-1\le\sqrt p$. This proves \textup{(iii)} and completes the proof.
\end{proof}

\section*{Acknowledgments}

Steve Hanneke acknowledges support by grant no.\ 2024243 from the United States--Israel Binational Science Foundation (BSF).

\section*{AI Disclosure}

The authors conjectured that every finite binary concept class $\cH$ satisfies $|\cH|\le(1+\sn(\cH)+\Tdim(\cH))^{O(\VC(\cH))}$, motivated by their work on other problems. The proof of this bound was found by ChatGPT 6.3 Astra. However, the version presented here was refined by the authors in several places. The connections and implications of this bound were then explored through an iterative process involving the authors, ChatGPT 6.3 Astra, and Claude Opus 5.5. The manuscript was subsequently written by the authors with additional assistance from Claude, ChatGPT, and Gemini. The authors take full responsibility for all content in the paper.

\clearpage

\phantomsection
\addcontentsline{toc}{section}{References}
\renewcommand{\bibfont}{\small}
\urlstyle{same}
\bibliography{references}

\newcommand{\etalchar}[1]{$^{#1}$}
\begin{thebibliography}{DSBDSS15}

\bibitem[ABL{\etalchar{+}}22]{ABLMM22}
Noga Alon, Mark Bun, Roi Livni, Maryanthe Malliaris, and Shay Moran.
\newblock Private and online learnability are equivalent.
\newblock {\em Journal of the ACM}, 69(4):28:1--28:34, 2022.
\newblock \href {https://doi.org/10.1145/3526074} {\path{doi:10.1145/3526074}}.

\bibitem[AL14]{AL14}
Richard~P. Anstee and Linyuan Lu.
\newblock Unavoidable multicoloured families of configurations.
\newblock arXiv:1409.4123, 2014.
\newblock URL: \url{https://arxiv.org/abs/1409.4123}.

\bibitem[Ale97]{Ale97}
Vladimir~E. Alekseev.
\newblock On lower layers of a lattice of hereditary classes of graphs.
\newblock {\em Diskretny{\u{\i}} Analiz i Issledovanie Operatsi{\u{\i}}, Seriya
  1}, 4(1):3--12, 1997.
\newblock In Russian.

\bibitem[ALMM19]{ALMM19}
Noga Alon, Roi Livni, Maryanthe Malliaris, and Shay Moran.
\newblock Private {PAC} learning implies finite {Littlestone} dimension.
\newblock In {\em Proceedings of the 51st Annual ACM SIGACT Symposium on Theory
  of Computing (STOC)}, pages 852--860. ACM, 2019.
\newblock arXiv:1806.00949.
\newblock \href {https://doi.org/10.1145/3313276.3316312}
  {\path{doi:10.1145/3313276.3316312}}.

\bibitem[Ass83]{Ass83}
Patrick Assouad.
\newblock Densit{\'e} et dimension.
\newblock {\em Annales de l'Institut Fourier}, 33(3):233--282, 1983.
\newblock \href {https://doi.org/10.5802/aif.938} {\path{doi:10.5802/aif.938}}.

\bibitem[BB05]{BB05}
J{\'o}zsef Balogh and B{\'e}la Bollob{\'a}s.
\newblock Unavoidable traces of set systems.
\newblock {\em Combinatorica}, 25(6):633--643, 2005.
\newblock \href {https://doi.org/10.1007/s00493-005-0039-x}
  {\path{doi:10.1007/s00493-005-0039-x}}.

\bibitem[BDPSS09]{BDPSS09}
Shai Ben-David, D{\'a}vid P{\'a}l, and Shai Shalev-Shwartz.
\newblock Agnostic online learning.
\newblock In {\em Proceedings of the 22nd Annual Conference on Learning Theory
  (COLT)}, 2009.
\newblock URL: \url{https://www.learningtheory.org/colt2009/papers/032.pdf}.

\bibitem[BEG{\etalchar{+}}26]{BEGNY26}
Mo{\"i}se Blanchard, Ezra Edelman, Surbhi Goel, Shyam Narayanan, and Jialin Yu.
\newblock Tight mistake--abstention tradeoffs for sequential prediction under
  adversarial injections.
\newblock arXiv:2611.28579, 2026.
\newblock URL: \url{https://arxiv.org/abs/2611.28579}.

\bibitem[BEHW89]{BEHW89}
Anselm Blumer, Andrzej Ehrenfeucht, David Haussler, and Manfred~K. Warmuth.
\newblock Learnability and the {Vapnik}-{Chervonenkis} dimension.
\newblock {\em Journal of the ACM}, 36(4):929--965, 1989.
\newblock \href {https://doi.org/10.1145/76359.76371}
  {\path{doi:10.1145/76359.76371}}.

\bibitem[BFP26]{BFP26}
Matija Buci{\'c}, Jacob Fox, and Huy~Tuan Pham.
\newblock Equivalence between {E}rd{\H{o}}s--{H}ajnal and polynomial {R}{\"o}dl
  and {N}ikiforov conjectures.
\newblock {\em Bulletin of the London Mathematical Society}, 58(10):e70493,
  2026.
\newblock arXiv:2403.08303.
\newblock \href {https://doi.org/10.1112/blms.70493}
  {\path{doi:10.1112/blms.70493}}.

\bibitem[BKS05]{BKS05}
J{\'o}zsef Balogh, Peter Keevash, and Benny Sudakov.
\newblock Disjoint representability of sets and their complements.
\newblock {\em Journal of Combinatorial Theory, Series B}, 95(1):12--28, 2005.
\newblock \href {https://doi.org/10.1016/j.jctb.2005.02.005}
  {\path{doi:10.1016/j.jctb.2005.02.005}}.

\bibitem[BLM20]{BLM20}
Mark Bun, Roi Livni, and Shay Moran.
\newblock An equivalence between private classification and online prediction.
\newblock In {\em Proceedings of the 61st Annual IEEE Symposium on Foundations
  of Computer Science (FOCS)}, pages 389--402. IEEE, 2020.
\newblock arXiv:2003.00563.
\newblock \href {https://doi.org/10.1109/FOCS46700.2020.00044}
  {\path{doi:10.1109/FOCS46700.2020.00044}}.

\bibitem[CW89]{CW89}
Bernard Chazelle and Emo Welzl.
\newblock Quasi-optimal range searching in spaces of finite {VC}-dimension.
\newblock {\em Discrete \& Computational Geometry}, 4(5):467--489, 1989.
\newblock \href {https://doi.org/10.1007/BF02187743}
  {\path{doi:10.1007/BF02187743}}.

\bibitem[DOOV96]{DOOV96}
Guoli Ding, Bogdan Oporowski, James Oxley, and Dirk Vertigan.
\newblock Unavoidable minors of large 3-connected binary matroids.
\newblock {\em Journal of Combinatorial Theory, Series B}, 66(2):334--360,
  1996.
\newblock \href {https://doi.org/10.1006/jctb.1996.0026}
  {\path{doi:10.1006/jctb.1996.0026}}.

\bibitem[DSBDSS15]{DSBS15}
Amit Daniely, Sivan Sabato, Shai Ben-David, and Shai Shalev-Shwartz.
\newblock Multiclass learnability and the {ERM} principle.
\newblock {\em Journal of Machine Learning Research}, 16(72):2377--2404, 2015.
\newblock URL: \url{https://www.jmlr.org/papers/v16/daniely15a.html}.

\bibitem[EH77]{EH77}
Paul Erd{\H{o}}s and Andr{\'a}s Hajnal.
\newblock On spanned subgraphs of graphs.
\newblock In {\em Contributions to Graph Theory and Its Applications (Internat.
  Colloq., Oberhof, 1977)}, pages 80--96. Technische Hochschule Ilmenau,
  Ilmenau, 1977.

\bibitem[EH89]{EH89}
Paul Erd{\H{o}}s and Andr{\'a}s Hajnal.
\newblock {R}amsey-type theorems.
\newblock {\em Discrete Applied Mathematics}, 25(1--2):37--52, 1989.
\newblock \href {https://doi.org/10.1016/0166-218X(89)90045-0}
  {\path{doi:10.1016/0166-218X(89)90045-0}}.

\bibitem[Erd47]{Erd47}
Paul Erd{\H{o}}s.
\newblock Some remarks on the theory of graphs.
\newblock {\em Bulletin of the American Mathematical Society}, 53(4):292--294,
  1947.
\newblock \href {https://doi.org/10.1090/S0002-9904-1947-08785-1}
  {\path{doi:10.1090/S0002-9904-1947-08785-1}}.

\bibitem[ES35]{ES35}
Paul Erd{\H{o}}s and George Szekeres.
\newblock A combinatorial problem in geometry.
\newblock {\em Compositio Mathematica}, 2:463--470, 1935.
\newblock URL: \url{https://www.numdam.org/item/CM_1935__2__463_0}.

\bibitem[FNSS25]{FNSS25}
Jacob Fox, Tung Nguyen, Alex Scott, and Paul Seymour.
\newblock Induced subgraph density. {II}. {S}parse and dense sets in cographs.
\newblock {\em European Journal of Combinatorics}, 124:104075, 2025.
\newblock arXiv:2307.00801.
\newblock \href {https://doi.org/10.1016/j.ejc.2024.104075}
  {\path{doi:10.1016/j.ejc.2024.104075}}.

\bibitem[FPS19]{FPS19}
Jacob Fox, J{\'a}nos Pach, and Andrew Suk.
\newblock {E}rd{\H{o}}s--{H}ajnal conjecture for graphs with bounded
  {VC}-dimension.
\newblock {\em Discrete \& Computational Geometry}, 61(4):809--829, 2019.
\newblock arXiv:1710.03745.
\newblock \href {https://doi.org/10.1007/s00454-018-0046-5}
  {\path{doi:10.1007/s00454-018-0046-5}}.

\bibitem[FRSLX21]{FRSX21}
Dylan~J. Foster, Alexander Rakhlin, David Simchi-Levi, and Yunzong Xu.
\newblock Instance-dependent complexity of contextual bandits and reinforcement
  learning: A disagreement-based perspective.
\newblock In {\em Proceedings of the 34th Conference on Learning Theory},
  volume 134 of {\em Proceedings of Machine Learning Research}, page 2059.
  PMLR, 2021.
\newblock Extended abstract; full version arXiv:2010.03104.
\newblock URL: \url{https://proceedings.mlr.press/v134/foster21a.html}.

\bibitem[FS08]{FS08}
Jacob Fox and Benny Sudakov.
\newblock Induced {R}amsey-type theorems.
\newblock {\em Advances in Mathematics}, 219(6):1771--1800, 2008.
\newblock arXiv:0706.4112.
\newblock \href {https://doi.org/10.1016/j.aim.2008.07.009}
  {\path{doi:10.1016/j.aim.2008.07.009}}.

\bibitem[GHMS23]{GHMS23}
Surbhi Goel, Steve Hanneke, Shay Moran, and Abhishek Shetty.
\newblock Adversarial resilience in sequential prediction via abstention.
\newblock In {\em Advances in Neural Information Processing Systems 36 (NeurIPS
  2023)}, pages 8027--8047, 2023.
\newblock arXiv:2306.13119.
\newblock \href {https://doi.org/10.52202/075280-0352}
  {\path{doi:10.52202/075280-0352}}.

\bibitem[GMRT04]{GMRT04}
Sylvain Gravier, Fr{\'e}d{\'e}ric Maffray, J{\'e}r{\^o}me Renault, and Nicolas
  Trotignon.
\newblock {R}amsey-type results on singletons, co-singletons and monotone
  sequences in large collections of sets.
\newblock {\em European Journal of Combinatorics}, 25(5):719--734, 2004.
\newblock \href {https://doi.org/10.1016/j.ejc.2003.10.004}
  {\path{doi:10.1016/j.ejc.2003.10.004}}.

\bibitem[Han24]{Han24}
Steve Hanneke.
\newblock The star number and eluder dimension: Elementary observations about
  the dimensions of disagreement.
\newblock In {\em Proceedings of the 37th Conference on Learning Theory},
  volume 247 of {\em Proceedings of Machine Learning Research}, pages
  2308--2359. PMLR, 2024.
\newblock URL: \url{https://proceedings.mlr.press/v247/hanneke24a.html}.

\bibitem[Hau95]{Hau95}
David Haussler.
\newblock Sphere packing numbers for subsets of the {Boolean} $n$-cube with
  bounded {Vapnik}-{Chervonenkis} dimension.
\newblock {\em Journal of Combinatorial Theory, Series A}, 69(2):217--232,
  1995.
\newblock \href {https://doi.org/10.1016/0097-3165(95)90052-7}
  {\path{doi:10.1016/0097-3165(95)90052-7}}.

\bibitem[HLW94]{HLW94}
David Haussler, Nick Littlestone, and Manfred~K. Warmuth.
\newblock Predicting $\{0,1\}$-functions on randomly drawn points.
\newblock {\em Information and Computation}, 115(2):248--292, 1994.
\newblock \href {https://doi.org/10.1006/inco.1994.1097}
  {\path{doi:10.1006/inco.1994.1097}}.

\bibitem[Hon26]{Hon26}
Tom{\'a}{\v{s}} Hons.
\newblock A polynomial {R}amsey statement for bounded {VC}-dimension.
\newblock {\em European Journal of Combinatorics}, 133:104303, 2026.
\newblock arXiv:2502.20461.
\newblock \href {https://doi.org/10.1016/j.ejc.2025.104303}
  {\path{doi:10.1016/j.ejc.2025.104303}}.

\bibitem[HY15]{HY15}
Steve Hanneke and Liu Yang.
\newblock Minimax analysis of active learning.
\newblock {\em Journal of Machine Learning Research}, 16(109):3487--3602, 2015.
\newblock URL: \url{https://www.jmlr.org/papers/v16/hanneke15a.html}.

\bibitem[Lit88]{Lit88}
Nick Littlestone.
\newblock Learning quickly when irrelevant attributes abound: A new
  linear-threshold algorithm.
\newblock {\em Machine Learning}, 2(4):285--318, 1988.
\newblock \href {https://doi.org/10.1007/BF00116827}
  {\path{doi:10.1007/BF00116827}}.

\bibitem[LKFS22]{LKFS22}
Gene Li, Pritish Kamath, Dylan~J. Foster, and Nathan Srebro.
\newblock Understanding the eluder dimension.
\newblock In {\em Advances in Neural Information Processing Systems 35 (NeurIPS
  2022)}, pages 23737--23750, 2022.
\newblock arXiv:2104.06970.
\newblock \href {https://doi.org/10.52202/068431-1724}
  {\path{doi:10.52202/068431-1724}}.

\bibitem[Nik06]{Nik06}
Vladimir Nikiforov.
\newblock Edge distribution of graphs with few copies of a given graph.
\newblock {\em Combinatorics, Probability and Computing}, 15(6):895--902, 2006.
\newblock \href {https://doi.org/10.1017/S0963548306007723}
  {\path{doi:10.1017/S0963548306007723}}.

\bibitem[NSS25]{NSS25}
Tung Nguyen, Alex Scott, and Paul Seymour.
\newblock Induced subgraph density. {VI}. {B}ounded {VC}-dimension.
\newblock {\em Advances in Mathematics}, 482:110601, 2025.
\newblock arXiv:2312.15572.
\newblock \href {https://doi.org/10.1016/j.aim.2025.110601}
  {\path{doi:10.1016/j.aim.2025.110601}}.

\bibitem[R{\"o}d86]{Rod86}
Vojt{\v{e}}ch R{\"o}dl.
\newblock On universality of graphs with uniformly distributed edges.
\newblock {\em Discrete Mathematics}, 59(1--2):125--134, 1986.
\newblock \href {https://doi.org/10.1016/0012-365X(86)90076-2}
  {\path{doi:10.1016/0012-365X(86)90076-2}}.

\bibitem[RV13]{RV13}
Daniel Russo and Benjamin {Van Roy}.
\newblock Eluder dimension and the sample complexity of optimistic exploration.
\newblock In {\em Advances in Neural Information Processing Systems 26 (NIPS
  2013)}, pages 2256--2264, 2013.
\newblock URL:
  \url{https://papers.nips.cc/paper_files/paper/2013/hash/41bfd20a38bb1b0bec75acf0845530a7-Abstract.html}.

\bibitem[Sau72]{Sau72}
Norbert Sauer.
\newblock On the density of families of sets.
\newblock {\em Journal of Combinatorial Theory, Series A}, 13(1):145--147,
  1972.
\newblock \href {https://doi.org/10.1016/0097-3165(72)90019-2}
  {\path{doi:10.1016/0097-3165(72)90019-2}}.

\bibitem[She72]{She72}
Saharon Shelah.
\newblock A combinatorial problem; stability and order for models and theories
  in infinitary languages.
\newblock {\em Pacific Journal of Mathematics}, 41(1):247--261, 1972.
\newblock \href {https://doi.org/10.2140/pjm.1972.41.247}
  {\path{doi:10.2140/pjm.1972.41.247}}.

\bibitem[She78]{She78}
Saharon Shelah.
\newblock {\em Classification Theory and the Number of Non-Isomorphic Models},
  volume~92 of {\em Studies in Logic and the Foundations of Mathematics}.
\newblock North-Holland, Amsterdam, 1978.

\bibitem[SWZ26]{SWZ26}
Shuang Sun, Yan Wang, and Jiasheng Zeng.
\newblock A single-exponential {E}rd{\H{o}}s--{H}ajnal bound for graphs of
  bounded {VC}-dimension.
\newblock arXiv:2607.09049, 2026.
\newblock URL: \url{https://arxiv.org/abs/2607.09049}.

\bibitem[VC71]{VC71}
Vladimir~N. Vapnik and Alexey~Ya. Chervonenkis.
\newblock On the uniform convergence of relative frequencies of events to their
  probabilities.
\newblock {\em Theory of Probability and Its Applications}, 16(2):264--280,
  1971.
\newblock \href {https://doi.org/10.1137/1116025} {\path{doi:10.1137/1116025}}.

\bibitem[Wel92]{Wel92}
Emo Welzl.
\newblock On spanning trees with low crossing numbers.
\newblock In B.~Monien and Th. Ottmann, editors, {\em Data Structures and
  Efficient Algorithms}, volume 594 of {\em Lecture Notes in Computer Science},
  pages 233--249. Springer, 1992.
\newblock \href {https://doi.org/10.1007/3-540-55488-2_30}
  {\path{doi:10.1007/3-540-55488-2_30}}.

\end{thebibliography}

\end{document}